\pdfoutput=1
\documentclass[10pt,twocolumn]{article}

\usepackage{twocolpreprint}

\usepackage[numbers,square,sort&compress]{natbib}

\usepackage{amssymb}
\usepackage{amsthm}
\usepackage{mathtools}
\usepackage{graphicx}
\usepackage{booktabs}
\usepackage{xcolor}
\usepackage{microtype}
\usepackage{algorithm}
\usepackage{algpseudocode}
\usepackage[hidelinks]{hyperref}
\hypersetup{pdftitle={Which SDE Does Bridge Matching Learn from Time Series?}}

\newcommand{\rev}[1]{#1}

\newcommand{\E}{\mathbb{E}}
\newcommand{\R}{\mathbb{R}}
\newcommand{\NN}{\mathcal{N}}
\newcommand{\LL}{\mathcal{L}}
\newcommand{\tT}{\mathsf{T}}
\renewcommand{\d}{\mathrm{d}}
\DeclareMathOperator{\tr}{tr}
\DeclareMathOperator{\Cov}{Cov}
\DeclareMathOperator{\Var}{Var}

\theoremstyle{plain}
\newtheorem{theorem}{Theorem}[section]
\newtheorem{lemma}[theorem]{Lemma}
\newtheorem{proposition}[theorem]{Proposition}
\newtheorem{corollary}[theorem]{Corollary}
\theoremstyle{definition}

\newtheorem{assumption}[theorem]{Assumption}

\theoremstyle{remark}
\newtheorem{remark}[theorem]{Remark}

\numberwithin{equation}{section}

\begin{document}

\title{Which SDE Does Bridge Matching Learn\\ from Time Series?}

\author{%
  Onno Pfohl$^{1,2,}$\thanks{Correspondence to:
    \href{mailto:onno.pfohl@hu-berlin.de}{\texttt{onno.pfohl@hu-berlin.de}}}
  \qquad Hanna Großmann$^{1}$ \qquad Tim Jahn$^{1}$\\[0.6ex]
  {\normalsize $^{1}$Technische Universit\"at Berlin \qquad
               $^{2}$Humboldt-Universit\"at zu Berlin}}

\begin{abstract}
  Bridge-matching methods such as trajectory flow matching train neural
  stochastic differential equations (SDEs) on irregularly sampled time series
  without simulating the dynamics. They regress onto the drifts of Gaussian
  bridges between consecutive observations, whose noise level is a
  hyperparameter. We show that this hyperparameter determines which SDE is
  learned. For locally Gaussian dynamics, an ideally trained model reproduces
  the transition laws between observation times for every noise level, but
  its drift and diffusion are correct if and only if the bridge noise equals
  the true volatility. Otherwise, the drift error grows as observations become
  denser, and generated paths have the wrong law between observations. The
  training loss cannot select the noise, since it is minimized by vanishing
  noise. As a remedy, we learn the bridge noise by maximum likelihood from
  triples of consecutive observations, which requires no estimate of the drift
  and renders bridge matching consistent for Brownian motion with drift. The
  learned volatility then also serves as the diffusion of the generated paths.
  Controlled experiments on synthetic data illustrate these effects, and on
  real time series, the method is competitive with tuned noise levels and
  recent generative models.
\end{abstract}

\maketitle

\section{Introduction}
Many time series in medicine, finance and the natural sciences are recorded
at irregular times that differ between trajectories, while the underlying state
evolves continuously and stochastically. Stochastic differential equations
(SDEs) with neural drift and diffusion are a natural model class for such
data \citep{li2020scalable,kidger2021neural}. Their classical training,
however, requires simulating the SDE and backpropagating through the solver,
which is slow and can be unstable. Inspired by flow matching and diffusion
models \citep{lipman2023flow,liu2023flow,albergo2023building,song2021scorebased},
several simulation-free alternatives have been proposed. SDE matching
\citep{bartosh2025sde} trains latent SDEs with a posterior process whose
marginals are available in closed form. Trajectory flow matching (TFM)
\citep{zhang2024trajectory} and related methods
\citep{rathod2026splineflowflowmatchingdynamical,pfohl2026jump} work directly
in the data space: they connect consecutive observations by Gaussian bridges
and regress a neural drift onto the conditional drifts of these bridges,
conditioned on a memory of past observations. Related constructions
based on stochastic interpolants and Schr\"odinger bridges are used for
probabilistic forecasting and generation
\citep{chen2024probabilistic,hamdouche2023generative}. We call this family
\emph{bridge matching}, after the corresponding procedure for transport
between distributions \citep{shi2023diffusion,debortoli2023augmented}. We
study the case in which the bridge time is the physical time of the
observations, so that the bridges model the unobserved paths between them;
in transport between distributions and in forecasting with interpolants,
this time is virtual.

All bridge-matching methods share a guarantee and a free parameter. The
guarantee follows from the marginalization trick of flow and generator
matching \citep{lipman2023flow,holderrieth2025generator}: if the drift is
learned exactly and the SDE is simulated with the noise that was used to
construct the bridges, then the generated state at the next observation time
has the correct conditional law. The free
parameter is the noise level of the bridges. In virtual time, it only alters
the paths between the endpoints and is a design choice
\citep{albergo2025stochastic,shi2023diffusion}. For time series, it is fixed
in advance
\citep{hamdouche2023generative,guo2026abc,lou2026flowsde,islam2025longitudinal},
guided by the quadratic variation of the increments
\citep{rathod2026splineflowflowmatchingdynamical} or tuned by comparing the
prediction error for several values, as in TFM. The
guarantee holds for every noise level but
concerns only the predictive distributions at the observation times. It leaves
open whether the learned drift and diffusion are those of the data-generating
SDE, which matters whenever the coefficients are interpreted or paths are
generated between observations. This raises a basic question: which
SDE does bridge matching learn, and how does it depend on the bridge
noise?

\begin{figure}[t]
  \centering
  \includegraphics[width=\columnwidth]{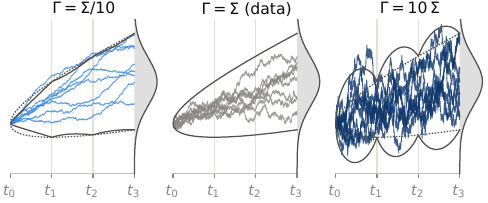}
  \caption{Brownian motion with drift and volatility $\Sigma$ (middle) and the
  SDEs that bridge matching learns from it (Theorem~\ref{thm:minimizers}) with
  bridge noise $\Gamma=\Sigma/10$ (left) and $10\,\Sigma$ (right). Their laws
  at the observation times $t_1,t_2,t_3$ coincide (shaded: the law at $t_3$),
  but the spread in between (solid: two standard deviations; dotted: those of
  the data) and the quadratic variation, $\Delta\Gamma$ per interval, do not.}
  \label{fig:paths}
\end{figure}

In this paper, we answer this question in closed form for locally Gaussian
dynamics, a class that contains Brownian motion with drift and approximates
general It\^o diffusions for small observation spacings. The
central observation is that the observed transition laws do not determine a
continuous-time model, and that the bridge noise implicitly selects one
(Figure~\ref{fig:paths}). We
show that the selected model is the data-generating SDE if and only if the
bridge noise equals the true volatility. Otherwise, the learned drift contains
a correction whose size grows like $\Delta^{-1/2}$ as the observation spacing
$\Delta$ decreases, so that denser observations make the drift worse; endpoint
inflation only caps this growth. The learned diffusion is pulled toward the
bridge noise, and generated paths have the wrong law between observations, as
recently observed for their quadratic variation \citep{bocchi2026triangular}
and for bridges in normalized time \citep{guo2026abc}. Finally, the training
loss cannot select the noise, since it decreases as the noise vanishes.

The remedy is simple. Every observation between two others is a sample of the
bridge that connects its neighbors (Figure~\ref{fig:triple}) and has not been
used to construct it. We therefore learn the bridge noise by maximum likelihood from
triples of consecutive observations, with a volatility network for
state-dependent volatility and in closed form for a constant one. For
Brownian motion with drift, the residuals of the middle observations follow the bridge law exactly and, unlike squared increments \citep{florenszmirou1993estimating,bandi2003fully,barndorffnielsen2002econometric,ragwitz2001indispensable}, do not depend on the drift, so that no drift estimate is needed and the noise loss is minimized by the true volatility for every
observation spacing. For It\^o diffusions, the
learned noise converges weakly to the local volatility as the observations
become denser. The closed form resembles interpolation residuals in nonparametric regression \citep{gasser1986residual} and is closely related to the estimator of the Brownian bridge movement model in ecology
\citep{horne2007analyzing}; it handles irregular observation times and
anisotropic volatility and adds negligible cost to training. With the learned
noise, bridge matching recovers the drift of Brownian motion with drift for
every observation spacing, and the volatility network serves as the diffusion
for sampling, so that each coefficient is learned by its own network and
loss. Estimating the noise separately for each bridge, a natural shortcut, is
inconsistent, but nevertheless yields competitive performance at the observation points.

\textbf{Contributions.} Our main contributions are:
\begin{itemize}
  \item We derive the population minimizers of bridge matching in closed form
    for locally Gaussian dynamics, arbitrary bridge noise and endpoint
    inflation (Theorem~\ref{thm:minimizers}). Bridge matching learns the true
    drift and diffusion if and only if the bridge noise equals the true
    volatility (Corollary~\ref{cor:identifiability})\rev{;} otherwise the drift
    error grows as observations become denser, without bound unless the
    endpoints are inflated (Proposition~\ref{prop:density})\rev{, and the
    generated paths have the wrong law (Proposition~\ref{prop:pathlaw}). The
    training loss cannot select the noise (Proposition~\ref{prop:loss})}.
  \item We learn the bridge noise, and with it the diffusion used for
    sampling, by maximum likelihood from triples of consecutive
    observations\rev{, with a network for state-dependent volatility}.
    This requires no estimate of the drift and renders bridge matching
    consistent for Brownian motion with drift, and the learned noise
    converges weakly to the local volatility of It\^o diffusions
    (Proposition~\ref{prop:ml})\rev{; noise estimated from single triples is
    inconsistent (Proposition~\ref{prop:persample})}.
  \item In controlled experiments with known dynamics, the drift
    error of a misspecified fixed noise follows Theorem~\ref{thm:minimizers}\rev{,
    for trained networks over three decades of observation density},
    the learned state-dependent noise recovers the drift and volatility of
    Brownian motion without a search, and it attains the lowest energy distance
    on geometric Brownian motion in five of six settings, where no constant
    noise is correct (Section~\ref{sec:experiments}). On cyclone tracks and
    clinical time series, whose dynamics are unknown, it requires no search and
    is competitive with tuned noise levels and recent generative models.
\end{itemize}
\rev{Section~\ref{sec:related} delineates these contributions from prior work.}

\section{Problem Setting and Bridge Matching}
\label{sec:setting}
\paragraph{Data.}
We consider a dataset of $N$ time series
$x^i \coloneqq (x^i_{t^i_j})_{j=0}^{n_i}\subset\R^d$ that are observed at
irregular times $0=t^i_0<t^i_1<\dots<t^i_{n_i}\leq T$, which differ between
trajectories; Section~\ref{sec:ml} assumes that they are independent of the
paths. We assume that the series are noise-free observations of a
continuous-time process $X=(X_t)_{t\in[0,T]}$ that solves
\begin{equation}\label{eq:sde}
  \d X_t = b(t,X_t)\,\d t + \sigma(t,X_t)\,\d W_t
\end{equation}
with a standard Brownian motion $W$, where the coefficients may differ between
trajectories. We call $\Sigma\coloneqq\sigma\sigma^\tT$ the (instantaneous)
volatility. Our aim is to learn a drift and a diffusion from which new
trajectories can be generated and which approximate $b$ and $\Sigma$. All
networks below are conditioned on $c_k$, which contains the current
observation $x_k$ and the times $t_k$ and $t_{k+1}$. If the coefficients
differ between trajectories, for instance through the initial state, $X$ alone
is not Markov, and $c_k$ also contains past observations of the same
trajectory, from which the coefficients can be inferred
(Section~\ref{sec:analysis}).

\paragraph{Gaussian bridges.}
Fix an observation interval $[t_k,t_{k+1}]$ of length
$\Delta\coloneqq t_{k+1}-t_k$ with observations $x_k,x_{k+1}$, and write
$t=t_k+\alpha\Delta$ with the relative position $\alpha\in[0,1]$. For a
bridge noise $\Gamma\succ0$ and an endpoint inflation $\rho\geq0$, bridge
matching uses the Gaussian path
\begin{equation}\label{eq:bridge}
  p_\alpha(\cdot\mid x_k,x_{k+1}) \coloneqq \NN(m_\alpha,C_\alpha)
\end{equation}
with $m_\alpha\coloneqq(1-\alpha)x_k+\alpha x_{k+1}$ and
$C_\alpha\coloneqq\alpha(1-\alpha)\Delta\,\Gamma+\rho^2I$. For $\rho=0$, this
is the Brownian bridge with noise $\Gamma$ from $x_k$ to $x_{k+1}$. For
$\rho>0$, it starts and ends in Gaussians of variance $\rho^2$
\citep{lim2025elucidating,pfohl2026jump}, which removes the singularity of its
drift at $\alpha=1$. The
path is generated by the SDE
$\d Y_t=u_\alpha(Y_t\mid x_k,x_{k+1})\,\d t+\Gamma^{1/2}\,\d W_t$ with
$Y_{t_k}\sim\NN(x_k,\rho^2I)$ and the conditional drift (see the proof of
Proposition~\ref{prop:guarantee})
\begin{equation}\label{eq:cond_drift}
  u_\alpha(y\mid x_k,x_{k+1})
  =\frac{x_{k+1}-x_k}{\Delta}-\alpha\,\Gamma C_\alpha^{-1}(y-m_\alpha),
\end{equation}
which reduces to $(x_{k+1}-y)/((1-\alpha)\Delta)$ for $\rho=0$.

\paragraph{Objectives.}
A network $v_\theta(t,y,c_k)$ is trained with the drift loss
\begin{equation}\label{eq:drift_loss}
  \LL_{\mathrm{drift}}(\theta)
  \coloneqq\E\big[\|v_\theta(t,Y,c_k)-u_\alpha(Y\mid x_k,x_{k+1})\|^2\big],
\end{equation}
where the expectation is taken over trajectories, intervals,
$\alpha\sim\mathcal U(0,1)$ and $Y\sim p_\alpha(\cdot\mid x_k,x_{k+1})$. Its
minimizer is the conditional expectation
$v^*(t,y,c_k)=\E[u_\alpha(Y\mid x_k,x_{k+1})\mid Y=y,c_k]$ with
$\alpha=(t-t_k)/\Delta$ fixed. Weighting the intervals by their length, or by
any other function of $c_k$, does not change $v^*$. The following guarantee is
the basis of all bridge-matching methods.

\begin{remark}[Transition guarantee]\label{rem:guarantee}
Let $v^*$ minimize \eqref{eq:drift_loss}, and let $Y$ solve
$\d Y_t=v^*(t,Y_t,c_k)\,\d t+\Gamma^{1/2}\,\d W_t$ on $[t_k,t_{k+1}]$, started
in $\NN(x_k,\rho^2I)$. At every time, $Y$ then has the law of the bridges
\eqref{eq:bridge}, mixed over the next observation drawn from its conditional
law given $c_k$. In particular, $Y$ has the correct conditional law at
$t_{k+1}$, up to the inflation. This is the marginalization trick of flow and
generator matching \citep{lipman2023flow,holderrieth2025generator};
Proposition~\ref{prop:guarantee} in Appendix~\ref{app:proofs} gives a precise
statement.
\end{remark}

Note that the transition guarantee holds for every bridge noise $\Gamma$ and
every inflation $\rho$. \rev{Generated paths, however, start each interval at
the end point of the previous one, since a restart in $\NN(x_k,\rho^2I)$ would
add $\rho^2I$ to the covariance on every interval. For $\rho=0$, this is the
start of Remark~\ref{rem:guarantee}; for $\rho>0$, the inflation enters only
through training, and the generated transitions remain exact for
$\Gamma=\Sigma$, but not in general (Section~\ref{sec:consequences}).} When the
time along the bridge is virtual, as in generative modeling or forecasting with
interpolants, \rev{the guarantee} is all that matters, and the noise is a free
design choice. For time series, the bridge
time is physical. The guarantee then asserts that bridge matching is correct
at the observation times, but not whether the learned drift and the bridge
noise are those of the data-generating SDE, nor which law the generated paths
have between observations. This is the subject of the next section.

\section{Which SDE Is Learned?}
\label{sec:analysis}
To answer this question in closed form, we assume locally Gaussian transitions.

\begin{assumption}[Locally Gaussian transitions]\label{ass:gauss}
Conditionally on $c_k$, the increment satisfies
$x_{k+1}-x_k\sim\NN(\Delta\mu,\Delta\Sigma)$ with $\mu=\mu(c_k)\in\R^d$ and
$\Sigma=\Sigma(c_k)\succ0$.
\end{assumption}

Assumption~\ref{ass:gauss} holds exactly for Brownian motion with drift $\mu$
and volatility $\Sigma$, that is, for \eqref{eq:sde} with constant
coefficients $b=\mu$ and $\sigma\sigma^\tT=\Sigma$. Since $\mu$ and $\Sigma$
may depend on $c_k$, which contains $x_k$ and $t_k$, it also covers time- and
state-dependent dynamics at the level of single transitions. For an It\^o
diffusion \eqref{eq:sde}, it is the Euler--Maruyama approximation of the
transition with $\mu=b(t_k,x_k)$ and $\Sigma=\sigma\sigma^\tT(t_k,x_k)$, which
is accurate to leading order as $\Delta\to0$ for smooth coefficients
(Remark~\ref{rem:ito}). If the coefficients differ between trajectories,
$\mu$ and $\Sigma$ may also depend on the memory in $c_k$, as long as they are
determined by it, for instance if they are functions of the initial state
$x_0$. In the following, we fix $k$ and $c_k$ and suppress the dependence of
$\mu$, $\Sigma$ and $\Gamma$ on them. All proofs are given in the appendix.

\subsection{Population Minimizers}

The SDE generated by bridge matching has the learned drift and, by
Remark~\ref{rem:guarantee}, the bridge noise $\Gamma$ as diffusion. Some
methods instead learn a diffusion from the residual
$r\coloneqq u_\alpha(Y\mid x_k,x_{k+1})-v^*(t,Y,c_k)$ of the drift
regression,\footnote{In practice, $v^*$ is replaced by the current drift
network $v_\theta$, without propagating its gradient. Since $r$ has
conditional mean zero, this adds the rescaled squared drift error
$B_\alpha^{-1/2}(v_\theta-v^*)(v_\theta-v^*)^\tT B_\alpha^{-1/2}$, with
$B_\alpha$ from \eqref{eq:B}, to the minimizer, and
Theorem~\ref{thm:minimizers}(ii) describes the limit of an
exactly fitted drift.}
much as conditional-moment estimators obtain the diffusion from squared
increments \citep{siegert1998analysis}; such uncertainty heads are used in
practice (Section~\ref{sec:related}). We analyze the adapted diffusion loss
\begin{align}
  \LL_{\mathrm{diff}}(\psi)
  &\coloneqq\E\big[\|K_\psi(t,Y,c_k)-B_\alpha^{-1/2}rr^\tT B_\alpha^{-1/2}\|_F^2\big],
  \label{eq:diff_loss}\\
  B_\alpha&\coloneqq\Delta^{-1}I+\alpha^2\,\Gamma C_\alpha^{-1},\label{eq:B}
\end{align}
with the Frobenius norm $\|\cdot\|_F$. The scaling makes the target consistent
for a correct bridge noise, and for $\rho=0$ the target is
$(1-\alpha)\Delta\,rr^\tT$. The next-point prediction
and the uncertainty heads of TFM correspond to \eqref{eq:drift_loss} and
\eqref{eq:diff_loss} up to time-dependent rescalings
(Appendix~\ref{app:nextpoint}).

\begin{theorem}[Population minimizers]\label{thm:minimizers}
Let Assumption~\ref{ass:gauss} hold, let $\Gamma\succ0$, $\rho\geq0$ and
$\alpha\in(0,1)$, let $t=t_k+\alpha\Delta$, and set
$D_\alpha\coloneqq\alpha^2\Delta\Sigma+C_\alpha$.
\begin{enumerate}
  \item[(i)] The minimizer of the drift loss \eqref{eq:drift_loss} is
    \begin{equation}\label{eq:vstar}
      v^*(t,y,c_k)=\mu+\alpha(\Sigma-\Gamma)D_\alpha^{-1}(y-x_k-\alpha\Delta\mu).
    \end{equation}
  \item[(ii)] The minimizer $K^*(t,y,c_k)$ of the diffusion loss
    \eqref{eq:diff_loss} does not depend on $y$ and depends on $t$ only
    through $\alpha$; writing $K^*_\alpha$ for it,
    \begin{align*}
        K^*_\alpha &=\Delta B_\alpha^{1/2}\Sigma D_\alpha^{-1}C_\alpha B_\alpha^{1/2} \\
    &= \rev{B_\alpha^{1/2}\big(\Delta^{-1}\Sigma^{-1}+\alpha^2C_\alpha^{-1}\big)^{-1}B_\alpha^{1/2}}.
    \end{align*}
    For $\rho=0$,
    \begin{equation}\label{eq:harmonic}
      K^*_\alpha=\big(\alpha\Gamma^{-1}+(1-\alpha)\Sigma^{-1}\big)^{-1},
    \end{equation}
    the weighted harmonic mean of $\Gamma$ and $\Sigma$. If $\Gamma$ and
    $\Sigma$ commute, then
    $K^*_\alpha=\Sigma(\alpha\Delta\Gamma+\rho^2I)D_\alpha^{-1}$.
\end{enumerate}
\end{theorem}

Part~(i) shows that the learned drift is affine in the state, with a slope
$\alpha(\Sigma-\Gamma)D_\alpha^{-1}$ that is proportional to the mismatch
between volatility and bridge noise. \rev{Intuitively, the bridge noise sets
the spread of the paths between two observations, and the learned drift must
correct this spread so that they arrive with the observed spread
$\Delta\Sigma$ at the next observation (Figure~\ref{fig:paths}). For $\rho=0$,
$D_\alpha=\alpha\Delta(\alpha\Sigma+(1-\alpha)\Gamma)$, and the factor $\alpha$
cancels: the slope $(\Sigma-\Gamma)(\alpha\Sigma+(1-\alpha)\Gamma)^{-1}/\Delta$
is bounded on the closed interval. In one dimension, the drift pulls the state
toward its expected position $x_k+\alpha\Delta\mu$ if $\Gamma>\Sigma$ and
pushes it away if $\Gamma<\Sigma$, at a rate $(\Sigma-\Gamma)/\Delta$ times a
factor between $1/\Gamma$ and $1/\Sigma$. Since the state deviates from this
position by order $\Delta^{1/2}$, the correction grows like $\Delta^{-1/2}$ as
the spacing shrinks (Proposition~\ref{prop:density}).} For $\rho=0$, part~(ii) shows that the
learned diffusion interpolates between the volatility at $\alpha=0$ and the
bridge noise at $\alpha=1$. The following identifiability result is the
central observation of this paper.

\begin{corollary}[Identifiability]\label{cor:identifiability}
Under the assumptions of Theorem~\ref{thm:minimizers}, we have $v^*\equiv\mu$
and $K^*_\alpha=\Sigma$ for all $\alpha\in(0,1)$ if and only if
$\Gamma=\Sigma$. This holds for every $\Delta>0$ and every $\rho\geq0$.
\end{corollary}

Since the transition guarantee (Remark~\ref{rem:guarantee}) holds for
every $\Gamma$, the observed transition laws alone do not identify the
dynamics between observations (Section~\ref{sec:consequences}). Bridge matching
resolves this ambiguity through the choice of $\Gamma$, and only $\Gamma=\Sigma$
recovers the drift and volatility of the data. For a state-dependent
volatility, this requires a state-dependent bridge noise. Likewise, the
normalized-time parametrization of TFM, with bridge variance
$\eta^2\alpha(1-\alpha)$ for a scalar $\eta$ \citep[Alg.~1]{zhang2024trajectory},
corresponds to $\Gamma=(\eta^2/\Delta)I$, so that a fixed $\eta$ is correct for
at most one interval length and misspecified on irregular grids
\citep[see also][Thm.~3]{guo2026abc}.

\begin{remark}[It\^o diffusions]\label{rem:ito}
Assumption~\ref{ass:gauss} holds for an It\^o diffusion \eqref{eq:sde} with
smooth coefficients only to leading order as $\Delta\to0$. Since the bridge
drift scales like $\Delta^{-1}$, deviations of relative order $\Delta^{1/2}$
can still change the learned drift at order one. For additive noise, they are
of higher order, and we expect Corollary~\ref{cor:identifiability} to hold
asymptotically; for an Ornstein--Uhlenbeck process and $\Gamma=\Sigma$, the
drift error is numerically of order $\Delta$. For multiplicative noise, a
formal expansion yields, for $d=1$, $\rho=0$ and even the exact local
volatility $\Gamma=\Sigma(x_k)$, the drift error
$\frac32\alpha\,\sigma\sigma'(x_k)(z^2-1)$ with the standardized bridge state
$z$. It has mean zero but does not vanish as $\Delta\to0$, which numerical
integration confirms (Appendix~\ref{app:multiplicative}).
\end{remark}

\subsection{Consequences of a Misspecified Bridge Noise}
\label{sec:consequences}

How large is the error for $\Gamma\neq\Sigma$? It grows as the observations
become denser, without bound unless the endpoints are inflated, as
Figure~\ref{fig:density} in Appendix~\ref{app:proofs} illustrates for Brownian
motion with drift, together with the bias of the learned diffusion.

\begin{proposition}[Drift error]\label{prop:density}
Under the assumptions of Theorem~\ref{thm:minimizers}, the drift error at
$t=t_k+\alpha\Delta$ under the training distribution is
\begin{equation}\label{eq:drift_error}
  \E\|v^*(t,Y,c_k)-\mu\|^2
  =\alpha^2\tr\big[(\Sigma-\Gamma)D_\alpha^{-1}(\Sigma-\Gamma)\big]
\end{equation}
with $D_\alpha=\Delta\big(\alpha^2\Sigma+\alpha(1-\alpha)\Gamma\big)+\rho^2I$.
For $\rho=0$ and $\Gamma\neq\Sigma$, the root-mean-square drift error
therefore diverges like $\Delta^{-1/2}$ as $\Delta\to0$, and the Lipschitz
constant of $y\mapsto v^*(t,y,c_k)$ grows like $\Delta^{-1}$. For $\rho>0$,
the error is bounded by $\alpha^2\|\Sigma-\Gamma\|_F^2/\rho^2$, with equality
in the limit $\Delta\to0$.
\end{proposition}

The divergent part of $v^*$ is not a numerical artifact \rev{but the
correction of the spread}, and it vanishes only if the bridge
already has the correct spread. \rev{This offers one explanation for the
observation that the error of bridge matching with a fixed noise level can
increase with the number of observations \citep{pfohl2026jump}: the drift
becomes steeper, and thus harder to learn and to integrate, as the
observations become denser.}
Endpoint inflation caps the error, but at $\alpha\|\Sigma-\Gamma\|_F/\rho$,
which is large for the small values of $\rho$ that keep the smoothing by
$\NN(0,\rho^2I)$ small (Figure~\ref{fig:density}).

\rev{In generation from the end point of the previous interval, $\Gamma=\Sigma$ keeps the transitions exact for every $\rho$, whereas for $\Gamma\neq\Sigma$ their covariance moves from $\Delta\Sigma$ toward $\Delta\Gamma$ as $\Delta/\rho^2\to0$ (Proposition~\ref{prop:pointstart}). Inflation thus bounds the drift error but cannot replace the correct noise.}

The law of the generated paths between observations is wrong as well. \rev{For
$\rho=0$, their} covariance at $t_k+\alpha\Delta$ differs from that of a Brownian
motion with drift by $\alpha(1-\alpha)\Delta(\Gamma-\Sigma)$, and \rev{for every
$\rho$,} their quadratic variation over the interval is $\Delta\Gamma$ instead of
$\Delta\Sigma$, so that the two path laws are mutually singular for
$\Gamma\neq\Sigma$ (Figure~\ref{fig:paths} and Proposition~\ref{prop:pathlaw}; see also
\citet{roberts2001inference} and \citet[Thm.~3]{guo2026abc}). Interpolation
and evaluation on a finer grid than the observations therefore inherit a
bias. A learned diffusion does not repair this: it is pulled toward the bridge
noise, and rolling out $v^*$ with it reproduces the law of the next
observation only if $\Gamma=\Sigma$, at least for commuting $\Gamma$ and
$\Sigma$ (Proposition~\ref{prop:pathlaw}).

Finally, the training loss cannot select the bridge noise.
For $\rho=0$, and for isotropic bridge noise also for $\rho>0$, the minimal
drift loss is strictly increasing in the noise level
(Proposition~\ref{prop:loss}), since less bridge noise makes the intermediate
state more informative about the next observation. A trainable $\Gamma$ is
therefore driven to zero, which explains why, in practice, the noise level is
fixed or tuned outside the training loss.

\section{Consistent Bridge Matching via Maximum-Likelihood Bridge Noise}
\label{sec:ml}
Corollary~\ref{cor:identifiability} identifies the bridge noise that bridge
matching needs: the volatility of the data. It remains to estimate it
without knowing the dynamics. The key is that the bridge model
makes a testable prediction for every observation between two others.

\begin{figure}[t]
  \centering
  \includegraphics[width=\columnwidth]{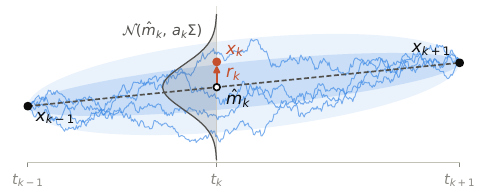}
  \caption{Bridge residual of a triple \eqref{eq:residual}. For Brownian motion
  with drift and volatility $\Sigma$, the middle observation $x_k$ is a draw from
  the Brownian bridge between its neighbors (bands: one and two standard
  deviations), so that $r_k\sim\NN(0,a_k\Sigma)$ for every drift. The
  volatility network takes the interpolated state $\hat m_k$ as input.}
  \label{fig:triple}
\end{figure}

\paragraph{Bridge residuals.}
For three consecutive observations $x_{k-1},x_k,x_{k+1}$ of a series at times
$t_{k-1}<t_k<t_{k+1}$, let $\hat m_k$ be the linear interpolation of
$x_{k-1}$ and $x_{k+1}$ at $t_k$, and set
\begin{equation}\label{eq:residual}
  r_k\coloneqq x_k-\hat m_k,\qquad
  a_k\coloneqq\frac{(t_{k+1}-t_k)(t_k-t_{k-1})}{t_{k+1}-t_{k-1}}.
\end{equation}
If $X$ is a Brownian motion with drift $\mu$ and volatility $\Sigma$, then,
conditionally on the observation times, $r_k\sim\NN(0,a_k\Sigma)$ for every
drift $\mu$, the residual $r_k$ is independent of the neighbors
$(x_{k-1},x_{k+1})$, and residuals $r_k$ and $r_l$ with $|k-l|\geq2$ are
independent (Lemma~\ref{lem:residuals} in Appendix~\ref{app:proofs}). The
Brownian bridge with $\Gamma=\Sigma$ is thus the exact conditional model of an
observation given its neighbors (Figure~\ref{fig:triple}). Unlike
increments, the residuals are free of the drift, which is unknown at this stage\rev{,
so that no drift model is needed; Appendix~\ref{app:increments} compares
increment-based estimators, which need one}.

\paragraph{Volatility network.}
We learn the bridge noise by maximizing the Gaussian composite log-likelihood
of the residuals. For a network $\Gamma_\phi\succ0$ \rev{of the context alone,
without the bridge time and state that the drift network also receives}, this
amounts to minimizing the empirical version of
\begin{equation}\label{eq:nll}
  \LL_{\mathrm{vol}}(\phi)\coloneqq\E\Big[\log\det\Gamma_\phi(\hat c_k)
  +\frac{r_k^\tT\Gamma_\phi(\hat c_k)^{-1}r_k}{a_k}\Big],
\end{equation}
where the expectation is taken over trajectories and triples, and $\hat c_k$
is $c_k$ with $x_k$ replaced by $\hat m_k$. For Brownian
motion, $r_k$ is independent of $\hat m_k$ and of the earlier observations,
whereas $x_k=\hat m_k+r_k$ is correlated with $r_k$, which would make the
minimizer depend on the state even for a constant volatility. The first point
$x_{k-1}$ is also independent of $r_k$ but lags behind by $t_k-t_{k-1}$, which
biases a state-dependent volatility (Appendix~\ref{app:proofs}). The bridge on
$[t_k,t_{k+1}]$ then evaluates the network at $c_k$. Both $\hat m_k$ and $x_k$
describe the state at $t_k$, and generation needs only $c_k$, so that it
remains causal. For a constant $\Gamma$, the
minimizer of the empirical loss is the pooled estimate $\hat\Gamma$, the average
of $r^i_k(r^i_k)^\tT/a^i_k$ over all triples \citep[cf.][]{horne2007analyzing}.
It is the direct replacement of a grid search over a constant noise level, and is consistent for Brownian
motion but averages volatilities that differ between series
(Lemma~\ref{lem:pooled} in Appendix~\ref{app:proofs}).

\begin{proposition}[Consistency of the volatility network]\label{prop:ml}
Let the observation times be independent of the paths, and let
$\Gamma^*(\hat c)\coloneqq\E[r_kr_k^\tT/a_k\mid\hat c_k=\hat c]$, which, if
positive definite, minimizes \eqref{eq:nll} over all measurable $\Gamma_\phi$.
\begin{enumerate}
  \item[(i)] If each series is a Brownian motion whose drift $\mu$ and
    volatility $\Sigma\succ0$ may differ between series, and if $\Sigma$ is
    determined by $\hat c_k$, then $\Gamma^*=\Sigma$ for every spacing.
  \item[(ii)] If $X$ solves \eqref{eq:sde} with bounded Lipschitz coefficients
    and $\Sigma\in C^{1,2}_b$, then $\Gamma^*$ converges weakly to the local
    volatility as the observations become denser. More precisely, for every
    $\varphi\in C^2_b(\R^d)$,
    \begin{equation*}
      \begin{aligned}
        &\big\|\E\big[\big(\Gamma^*(\hat c_k)-\Sigma(t_k,\hat m_k)\big)\,
        \varphi(\hat m_k)\big]\big\|\\
        &\qquad\leq C\,\|\varphi\|_{C^2_b}\,\E[t_{k+1}-t_{k-1}],
      \end{aligned}
    \end{equation*}
    with $C$ depending only on the bounds, on $d$ and on $T$.
\end{enumerate}
\end{proposition}

In case~(i), if the drift is also determined by $c_k$,
Assumption~\ref{ass:gauss} holds on every interval, and
Theorem~\ref{thm:minimizers} with $\Gamma=\Gamma^*(c_k)$ yields $\mu$ and
$\Sigma$ for every $\Delta>0$ and $\rho\geq0$. The condition on $\Sigma$ holds,
for instance, if the volatility is common to all series, as for the crossing
modes of Section~\ref{sec:experiments}, or if the memory identifies the
series. In case~(ii), which covers time- and state-dependent
volatility, the bias is of the order of the length of a triple, so that the
learned noise becomes correct in the regime in which
Proposition~\ref{prop:density} makes a misspecified noise most harmful.
Convergence in this averaged sense is the natural notion, since $\Gamma^*$ is a
conditional expectation, which the data determine only where they have mass.
For multiplicative noise, even the exact local
volatility leaves the drift error of Remark~\ref{rem:ito}. The empirical loss on validation triples is a proper
scoring rule for the noise model and can select its
complexity, which the training loss of bridge matching cannot do
(Proposition~\ref{prop:loss}). The fit can also be checked directly: for Brownian
motion and $\Gamma_\phi=\Sigma$, the standardized residuals
$\Gamma_\phi(\hat c_k)^{-1/2}r_k/a_k^{1/2}$ are standard normal, so that heavy
tails indicate jumps, measurement noise or a too restrictive noise model.

\begin{remark}[Estimating the noise on the fly]\label{rem:persample}
A tempting shortcut is to estimate the noise of each bridge from a single
triple, $\Gamma=r_kr_k^\tT/a_k$ (per-sample noise\rev{; for $d>1$, its
diagonal with a small positive floor, which keeps it positive definite}), and
to draw the bridge state with this variance. Although the estimate is unbiased, bridge matching is
then inconsistent even for Brownian motion. If the noise level is independent
of the endpoints, the learned drift averages the minimizers of
Theorem~\ref{thm:minimizers} over it, and since these depend nonlinearly on
$\Gamma$, the average is not $\mu$. More
generally, if the noise of the bridge state is independent of the data, the
learned drift equals $\mu$ only if this noise is exactly $\NN(0,\Sigma)$
(Proposition~\ref{prop:persample} in Appendix~\ref{app:persample}, which also
quantifies the error). Since the estimate uses the next observation, it cannot
serve as the diffusion for sampling, and it is naturally combined with a
diffusion network $K_\psi$ trained with~\eqref{eq:diff_loss};
Section~\ref{sec:experiments} uses this combination as a variant.
\end{remark}

\rev{\begin{remark}[Measurement noise]\label{rem:noise}
With independent observation noise $\NN(0,R)$, the residuals of Brownian motion
with drift become $\NN(0,a_k\Sigma+b_kR)$ with $b_k\in[\frac32,2)$
(Lemma~\ref{lem:noise}), so that the learned noise is too large by $b_kR/a_k$, i.\,e.
 $3R/\Delta$ on a regular grid: negligible for $R\ll\Delta\Sigma$, dominant for
dense observations. Since $a_k$ scales with the spacing and $b_k$ does not,
\eqref{eq:nll} with the variance $a_k\Gamma_\phi+b_kR$ and a learned $R$
separates both from triples of different spacings, for instance of strides one
and two on a regular grid. Uncorrected noise shows as residuals $r_k^\tT r_k/a_k$
that decrease with $a_k$.
\end{remark}}

\begin{algorithm}[t]
\caption{Bridge matching with maximum-likelihood bridge noise}
\label{alg:ml}
\begin{algorithmic}[1]
  \Require series $\{x^i\}_{i=1}^N$, endpoint inflation $\rho\geq0$
  \Statex \textit{Stage 1: bridge noise} ($\Gamma_\phi\equiv\hat\Gamma$ if constant)
  \While{training}
    \State sample $i$ and an interior $k$, and compute
      $(\hat m^i_k,r^i_k,a^i_k)$ by \eqref{eq:residual}
    \State gradient step on $\log\det\Gamma_\phi+r^\tT\Gamma_\phi^{-1}r/a$ at
      $(\hat c^i_k,r^i_k,a^i_k)$
  \EndWhile
  \Statex \textit{Stage 2: drift}
  \While{training}
    \State sample $i$, $k$, $\alpha\sim\mathcal U(0,1)$, and
      $Y\sim\NN(m_\alpha,C_\alpha)$ with $\Gamma=\Gamma_\phi(c^i_k)$
    \State gradient step on $\|v_\theta(t,Y,c^i_k)-u_\alpha\|^2$ with
      \eqref{eq:cond_drift}
  \EndWhile
  \Statex \textit{Generation}
  \State on each interval $[t_k,t_{k+1}]$ of the generation grid, simulate by
    Euler--Maruyama with drift $v_\theta(\cdot,\cdot,c_k)$ and diffusion
    coefficient $\Gamma_\phi(c_k)^{1/2}$\rev{, starting at the end point of the
    previous interval}
\end{algorithmic}
\end{algorithm}

Algorithm~\ref{alg:ml} summarizes the procedure. The only changes to bridge
matching are the first stage, which fits the noise model, and the use of this
model in lines~6 and~9. Sampling uses the noise $\Gamma_\phi(c_k)$ of the
bridges, frozen at the start of each interval. \rev{For $\Gamma_\phi=\Sigma$,
the drift and the law between observations are then correct
(Corollary~\ref{cor:identifiability}, Proposition~\ref{prop:pathlaw}), and so
are the transitions for every $\rho$, although each interval starts at the end
point of the previous one (Proposition~\ref{prop:pointstart}).} A
separate network for the diffusion is not needed: for $\Gamma_\phi=\Sigma$, its
minimizer is $\Sigma$ as well, and for $\Gamma_\phi\neq\Sigma$, \rev{it does not
equal $\Sigma$ either (Corollary~\ref{cor:identifiability}) and, for $\rho=0$,}
sampling with it instead of $\Gamma_\phi$ does not preserve the transition
guarantee in general (Proposition~\ref{prop:pathlaw}).
\rev{We use a small $\rho>0$, which keeps the
regression well posed: for $\rho=0$, the target $u_\alpha$ has a conditional
variance of order $\Gamma/((1-\alpha)\Delta)$, so that the drift loss is
infinite in expectation, although its minimizer is not, and in our experiments
training without inflation converges slowly and varies strongly across seeds
at high densities (Section~\ref{sec:rb4}).}

\section{Related Work}
\label{sec:related}
\paragraph{Reference noise in flow and bridge matching.}
Between two distributions, the noise of the reference process acts as an
entropic regularization in Schr\"odinger bridge matching
\citep{peluchetti2023diffusion,shi2023diffusion,tong2024simulation}. For paired
samples \citep{somnath2023aligned}, the coupling is preserved if the drift is
conditioned on the initial state \citep{debortoli2023augmented}, which is the
role of the memory in time-series models. In probabilistic forecasting with
stochastic interpolants
\citep{chen2024probabilistic,chen2024recurrent,chen2025flowdas}, the noise can
be chosen to minimize the Kullback--Leibler divergence between the path
measures of the exact and the estimated dynamics, which yields a F\"ollmer
process \citep{chen2024probabilistic,chen2026variational}. This criterion
controls the estimation error of a dynamics that is explicitly not meant to be
physical, whereas in physical time the noise is identified by the data.

\paragraph{Bridges between observations of time series.}
Generative time-series models operate either on whole windows or functions
\citep{bilos2023modeling,kollovieh2025flowmatchinggaussianprocess,ojeda2026prior} or, closer to
our setting,
through bridges between consecutive observations, in a normalized time per
interval \citep{zhang2024trajectory,pfohl2026jump,lou2026flowsde} or in
physical time
\citep{rathod2026splineflowflowmatchingdynamical,hamdouche2023generative,guo2026abc,islam2025longitudinal}.
Networks regressed onto
squared prediction errors quantify uncertainty in TFM or, with a fixed noise
during training, serve as the diffusion for sampling
\citep{islam2025longitudinal}.
Empirically, forecasting with flow matching between consecutive states is
highly sensitive to the choice of this path \citep{lim2025elucidating}.
To correct the quadratic variation of the generated paths,
\citet{bocchi2026triangular} replaces the Brownian reference by a
volatility-informed one\rev{, \citet{demarco2026schrodinger} choose the
reference volatility of Schr\"odinger bridges with jumps by matching the
quadratic variation of generated and observed paths,} and \citet{guo2026abc} show that chained bridges in
normalized time reproduce the finite-dimensional laws but not the law of the
paths. \rev{Section~\ref{sec:analysis} characterizes which SDE bridge matching
learns for every bridge noise and endpoint inflation, and thereby explains both
observations.} For deterministic flows, the velocity field targeted by flow matching on
sequential data is derived in closed form by \citet{lim2026flow}.

\paragraph{Statistics of discretely observed diffusions.}
In variational inference for latent SDEs
\citep{course2023amortized,bartosh2025sde}, the posterior process must share
the diffusion of the prior \citep{bartosh2025sde}. Drift and diffusion can also
be fitted by Euler--Maruyama pseudo-likelihoods of consecutive observations
\citep{dietrich2023learning} or by conditional moments of the increments
\citep{siegert1998analysis}; these estimators have no free noise level but rely
on small observation spacings. From unpaired
snapshots, the dynamics are in general not identifiable
\citep{weinreb2018fundamental,lavenant2024toward}, except under structural
assumptions such as linear drift and additive noise
\citep{guan2024identifying}. For paired observations, the volatility is
determined by the quadratic variation of the paths \citep{roberts2001inference},
and, for stationary scalar diffusions, drift and diffusion remain identifiable
even from low-frequency data, although as an ill-posed inverse problem
\citep{gobet2004nonparametric}. Likelihood methods impute bridges between
observations \citep{durham2002numerical,delyon2006simulation}, and guided
proposals require the diffusion coefficient of the auxiliary process to match
the true one at the endpoint \citep{schauer2017guided};
Corollary~\ref{cor:identifiability} is the analogue for bridge
matching. For Brownian motion, our estimator \rev{of the bridge noise} is a composite-likelihood
version of the Brownian-bridge estimator of \citet{horne2007analyzing}\rev{,
which \citet{kranstauber2012dynamic} extend to time-varying variances over
sliding windows of triples; in nonparametric regression, interpolation
residuals estimate constant \citep{gasser1986residual} and state-dependent
\citep{muller1987estimation} variances}.

\section{Experiments}
\label{sec:experiments}
We design the experiments to isolate the effect of the bridge noise. In every
comparison between noise models, architecture, optimizer, training budget, memory, endpoint
inflation and evaluation protocol are fixed, and only the noise model varies.
We compare a fixed bridge noise $\Gamma$ selected by a grid search on
validation data with three maximum-likelihood estimates from triples: the
per-sample noise of Remark~\ref{rem:persample}, the pooled estimate
$\hat\Gamma$ and the state-dependent noise $\Gamma_\phi$ of
Algorithm~\ref{alg:ml}. The fixed noise and $\Gamma_\phi$ also serve as the
diffusion for sampling. The per-sample and the pooled noise are combined with
a diagonal diffusion network $K_\psi$, trained with the diagonal of the
diffusion loss~\eqref{eq:diff_loss} and used for sampling. By
Theorem~\ref{thm:minimizers}(ii), $K_\psi$ is pulled toward the bridge noise
when the latter is misspecified.
As external baselines, we include stochastic process diffusion
\citep[SPD;][]{bilos2023modeling} and SDE matching \citep{bartosh2025sde},
started from its posterior or from a distilled encoder of the prefix
(Appendix~\ref{app:experiments}).

On synthetic data, we compare generated and test paths by the energy
distance \citep{szekely2013energy} on the full simulation grid, which also
measures the law of the paths between the observations. On real data, only the
observation times can be scored, and we use the conditional energy score
\citep{gneiting2007strictly} of continuations generated after a prefix of each
test trajectory. The same criteria, on validation data, select checkpoints and
hyperparameters, including the fixed noise; bridge matching uses the learning
rate and batch size tuned with the state-dependent noise for all noise models
(Appendices~\ref{app:evaluation} and~\ref{app:experiments}).

\rev{\subsection{Brownian Motion with a Misspecified Noise}\label{sec:rb4}
We first test Proposition~\ref{prop:density} with trained networks: standard
Brownian motion ($\Sigma=1$), simulated exactly on $10^5+1$ points of $[0,1]$
and observed at 11 to 10001 regular points, is learned with the misspecified
noise $\Gamma=2$, without inflation and with $\rho^2=0.01$, ten times our usual
value (Appendix~\ref{app:res_misspec}). Without inflation, the drift error of a
velocity head grows like $\Delta^{-1/2}$ over three decades and agrees with
Theorem~\ref{thm:minimizers}(i) within 5\%; with inflation, it stays below the
bound of Proposition~\ref{prop:density} (Figure~\ref{fig:rb4_app}a). The inflation
also stabilizes training: without it, the networks are still improving at the
end of our budget of 500 epochs at 1001 and 10001 points and vary strongly
across seeds. For $\Gamma\neq\Sigma$, its price is the variance of the
generated transitions, which approaches $\Delta\Gamma$ as
Proposition~\ref{prop:pointstart} predicts (Appendix~\ref{app:res_misspec}); for
$\Gamma=\Sigma$, the drift is $\mu$ and the transitions are exact for every
$\rho$.}

\subsection{Brownian Motion with Crossing Modes}
\rev{Next, we compare the noise models where the assumptions of the theory hold
exactly:} Brownian motion with two crossing modes.
Half of
the paths start at $X_0=0.5$ with drift $-1$, the other half at $X_0=-0.5$ with
drift $+1$, all with $\sigma=0.1$. We simulate 1000 training paths per mode on
101 equidistant time points in $[0,1]$ and observe 11, 26 or all 101 of
them\rev{, with endpoints kept and interior points drawn at random for each
path}.
Assumption~\ref{ass:gauss} holds on every interval, and
Proposition~\ref{prop:ml}(i) applies; since the modes cross at $t=0.5$, only the
memory identifies the drift there. Because the coefficients are known, we
evaluate the learned drift and the diffusion used for sampling at the states of
exact paths between the observations (Table~\ref{tab:bm_coef} in
Appendix~\ref{app:res_cross}). For a fixed noise $\Gamma\neq\Sigma$, on a grid
from $0.03\Sigma$ to $30\Sigma$, the drift error ranges from 4\% to about 100\%
of the drift and deviates by at most 9\% from the population value of
Theorem~\ref{thm:minimizers}(i), combined with the networks' estimation error;
the grid search selects $\Gamma=\Sigma$ in every regime. All learned noises recover the drift as
accurately as this choice, the per-sample noise included, although its
population minimizer is not the true drift (Remark~\ref{rem:persample}).
They differ only in the diffusion used for sampling: $\Gamma_\phi$ is within
about 1\% of $\Sigma$, so the state-dependent noise matches the grid-searched
$\Gamma=\Sigma$ without a search, whereas the networks $K_\psi$ deviate by up
to 13\% at 10\% observations. The energy distances (Table~\ref{tab:bm}) all lie
within the spread over seeds; only the per-sample noise, whose $K_\psi$
overestimates the volatility, tends to give worse paths at 10\% and 25\%
observations (four of five seeds).

\begin{table}[h]
\caption{Energy distance between generated and test trajectories on the full
grid of 101 time points, one-dimensional Black--Scholes data observed at 11,
26 and 101 time points (mean $\pm$ standard deviation over five seeds; values
multiplied by 100; lower is better). Independent samples of the data law score
up to about 0.14 (mean plus two standard deviations), so smaller differences are
not resolved.
$^\dagger$Four seeds; the fifth seed of SDE matching fails (2460), and the mean over
all five is 511.}
\label{tab:bs1d}
\centering
\small
\setlength{\tabcolsep}{1pt}
\begin{tabular}{@{}lccc@{}}
  \toprule
  Model & 10\% & 25\% & 100\% \\
  \midrule
  Fixed $\Gamma$, grid search      & 0.44{\scriptsize$\,\pm\,$0.49} & 0.46{\scriptsize$\,\pm\,$0.07} & 3.85{\scriptsize$\,\pm\,$0.72} \\
  Per-sample ML + $K_\psi$         & 0.55{\scriptsize$\,\pm\,$0.31} & 1.03{\scriptsize$\,\pm\,$0.52} & \textbf{0.41}{\scriptsize$\,\pm\,$0.38} \\
  Pooled ML + $K_\psi$             & 3.18{\scriptsize$\,\pm\,$1.05} & 3.55{\scriptsize$\,\pm\,$1.42} & 2.39{\scriptsize$\,\pm\,$0.38} \\
  State-dep.\ ML                   & \textbf{0.11}{\scriptsize$\,\pm\,$0.22} & \textbf{0.16}{\scriptsize$\,\pm\,$0.18} & \textbf{0.14}{\scriptsize$\,\pm\,$0.31} \\
  \midrule
  SDE matching, posterior          & 23.8{\scriptsize$\,\pm\,$42.4}$^\dagger$ & 1.22{\scriptsize$\,\pm\,$0.80} & 20.0{\scriptsize$\,\pm\,$1.16} \\
  SDE matching, distilled          & 0.73{\scriptsize$\,\pm\,$0.15} & 4.66{\scriptsize$\,\pm\,$0.86} & 22.7{\scriptsize$\,\pm\,$2.07} \\
  SPD                              & 0.88{\scriptsize$\,\pm\,$0.27} & 0.35{\scriptsize$\,\pm\,$0.17} & \textbf{0.15}{\scriptsize$\,\pm\,$0.12} \\
  \bottomrule
\end{tabular}
\end{table}

\begin{table}[t]
\caption{Conditional energy score (CES) of trajectories generated after a prefix
of five observations, on the test trajectories of the real-world datasets (mean
$\pm$ standard deviation over five seeds; lower is better). The CES of each
trajectory is divided by the square root of its number of scored observations;
Table~\ref{tab:real_vs} gives the variogram score. $^\ddagger$Given the
observation times of each record, SPD scores $0.803\pm0.001$.}
\label{tab:real}
\centering
\small
\setlength{\tabcolsep}{3pt}
\begin{tabular}{@{}lcc@{}}
  \toprule
  Model & IBTrACS & PhysioNet \\
  \midrule
  Fixed $\Gamma$, grid search      & 0.434{\scriptsize$\,\pm\,$0.025} & \textbf{0.808}{\scriptsize$\,\pm\,$0.001} \\
  Per-sample ML + $K_\psi$         & \textbf{0.423}{\scriptsize$\,\pm\,$0.022} & 0.812{\scriptsize$\,\pm\,$0.002} \\
  Pooled ML + $K_\psi$             & \textbf{0.413}{\scriptsize$\,\pm\,$0.019} & 0.889{\scriptsize$\,\pm\,$0.030} \\
  State-dep.\ ML                   & \textbf{0.425}{\scriptsize$\,\pm\,$0.023} & 0.813{\scriptsize$\,\pm\,$0.002} \\
  \midrule
  SDE matching, posterior          & 0.526{\scriptsize$\,\pm\,$0.018} & 0.882{\scriptsize$\,\pm\,$0.004} \\
  SDE matching, distilled          & \textbf{0.424}{\scriptsize$\,\pm\,$0.008} & 0.858{\scriptsize$\,\pm\,$0.001} \\
  SPD                              & 0.507{\scriptsize$\,\pm\,$0.018} & 0.816{\scriptsize$\,\pm\,$0.001}$^\ddagger$ \\
  \bottomrule
\end{tabular}
\end{table}

\subsection{Black--Scholes Data}
Next, we consider one- and two-dimensional geometric Brownian motion with the
parameters of \citet{herrera2021neural}, simulated as in their code by the
Euler--Maruyama scheme on 101 time points and observed at all of them or at 11
or 26 random times that differ between trajectories. Its noise is
multiplicative, so that no constant bridge noise is correct, and the learned
noise is only approximately correct, with a relative bias of at most 7\% in one
dimension\rev{, due to the finite spacing and the Euler chains}
(Appendix~\ref{app:experiments}). Table~\ref{tab:bs1d} and, for two
dimensions, Table~\ref{tab:bs2d} in Appendix~\ref{app:res_bs} show that the
state-dependent noise attains the lowest energy distance in five of six
settings, in one dimension about as low as independent samples of the data law.
\rev{On exactly simulated geometric Brownian motion, whose transitions are not
locally Gaussian, the state-dependent noise again has the lowest mean energy
distance in all three one-dimensional settings (Appendix~\ref{app:res_bs}).}
With full
observation, the best fixed noise deteriorates, whereas the state-dependent
noise does not.
\rev{The error of the learned drift, evaluated as for the crossing modes at the
states of exact paths between the observations, separates the noise models far
more clearly than the energy distance. In one dimension, it grows with denser observations for
every constant noise (for $\Gamma=1$, from 35\% to 51\% and 89\% of the root
mean square of the drift) and falls for the state-dependent noise (11\%, 5\%,
2\%). At full observation, the per-sample noise ranks among the best by energy
distance but has a drift error of up to 45\% (Appendix~\ref{app:res_bs}).}
SPD
is the strongest baseline in five of six settings, and SDE matching lies far
behind, except in one dimension at 10\% and 25\% observations. Figure~\ref{fig:traj_bs1d} in
Appendix~\ref{app:res_bs} shows generated and test paths.

\subsection{Real-World Data}\label{sec:real}
Finally, we consider two real datasets: \rev{six-hourly} tropical cyclone
tracks from the West Pacific basin of IBTrACS \citep{knapp2010international},
and \rev{irregularly sampled} heart rate and mean arterial pressure of intensive-care patients from the
PhysioNet 2012 challenge \citep{silva2012predicting,goldberger2000physiobank}.
Continuations are generated after a prefix of five observations
(Figures~\ref{fig:traj_ibtracs} and~\ref{fig:traj_physionet} in
Appendix~\ref{app:res_real}), and bridge matching uses a memory of ten
observations. Table~\ref{tab:real} shows that the state-dependent noise performs close
to the grid-searched fixed noise on both datasets (2\% better on IBTrACS, 0.5\%
worse on PhysioNet), without a search. On IBTrACS, all bridge-matching variants
and SDE matching with a distilled encoder lie within about 5\% of each other,
ahead of SPD and of SDE matching started from its posterior. On
PhysioNet, the fixed, the per-sample and the state-dependent noise lie within 1\% of each other, ahead of SDE matching and SPD. SPD scores slightly better than all of them if it generates directly at the observation times of the test record rather than on a regular grid; these times, however, are informative and not known in advance.
Since only the observation times can be scored, these results do not
show whether the learned law between observations is correct, and model
selection is harder than on synthetic data (Appendix~\ref{app:evaluation},
which also reports the variogram score).

\section{Conclusion}
We have shown that the bridge noise of bridge-matching methods is not a free
hyperparameter. It determines which SDE is learned, and only the true
volatility yields the data-generating dynamics. \rev{Even where a misspecified
bridge noise leaves the observed transitions intact, it corrupts} the drift, increasingly so
for dense observations, as well as the diffusion and the law between the
observations\rev{; endpoint inflation bounds the drift error but cannot replace
the correct noise. Learning the bridge noise by maximum likelihood from triples
of consecutive observations requires no drift estimate, is exact for Brownian
motion with drift at every spacing, converges weakly to the local volatility of
It\^o diffusions, and adds negligible cost}. In controlled experiments, the
drift error of a misspecified noise follows the theory, and the learned
state-dependent noise performs as well as the best grid-searched noise level
where a constant noise is correct and surpasses it where none is; on real time series,
whose dynamics are unknown, it is competitive with tuned noise levels and recent generative models.

Our analysis is exact for locally Gaussian transitions\rev{, as for Brownian
motion with drift and Euler--Maruyama chains, but that the bridge noise must
equal the volatility holds for every It\^o diffusion and every bridge with
diffusion $\Gamma$, since the generated paths have the quadratic variation
$\Delta\Gamma$ per interval, whatever the drift}. \rev{For multiplicative noise, unlike additive
noise, the Gaussian bridges leave an error of order one in the population drift
(Remark~\ref{rem:ito}), which does not show in our trained networks
(Appendix~\ref{app:res_bs}); bridges adapted to the dynamics, such as guided
proposals \citep{schauer2017guided}, may remove it, but they, too, require the
volatility of the data.} The residual estimator assumes noise-free
observations. Measurement noise adds to the residuals a variance that does not
shrink with the spacing and dominates for dense observations\rev{, but a second
variance component identifies it from triples of different spacings and
corrects the bridge noise (Remark~\ref{rem:noise}). Whether the noise should
also enter the generated paths, for instance through the endpoint inflation,
which acts like such noise, depends on whether the latent dynamics or the
observed series are to be generated.} \rev{Consistency of the fitted
networks and of the generated path law for general diffusions remains open, as
does the treatment of informative observation times, such as those of
PhysioNet, and of high-dimensional data, where each triple contributes a single
rank-one residual, so that} full covariance estimation requires structural assumptions such as diagonal or low-rank volatility.

\subsection*{AI use statement}
The conception of this project, its theoretical framework and the key ideas behind the proofs are
the authors' own. We used generative AI tools to assist in formulating mathematical claims and
writing their proofs, in implementing the methods, including the simulation of the synthetic data
and the preprocessing of the real datasets, in designing the experiments and analyzing their
results, in identifying related literature, and in drafting parts of the text. We have carefully
reviewed all AI-assisted work and take full responsibility for the content of this work, including
text, claims and artifacts produced with the aid of generative AI.

\subsection*{Acknowledgments}
Funded by the Deutsche Forschungsgemeinschaft (DFG, German Research
Foundation) under Germany's Excellence Strategy – The Berlin Mathematics
Research Center MATH+ (EXC-2046/1, EXC-2046/2, project ID: 390685689).

\bibliography{references}

\onecolumn
\appendix

\begin{center}
  {\LARGE\bfseries Appendix\par}
\end{center}
\vskip 1em

\noindent\textbf{Contents}
\begin{list}{}{\setlength{\leftmargin}{1.5em}\setlength{\labelwidth}{1em}%
  \setlength{\labelsep}{0.5em}\setlength{\itemsep}{0pt}\setlength{\parsep}{0pt}}
  \item[\ref{app:proofs}] \nameref{app:proofs}\dotfill\pageref{app:proofs}
  \item[\ref{app:nextpoint}] \nameref{app:nextpoint}\dotfill\pageref{app:nextpoint}
  \item[\ref{app:persample}] \nameref{app:persample}\dotfill\pageref{app:persample}
  \item[\ref{app:multiplicative}] \nameref{app:multiplicative}\dotfill\pageref{app:multiplicative}
  \item[\ref{app:evaluation}] \nameref{app:evaluation}\dotfill\pageref{app:evaluation}
  \item[\ref{app:experiments}] \nameref{app:experiments}\dotfill\pageref{app:experiments}
  \item[\ref{app:results}] \nameref{app:results}\dotfill\pageref{app:results}
  \item[] \begin{list}{}{\setlength{\leftmargin}{1.5em}\setlength{\labelwidth}{1.4em}%
    \setlength{\labelsep}{0.5em}\setlength{\itemsep}{0pt}\setlength{\parsep}{0pt}%
    \setlength{\topsep}{0pt}}
    \item[\ref{app:res_misspec}] \nameref{app:res_misspec}\dotfill\pageref{app:res_misspec}
    \item[\ref{app:res_cross}] \nameref{app:res_cross}\dotfill\pageref{app:res_cross}
    \item[\ref{app:res_bs}] \nameref{app:res_bs}\dotfill\pageref{app:res_bs}
    \item[\ref{app:res_real}] \nameref{app:res_real}\dotfill\pageref{app:res_real}
  \end{list}
  \item[\rev{\ref{app:increments}}] \rev{\nameref{app:increments}}\dotfill\rev{\pageref{app:increments}}
\end{list}

\section{Proofs}
\label{app:proofs}
Throughout, we fix an interval $[t_k,t_{k+1}]$ and $\alpha\in(0,1)$ and
condition on $c_k$ without writing it. We set $Z\coloneqq x_{k+1}-x_k$ and
$w\coloneqq y-x_k$. Note that $C_\alpha=\alpha(1-\alpha)\Delta\Gamma+\rho^2I$
is a polynomial in $\Gamma$, so that $\Gamma$, $C_\alpha$ and $B_\alpha$
commute, and that by \eqref{eq:B}
\begin{equation}\label{eq:B_identity}
  \Delta B_\alpha-\alpha^2\Delta\,\Gamma C_\alpha^{-1}=I,
  \qquad
  \Delta B_\alpha=(\alpha\Delta\Gamma+\rho^2I)\,C_\alpha^{-1}.
\end{equation}
The second identity follows from $C_\alpha+\alpha^2\Delta\Gamma=\alpha\Delta\Gamma+\rho^2I$.

\begin{proposition}[Transition guarantee]\label{prop:guarantee}
Let $v^*$ minimize \eqref{eq:drift_loss}, let $\Gamma\succ0$ and $\rho\geq0$,
and let $Y$ solve $\d Y_t=v^*(t,Y_t,c_k)\,\d t+\Gamma^{1/2}\,\d W_t$ on
$[t_k,t_{k+1}]$ with $Y_{t_k}\sim\NN(x_k,\rho^2I)$. If the Fokker--Planck
equation with drift $v^*$, diffusion $\Gamma$ and this initial law has at most
one solution, then
$Y_{t_k+\alpha\Delta}\sim\int p_\alpha(\cdot\mid x_k,x)\,
\d P_{X_{t_{k+1}}\mid c_k}(x)$ for all $\alpha\in[0,1]$. In particular,
$Y_{t_{k+1}}\sim P_{X_{t_{k+1}}\mid c_k}*\NN(0,\rho^2I)$. Under
Assumption~\ref{ass:gauss}, the conclusion holds without further conditions.
\end{proposition}

\paragraph{Proof of Proposition~\ref{prop:guarantee}.}
The Fokker--Planck computation of \citet[Thm.~3.3]{pfohl2026jump} carries
over to matrix-valued $\Gamma$: in physical time,
$\partial_tC_\alpha=(1-2\alpha)\Gamma$, and $A_\alpha\coloneqq-\alpha\Gamma C_\alpha^{-1}$
satisfies $A_\alpha C_\alpha+C_\alpha A_\alpha^\tT+\Gamma=(1-2\alpha)\Gamma$, so
that the path \eqref{eq:bridge} solves the Fokker--Planck equation with drift
\eqref{eq:cond_drift} and diffusion $\Gamma$. Since the diffusion does not
depend on $x_{k+1}$, the marginalization trick
\citep[Prop.~1]{holderrieth2025generator} shows that the mixture of the paths
over $x_{k+1}\sim P_{X_{t_{k+1}}\mid c_k}$ solves the Fokker--Planck equation
with drift $v^*$ and diffusion $\Gamma$, and by uniqueness it is the law of
$Y$. The marginals at $\alpha=0$ and $\alpha=1$ are $\NN(x_k,\rho^2I)$ and
$P_{X_{t_{k+1}}\mid c_k}*\NN(0,\rho^2I)$, respectively. Under
Assumption~\ref{ass:gauss}, $v^*$ is affine in $y$ by
Theorem~\ref{thm:minimizers}(i), with a slope that is bounded on $[0,1]$. Both
the law of $Y$ and the mixture are then Gaussian, and their means and
covariances solve the same linear ordinary differential equations, which have
unique solutions. \hfill$\square$

\paragraph{Proof of Theorem~\ref{thm:minimizers}.}
Under Assumption~\ref{ass:gauss} and \eqref{eq:bridge}, we can write
$Y-x_k=\alpha Z+C_\alpha^{1/2}\xi$ with $\xi\sim\NN(0,I)$ independent of
$Z\sim\NN(\Delta\mu,\Delta\Sigma)$. Hence $(Z,Y-x_k)$ is jointly Gaussian with
$\Cov(Z,Y)=\alpha\Delta\Sigma$ and $\Cov(Y)=\alpha^2\Delta\Sigma+C_\alpha=D_\alpha$,
and Gaussian conditioning gives
\begin{equation}\label{eq:posterior}
  \E[Z\mid Y=y]=\Delta\mu+\alpha\Delta\Sigma D_\alpha^{-1}(w-\alpha\Delta\mu),
  \qquad
  S_\alpha\coloneqq\Cov(Z\mid Y)=\Delta\Sigma-\alpha^2\Delta^2\Sigma D_\alpha^{-1}\Sigma
  =\Delta\Sigma D_\alpha^{-1}C_\alpha,
\end{equation}
where we used $D_\alpha-\alpha^2\Delta\Sigma=C_\alpha$. Moreover,
$(A^{-1}+B^{-1})^{-1}=A(A+B)^{-1}B$ with $A=\Delta\Sigma$ and
$B=C_\alpha/\alpha^2$ gives
\begin{equation}\label{eq:S}
  S_\alpha=\big(\Delta^{-1}\Sigma^{-1}+\alpha^2C_\alpha^{-1}\big)^{-1}.
\end{equation}

For~(i), we use $y-m_\alpha=w-\alpha Z$ to rewrite \eqref{eq:cond_drift} as
$u_\alpha=B_\alpha Z-\alpha\Gamma C_\alpha^{-1}w$. Taking the conditional
expectation and inserting \eqref{eq:posterior} with
$w=\alpha\Delta\mu+(w-\alpha\Delta\mu)$ gives
\begin{equation*}
  v^*=\big(\Delta B_\alpha-\alpha^2\Delta\,\Gamma C_\alpha^{-1}\big)\mu
  +\alpha\big(\Delta B_\alpha\Sigma-\Gamma C_\alpha^{-1}D_\alpha\big)D_\alpha^{-1}(w-\alpha\Delta\mu).
\end{equation*}
The first bracket equals $I$ by \eqref{eq:B_identity}. For the second one,
$\Gamma C_\alpha^{-1}D_\alpha=\alpha^2\Delta\,\Gamma C_\alpha^{-1}\Sigma+\Gamma$,
so that again by \eqref{eq:B_identity} it equals $\Sigma-\Gamma$. This proves
\eqref{eq:vstar}.

For~(ii), the residual is $r=u_\alpha-v^*=B_\alpha(Z-\E[Z\mid Y])$, since
$u_\alpha-B_\alpha Z$ is a function of $Y$. Hence
$\E[rr^\tT\mid Y]=B_\alpha S_\alpha B_\alpha$, and the conditional expectation
of the target $B_\alpha^{-1/2}rr^\tT B_\alpha^{-1/2}$ is
$B_\alpha^{1/2}S_\alpha B_\alpha^{1/2}=K^*_\alpha$, which minimizes the
Frobenius loss over all functions of $Y$. For $\rho=0$, we have
$B_\alpha=((1-\alpha)\Delta)^{-1}I$,
$D_\alpha=\alpha\Delta(\alpha\Sigma+(1-\alpha)\Gamma)$ and
$C_\alpha=\alpha(1-\alpha)\Delta\Gamma$, so that
\begin{equation*}
  K^*_\alpha=\frac{S_\alpha}{(1-\alpha)\Delta}
  =\Sigma\big(\alpha\Sigma+(1-\alpha)\Gamma\big)^{-1}\Gamma
  =\big(\Gamma^{-1}(\alpha\Sigma+(1-\alpha)\Gamma)\Sigma^{-1}\big)^{-1}
  =\big(\alpha\Gamma^{-1}+(1-\alpha)\Sigma^{-1}\big)^{-1}.
\end{equation*}
If $\Gamma$ and $\Sigma$ commute, all matrices involved commute, and
\eqref{eq:B_identity} gives
$K^*_\alpha=B_\alpha S_\alpha=\Delta^{-1}(\alpha\Delta\Gamma+\rho^2I)C_\alpha^{-1}\,\Delta\Sigma D_\alpha^{-1}C_\alpha
=\Sigma(\alpha\Delta\Gamma+\rho^2I)D_\alpha^{-1}$. \hfill$\square$

\paragraph{Proof of Corollary~\ref{cor:identifiability}.}
If $\Gamma=\Sigma$, then \eqref{eq:vstar} gives $v^*\equiv\mu$, and since
$D_\alpha=\alpha\Delta\Sigma+\rho^2I$ in this case, (ii) gives $K^*_\alpha=\Sigma$.
Conversely, if $v^*\equiv\mu$ for all $y$, the slope
$\alpha(\Sigma-\Gamma)D_\alpha^{-1}$ in \eqref{eq:vstar} vanishes, hence
$\Gamma=\Sigma$. \hfill$\square$

\paragraph{Proof of Proposition~\ref{prop:density}.}
Under the training distribution, $Y-x_k-\alpha\Delta\mu\sim\NN(0,D_\alpha)$. By
\eqref{eq:vstar},
$\E\|v^*-\mu\|^2=\alpha^2\tr[(\Sigma-\Gamma)D_\alpha^{-1}D_\alpha D_\alpha^{-1}(\Sigma-\Gamma)]$,
which is \eqref{eq:drift_error}. For $\rho=0$, we have
$D_\alpha=\alpha\Delta(\alpha\Sigma+(1-\alpha)\Gamma)$, so that the error
equals
$\frac{\alpha}{\Delta}\tr[(\Sigma-\Gamma)(\alpha\Sigma+(1-\alpha)\Gamma)^{-1}(\Sigma-\Gamma)]$.
The trace is positive unless $\Gamma=\Sigma$, and the slope of $v^*$ equals
$\Delta^{-1}(\Sigma-\Gamma)(\alpha\Sigma+(1-\alpha)\Gamma)^{-1}$. The bound for
$\rho>0$ is Proposition~\ref{prop:inflation}(i). \hfill$\square$

\begin{proposition}[Path law and self-consistency]\label{prop:pathlaw}
Let the assumptions of Theorem~\ref{thm:minimizers} hold, and let $Y$ be the
solution from Proposition~\ref{prop:guarantee}.
\begin{enumerate}
  \item[(i)] For $\alpha\in(0,1)$, we have
    $\Cov(Y_{t_k+\alpha\Delta}\mid c_k)
    =\alpha\Delta\Sigma+\rho^2I+\alpha(1-\alpha)\Delta(\Gamma-\Sigma)$. If
    $X$ is a Brownian motion with drift, the law of $X_{t_k+\alpha\Delta}$
    given $c_k$, convolved with $\NN(0,\rho^2I)$, has covariance
    $\alpha\Delta\Sigma+\rho^2I$.
  \item[(ii)] The quadratic variation of $Y$ on $[t_k,t_{k+1}]$ equals
    $\Delta\Gamma$. If $X$ is a Brownian motion with drift and
    $\Gamma\neq\Sigma$, the laws of $Y$ and $X$ on $[t_k,t_{k+1}]$ are
    therefore mutually singular.
  \item[(iii)] Let $\Gamma$ and $\Sigma$ commute. If $v^*$ is rolled out with
    the learned diffusion $K^*$ instead of $\Gamma$, the law of the state at
    $t_{k+1}$ coincides with that in Proposition~\ref{prop:guarantee} if and
    only if $\Gamma=\Sigma$.
  \item[(iv)] Let $\Gamma$ and $\Sigma$ commute. Then $\Sigma$ is the unique
    fixed point of $\Gamma\mapsto\int_0^1K^*_\alpha\,\d\alpha$ among the
    \rev{positive definite} matrices that commute with $\Sigma$, and the iteration
    $\Gamma_{n+1}=\int_0^1K^*_\alpha(\Gamma_n)\,\d\alpha$ converges to
    $\Sigma$, monotonically in each common eigendirection\rev{, from every
    positive definite $\Gamma_0$ that commutes with $\Sigma$}. For $\rho=0$, the
    asymptotic contraction factor is $1/2$\rev{, and the map extends
    continuously to $\Gamma=0$, which is a fixed point on the boundary}.
\end{enumerate}
\end{proposition}

\rev{Part~(iv) shows that refitting the bridge noise to the time-averaged
learned diffusion would also recover $\Sigma$, but only linearly, with one
training run per iteration and the factor $1/2$ for $\rho=0$; the residual
likelihood of Section~\ref{sec:ml} estimates $\Sigma$ in one step, without
training.}

\paragraph{Proof of Proposition~\ref{prop:pathlaw}.}
(i) By Proposition~\ref{prop:guarantee} and the proof of
Theorem~\ref{thm:minimizers}, $\Cov(Y_{t_k+\alpha\Delta})=D_\alpha
=\alpha^2\Delta\Sigma+\alpha(1-\alpha)\Delta\Gamma+\rho^2I$, which equals the
stated expression. For a Brownian motion with drift,
$X_{t_k+\alpha\Delta}-x_k\sim\NN(\alpha\Delta\mu,\alpha\Delta\Sigma)$.

(ii) Under Assumption~\ref{ass:gauss}, $Y$ solves a linear SDE with bounded
coefficients (proof of Proposition~\ref{prop:guarantee}). The quadratic
variation of an It\^o process with diffusion $\Gamma^{1/2}$
over an interval of length $\Delta$ is $\Delta\Gamma$ almost surely. Two laws
under which the quadratic variation takes different almost sure values are
mutually singular \citep[see, e.g.,][]{roberts2001inference}.

(iii) Since $v^*$ is affine in $y$ with slope
$A_\alpha\coloneqq\alpha(\Sigma-\Gamma)D_\alpha^{-1}$, a rollout with an
$\alpha$-dependent diffusion $G_\alpha$ is a linear SDE with Gaussian initial
law. Its mean does not depend on $G$, and its covariance $V$ solves
$\frac{\d}{\d t}V=A_\alpha V+VA_\alpha^\tT+G_\alpha$ with $V(t_k)=\rho^2I$. For
$G=\Gamma$, the solution is $V=D_\alpha$ by Proposition~\ref{prop:guarantee}.
For $G=K^*$, the difference $E\coloneqq V-D_\alpha$ solves
$\frac{\d}{\d t}E=A_\alpha E+EA_\alpha^\tT+(K^*_\alpha-\Gamma)$ with
$E(t_k)=0$. If $\Gamma$ and $\Sigma$ commute, all matrices are simultaneously
diagonalizable, and by Theorem~\ref{thm:minimizers}(ii)
\begin{equation}\label{eq:K_minus_Gamma}
  K^*_\alpha-\Gamma=(\Sigma-\Gamma)\,C_\alpha D_\alpha^{-1},
  \qquad
  K^*_\alpha-\Sigma=\alpha^2\Delta\,\Sigma(\Gamma-\Sigma)D_\alpha^{-1}.
\end{equation}
In each common eigendirection, $E$ therefore solves a scalar linear ODE whose
source term has the constant sign of the corresponding eigenvalue of
$\Sigma-\Gamma$ and does not vanish on $(0,1)$ unless this eigenvalue is zero.
By the variation of constants formula, $E(t_{k+1})\neq0$ unless
$\Gamma=\Sigma$.

(iv) Since $K^*_\alpha$ is a rational function of the commuting matrices
$\Gamma$ and $\Sigma$, all iterates are diagonal in a common eigenbasis of
$\Gamma_0$ and $\Sigma$. By \eqref{eq:K_minus_Gamma}, in each common
eigendirection with
eigenvalues $s$ of $\Sigma$ and $g\rev{{}>0}$ of $\Gamma$, the corresponding eigenvalue
$\kappa_\alpha(g)$ of $K^*_\alpha$ lies strictly between $s$ and $g$ unless
$g=s$\rev{; for $\rho=0$ and $g\to0$, it tends to $0$, since then
$D_\alpha\to\alpha^2\Delta s$}. A direct computation shows that $\kappa_\alpha$ is strictly increasing
in $g$. Hence $\bar\kappa(g)\coloneqq\int_0^1\kappa_\alpha(g)\,\d\alpha$ is
increasing, lies strictly between $s$ and $g$ for $g\neq s$, and has the unique
fixed point $s$. The iteration is therefore monotone and bounded and converges
to $s$. At the fixed point,
$\bar\kappa'(s)=\int_0^1 s\alpha^2\Delta/(\alpha\Delta s+\rho^2)\,\d\alpha$,
which equals $1/2$ for $\rho=0$ and is smaller than $1/2$ for $\rho>0$.
\hfill$\square$

\begin{proposition}[Endpoint inflation]\label{prop:inflation}
Let the assumptions of Theorem~\ref{thm:minimizers} hold with $\rho>0$.
\begin{enumerate}
  \item[(i)] The drift error \eqref{eq:drift_error} is bounded by
    $\alpha^2\|\Sigma-\Gamma\|_F^2/\rho^2$, with equality in the limit
    $\Delta\to0$.
  \item[(ii)] As $\Delta/\rho^2\to0$, uniformly in $\alpha$,
    $K^*_\alpha=\Sigma+\frac{\alpha^2\Delta}{2\rho^2}(\Gamma\Sigma+\Sigma\Gamma-2\Sigma^2)+O(\Delta^2/\rho^4)$.
    If $\Gamma$ and $\Sigma$ commute, then
    $K^*_\alpha-\Sigma=\alpha^2\Delta\Sigma(\Gamma-\Sigma)D_\alpha^{-1}$.
  \item[(iii)] Rolling out $v^*$ \rev{from $\NN(x_k,\rho^2I)$} with $K^*$ instead of $\Gamma$ yields
    $\Cov(Y_{t_{k+1}}\mid c_k)=\rho^2I+\Delta(2\Sigma-\Gamma)+O(\Delta^2/\rho^2)$
    as $\Delta/\rho^2\to0$, instead of the covariance $\rho^2I+\Delta\Sigma$ of
    Proposition~\ref{prop:guarantee}.
\end{enumerate}
The constants in the $O$-terms depend only on $\Sigma$ and $\Gamma$.
\end{proposition}

\paragraph{Proof of Proposition~\ref{prop:inflation}.}
(i) Since $D_\alpha\succeq\rho^2I$, we have $D_\alpha^{-1}\preceq\rho^{-2}I$ and
hence $\tr[(\Sigma-\Gamma)D_\alpha^{-1}(\Sigma-\Gamma)]\leq\rho^{-2}\|\Sigma-\Gamma\|_F^2$,
with equality in the limit $\Delta\to0$, where $D_\alpha\to\rho^2I$.

(ii) Write $\epsilon\coloneqq\Delta/\rho^2$. Since
$C_\alpha=\rho^2I+\alpha(1-\alpha)\Delta\Gamma$ and
$D_\alpha=\rho^2I+\Delta(\alpha^2\Sigma+\alpha(1-\alpha)\Gamma)$, we have
$C_\alpha^{-1}=\rho^{-2}(I+O(\epsilon))$ and $D_\alpha^{-1}=\rho^{-2}(I+O(\epsilon))$.
Hence \eqref{eq:B} gives
$B_\alpha=\Delta^{-1}\big(I+\alpha^2\epsilon\Gamma+O(\epsilon^2)\big)$ and
$B_\alpha^{1/2}=\Delta^{-1/2}\big(I+\tfrac12\alpha^2\epsilon\Gamma+O(\epsilon^2)\big)$,
and \eqref{eq:posterior} gives
$S_\alpha=\Delta\Sigma-\alpha^2\Delta^2\Sigma D_\alpha^{-1}\Sigma
=\Delta\big(\Sigma-\alpha^2\epsilon\Sigma^2+O(\epsilon^2)\big)$. Inserting both
into $K^*_\alpha=B_\alpha^{1/2}S_\alpha B_\alpha^{1/2}$ yields the expansion.
The formula for commuting $\Gamma$ and $\Sigma$ is \eqref{eq:K_minus_Gamma}.

(iii) Let $A_\alpha\coloneqq\alpha(\Sigma-\Gamma)D_\alpha^{-1}$ be the slope of
$v^*$. As in the proof of Proposition~\ref{prop:pathlaw}(iii), the covariance
of the rollout solves $\frac{\d}{\d t}V=A_\alpha V+VA_\alpha^\tT+K^*_\alpha$
with $V(t_k)=\rho^2I$. Since
$A_\alpha=\alpha\rho^{-2}(\Sigma-\Gamma)+O(\epsilon/\rho^2)$ and
$K^*_\alpha=O(1)$, Gr\"onwall's inequality gives $V(t)=\rho^2I+O(\Delta)$ on
$[t_k,t_{k+1}]$, and hence
$A_\alpha V+VA_\alpha^\tT=2\alpha(\Sigma-\Gamma)+O(\epsilon)$. Together with
$K^*_\alpha=\Sigma+O(\epsilon)$ from (ii), integration over $[t_k,t_{k+1}]$
with $\d t=\Delta\,\d\alpha$ yields
$V(t_{k+1})-\rho^2I=\Delta\int_0^1\big(2\alpha(\Sigma-\Gamma)+\Sigma\big)\,\d\alpha
+O(\Delta\epsilon)=\Delta(2\Sigma-\Gamma)+O(\Delta^2/\rho^2)$. \hfill$\square$

\rev{
Generated paths start each interval at the observed point, or at the end of
the previous interval, rather than in $\NN(x_k,\rho^2I)$; otherwise the
inflation would add $\rho^2I$ to the covariance on every interval. The next
result describes the transition law of this rollout.

\begin{proposition}[Generation from the observed point]\label{prop:pointstart}
Let the assumptions of Theorem~\ref{thm:minimizers} hold with $\rho>0$, and let
$Y$ solve $\d Y_t=v^*(t,Y_t,c_k)\,\d t+\Gamma^{1/2}\,\d W_t$ on
$[t_k,t_{k+1}]$ with $Y_{t_k}=x_k$. Then $Y_{t_{k+1}}$ is Gaussian with mean
$x_k+\Delta\mu$ and a covariance $V$ with the following properties.
\begin{enumerate}
  \item[(i)] If $\Gamma=\Sigma$, then $V=\Delta\Sigma$.
  \item[(ii)] If $\Gamma$ and $\Sigma$ commute, then in each common
    eigendirection, with eigenvalues $s$ of $\Sigma$ and $g$ of $\Gamma$,
    \begin{equation}\label{eq:pointstart}
      V=(\Delta s+\rho^2)\Big(1-\exp\Big(-\Delta g\int_0^1
      \frac{\d\alpha}{\Delta(\alpha^2s+\alpha(1-\alpha)g)+\rho^2}\Big)\Big),
    \end{equation}
    and $V-\Delta s$ has the sign of $g-s$.
  \item[(iii)] $V=\Delta\Gamma+O(\Delta^2/\rho^2)$ as $\Delta/\rho^2\to0$,
    with a constant that depends only on $\Sigma$ and $\Gamma$.
  \item[(iv)] $\|V-\Delta\Sigma\|\leq(e^{2L}-1)\rho^2$ in the spectral norm, with
    $L\coloneqq\|\Sigma-\Gamma\|/\min(\lambda_{\min}(\Sigma),\lambda_{\min}(\Gamma))$,
    so that the error vanishes relative to $\Delta\Sigma$ as $\rho^2/\Delta\to0$.
\end{enumerate}
\end{proposition}

\paragraph{Proof of Proposition~\ref{prop:pointstart}.}
By Theorem~\ref{thm:minimizers}(i), $v^*=\mu+A_\alpha(y-x_k-\alpha\Delta\mu)$
with $A_\alpha\coloneqq\alpha(\Sigma-\Gamma)D_\alpha^{-1}$, so that $Y$ solves a
linear SDE. Its mean solves $\frac{\d}{\d\alpha}m=\Delta\mu+\Delta
A_\alpha(m-x_k-\alpha\Delta\mu)$ with $m(0)=x_k$, which $m=x_k+\alpha\Delta\mu$
solves. Its covariance solves $\frac{\d}{\d\alpha}V=\Delta(A_\alpha
V+VA_\alpha^\tT+\Gamma)$ with $V(0)=0$, the equation that $D_\alpha$ solves with
$D_0=\rho^2I$ (Propositions~\ref{prop:guarantee} and~\ref{prop:pathlaw}).
Hence $E\coloneqq D-V$ solves $\frac{\d}{\d\alpha}E=\Delta(A_\alpha
E+EA_\alpha^\tT)$ with $E(0)=\rho^2I$, so that
$V=D_1-\rho^2\Phi\Phi^\tT=\Delta\Sigma+\rho^2(I-\Phi\Phi^\tT)$, where $\Phi$
solves $\frac{\d}{\d\alpha}\Phi=\Delta A_\alpha\Phi$ on $[0,1]$ with
$\Phi(0)=I$, evaluated at $\alpha=1$. (i) For $\Gamma=\Sigma$, $A_\alpha=0$ and
$\Phi=I$. (ii) In a common eigendirection, $\Phi=\exp(\int_0^1\Delta
a_\alpha\,\d\alpha)$ with $a_\alpha=\alpha(s-g)/d_\alpha$ and
$d_\alpha=\Delta(\alpha^2s+\alpha(1-\alpha)g)+\rho^2$. Since
$\partial_\alpha d_\alpha=\Delta(g+2\alpha(s-g))$, we have
$2\Delta\alpha(s-g)=\partial_\alpha d_\alpha-\Delta g$, hence
$\rho^2\Phi^2=\rho^2(d_1/d_0)\exp(-\Delta g\int_0^1d_\alpha^{-1}\,\d\alpha)$
with $d_1=\Delta s+\rho^2$ and $d_0=\rho^2$, which gives~\eqref{eq:pointstart}.
The function $g\mapsto g\int_0^1d_\alpha^{-1}\,\d\alpha$ has the derivative
$\int_0^1(\Delta\alpha^2s+\rho^2)d_\alpha^{-2}\,\d\alpha>0$, so that $V$ is
strictly increasing in $g$, and $V=\Delta s$ for $g=s$ by (i). (iii) Since
$D_\alpha\succeq\rho^2I$, $\|\Delta A_\alpha\|\leq\Delta\|\Sigma-\Gamma\|/\rho^2$,
and Gr\"onwall's inequality gives $\|V\|\leq C\Delta$ on $[0,1]$ for
$\Delta/\rho^2\leq1$. Hence $\frac{\d}{\d\alpha}V=\Delta\Gamma+O(\Delta^2/\rho^2)$,
and integration over $[0,1]$ gives (iii). (iv) Since $\Sigma,\Gamma\succeq mI$
with $m\coloneqq\min(\lambda_{\min}(\Sigma),\lambda_{\min}(\Gamma))$, we have
$D_\alpha\succeq\alpha\Delta mI$, hence $\|\Delta A_\alpha\|\leq L$. By
Gr\"onwall's inequality, $\|\Phi(\alpha)\|\leq e^{L\alpha}$, so that
$\|\Phi-I\|\leq\int_0^1\|\Delta A_\alpha\Phi(\alpha)\|\,\d\alpha\leq\int_0^1Le^{L\alpha}\,\d\alpha=e^L-1$,
and since $\Phi\Phi^\tT-I=(\Phi-I)\Phi^\tT+(\Phi-I)^\tT$, we obtain
$\|V-\Delta\Sigma\|=\rho^2\|\Phi\Phi^\tT-I\|\leq(e^L-1)(e^L+1)\rho^2=(e^{2L}-1)\rho^2$. \hfill$\square$

For $\Gamma\neq\Sigma$, the inflation thus bounds the drift error
(Proposition~\ref{prop:inflation}) by giving up the transition guarantee: as
$\Delta/\rho^2$ decreases, the generated transitions move from the correct
covariance $\Delta\Sigma$ to $\Delta\Gamma$. The relative error depends on
$\Delta$ and $\rho$ only through $\rho^2/(\Delta\Sigma)$ and on the noise only
through $\Gamma/\Sigma$; for $\Gamma=2\Sigma$ it is $0.7\%$, $7\%$, $42\%$ and
$88\%$ at $\rho^2/(\Delta\Sigma)=0.01$, $0.1$, $1$ and $10$
(Figure~\ref{fig:rb4_app}b).
}

\begin{figure}[ht]
  \centering
  \includegraphics[width=0.9\textwidth]{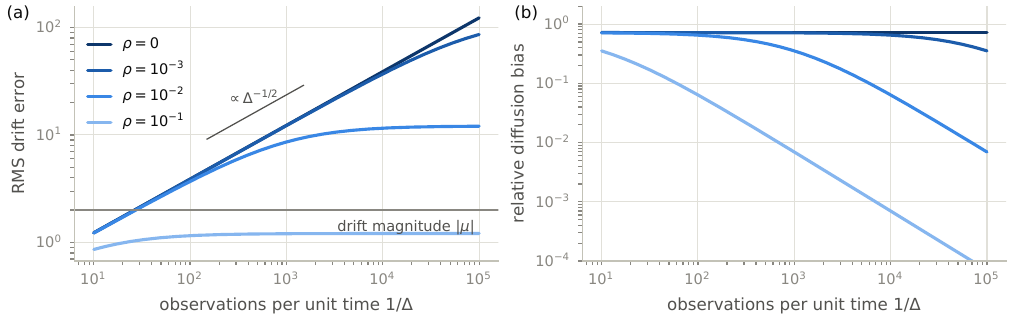}
  \caption{Population error of bridge matching for Brownian motion with drift
  $\mu=2$, volatility $\Sigma=0.09$ and bridge noise $\Gamma=0.3$, as a
  function of the observation density $1/\Delta$ for several endpoint
  inflations $\rho$ (Theorem~\ref{thm:minimizers},
  Proposition~\ref{prop:density} and Proposition~\ref{prop:inflation}). (a)
  Root-mean-square drift error, averaged over $\alpha\in(0,1)$. Without
  inflation, it grows like $\Delta^{-1/2}$; with inflation, it saturates at a
  level proportional to $1/\rho$. (b) Relative bias of the learned diffusion
  $|K^*_\alpha-\Sigma|/\Sigma$, averaged over $\alpha$. Without inflation, it
  does not depend on $\Delta$; with inflation, it vanishes once
  $\Delta\max(\Sigma,\Gamma)\ll\rho^2$. For $\Gamma=\Sigma$, both quantities vanish
  identically for all $\Delta$ and $\rho$.}
  \label{fig:density}
\end{figure}

\begin{proposition}[The loss favors vanishing noise]\label{prop:loss}
Let the assumptions of Theorem~\ref{thm:minimizers} hold.
\begin{enumerate}
  \item[(i)] The minimal next-point loss $\tr S_\alpha$ is strictly
    increasing in $\Gamma$ with respect to the Loewner order, for every
    $\alpha\in(0,1)$ and $\rho\geq0$, and it converges to its infimum as
    $\Gamma\to0$.
  \item[(ii)] The minimal drift loss equals $\tr(B_\alpha S_\alpha B_\alpha)$.
    For $\rho=0$, it equals $\tr S_\alpha/((1-\alpha)\Delta)^2$, so that (i)
    applies. For isotropic bridge noise $\Gamma=\gamma I$ and every
    $\rho\geq0$, it is strictly increasing in $\gamma$ and converges to its
    infimum as $\gamma\to0$.
\end{enumerate}
\end{proposition}

\paragraph{Proof of Proposition~\ref{prop:loss}.}
(i) If $\Gamma_1\preceq\Gamma_2$ with $\Gamma_1\neq\Gamma_2$, then
$C_\alpha(\Gamma_1)\preceq C_\alpha(\Gamma_2)$ with
$C_\alpha(\Gamma_1)\neq C_\alpha(\Gamma_2)$. Since matrix inversion is strictly
decreasing in the Loewner order, \eqref{eq:S} shows
$S_\alpha(\Gamma_1)\preceq S_\alpha(\Gamma_2)$ with
$S_\alpha(\Gamma_1)\neq S_\alpha(\Gamma_2)$, hence
$\tr S_\alpha(\Gamma_1)<\tr S_\alpha(\Gamma_2)$. As $\Gamma\to0$, we have
$C_\alpha\to\rho^2I$, and $S_\alpha$ converges to
$(\Delta^{-1}\Sigma^{-1}+\alpha^2\rho^{-2}I)^{-1}$ for $\rho>0$ and to $0$ for
$\rho=0$.

(ii) By the proof of Theorem~\ref{thm:minimizers}(ii),
$r=B_\alpha(Z-\E[Z\mid Y])$, so that the minimal drift loss is
$\E\|r\|^2=\tr(B_\alpha S_\alpha B_\alpha)$. For $\rho=0$, we have
$B_\alpha=((1-\alpha)\Delta)^{-1}I$. For $\Gamma=\gamma I$, we have
$B_\alpha=b(\gamma)I$ with
$b(\gamma)=\Delta^{-1}+\alpha^2\gamma/(\alpha(1-\alpha)\Delta\gamma+\rho^2)$,
which is nondecreasing in $\gamma$. Hence
$\tr(B_\alpha S_\alpha B_\alpha)=b(\gamma)^2\tr S_\alpha$ is strictly increasing
by (i), and it converges to its infimum as $\gamma\to0$, where
$b(\gamma)\to\Delta^{-1}$ for $\rho>0$, and $S_\alpha$ converges as in (i). \hfill$\square$

\begin{lemma}[Bridge residuals]\label{lem:residuals}
Let $X$ be a Brownian motion with drift $\mu$ and volatility $\Sigma$,
observed at times that are independent of $X$. Conditionally on the
observation times, $r_k\sim\NN(0,a_k\Sigma)$, the residual $r_k$ is
independent of $(x_{k-1},x_{k+1})$, and its law does not depend on $\mu$.
Residuals $r_k$ and $r_l$ with $|k-l|\geq2$ are independent.
\end{lemma}

\paragraph{Proof of Lemma~\ref{lem:residuals}.}
Let $\delta_1\coloneqq t_k-t_{k-1}$, $\delta_2\coloneqq t_{k+1}-t_k$, and let
$A\coloneqq x_k-x_{k-1}\sim\NN(\delta_1\mu,\delta_1\Sigma)$ and
$B\coloneqq x_{k+1}-x_k\sim\NN(\delta_2\mu,\delta_2\Sigma)$ be the independent
increments. Then $r_k=(\delta_2A-\delta_1B)/(\delta_1+\delta_2)$, which has
mean zero and covariance
$(\delta_2^2\delta_1+\delta_1^2\delta_2)\Sigma/(\delta_1+\delta_2)^2=a_k\Sigma$.
Moreover, $\Cov(r_k,A+B)=0$, so that the jointly Gaussian $r_k$ and
$x_{k+1}-x_{k-1}=A+B$ are independent, and both are independent of $x_{k-1}$.
For $|k-l|\geq2$, the residuals depend on increments over disjoint intervals.
\hfill$\square$

\paragraph{Proof of Proposition~\ref{prop:ml}.}
For a positive definite matrix $M$, the function
$G\mapsto\log\det G+\tr(G^{-1}M)$ on positive definite matrices is uniquely
minimized by $G=M$. Conditioning the integrand of \eqref{eq:nll} on
$\hat c_k$ therefore shows that $\Gamma^*$ minimizes \eqref{eq:nll} whenever
it is positive definite. We condition on the observation times throughout, which
does not change the law of the path. With $\delta_1\coloneqq t_k-t_{k-1}$ and
$\delta_2\coloneqq t_{k+1}-t_k$, let $w(s)\coloneqq\delta_2/(\delta_1+\delta_2)$
for $s\in[t_{k-1},t_k)$ and $w(s)\coloneqq-\delta_1/(\delta_1+\delta_2)$ for
$s\in[t_k,t_{k+1})$. Then $r_k=\int w(s)\,\d X_s$ over $[t_{k-1},t_{k+1}]$, and
\begin{equation*}
  \int w(s)\,\d s=0,\qquad\int|w(s)|\,\d s=2a_k,\qquad\int w(s)^2\,\d s=a_k.
\end{equation*}

(i) Given its drift and volatility, each series is a Brownian motion whose
increments after $t_{k-1}$ are independent of the observations up to $t_{k-1}$.
By Lemma~\ref{lem:residuals}, $r_k\sim\NN(0,a_k\Sigma)$ is then conditionally
independent of $x_{k+1}-x_{k-1}$ and of these observations, of which $\hat c_k$
is a function, so that $\E[r_kr_k^\tT/a_k\mid\hat c_k,\mu,\Sigma]=\Sigma$. Since
$\Sigma$ is determined by $\hat c_k$, the tower property gives $\Gamma^*=\Sigma$.

(ii) We fix a triple and write $u\coloneqq x_{k-1}$, $\tau\coloneqq t_{k-1}$,
$\bar\delta\coloneqq t_{k+1}-t_{k-1}$ and $Z\coloneqq x_{k+1}-u$. We condition
on the observations up to $\tau$, which by the Markov property amounts to
conditioning on $X_\tau=u$. The constants $K$ below depend only on the bounds,
on $d$ and on $T$, and may change from line to line.

\emph{Step 1: $\|\E[r_kr_k^\tT]/a_k-\Sigma(\tau,u)\|\leq K\bar\delta$.} Write
$r_k=D_0+D_1+I$ with
\begin{equation*}
  D_0\coloneqq\int w(s)\,b(s,u)\,\d s,\quad
  D_1\coloneqq\int w(s)\big(b(s,X_s)-b(s,u)\big)\,\d s,\quad
  I\coloneqq\int w(s)\,\sigma(s,X_s)\,\d W_s.
\end{equation*}
By the It\^o isometry, $\E[II^\tT]=\int w(s)^2\,\E[\Sigma(s,X_s)]\,\d s$, and by
It\^o's formula, whose stochastic integral is a martingale since $\sigma$ and
$\nabla_x\Sigma$ are bounded,
$\|\E[\Sigma(s,X_s)]-\Sigma(\tau,u)\|\leq(s-\tau)\sup\|(\partial_t+\mathcal L)\Sigma\|$
with the generator $\mathcal L$ of $X$. Hence
$\|\E[II^\tT]-a_k\Sigma(\tau,u)\|\leq Ka_k\bar\delta$. The term $D_0$ is
deterministic, so that $\E[D_0I^\tT]=0$, and $\|D_0\|\leq2a_k\|b\|_\infty$.
Since $\E\|X_s-u\|^2\leq K(s-\tau)$ and $b$ is Lipschitz continuous,
$\E\|D_1\|^2\leq Ka_k^2\bar\delta$, and $\E\|I\|^2\leq Ka_k$. By the
Cauchy--Schwarz inequality, the remaining terms of $\E[r_kr_k^\tT]$ are bounded
by $K(a_k^2+a_k^{3/2}\bar\delta^{1/2})\leq Ka_k\bar\delta$, since
$a_k\leq\bar\delta$.

\emph{Step 2: $\|\E[r_kr_k^\tT Z_j]\|\leq Ka_k\bar\delta$ for every coordinate
$Z_j$ of $Z$.} Let $r^0\coloneqq\sigma(\tau,u)\int w(s)\,\d W_s$ and
$Z^0\coloneqq\sigma(\tau,u)(W_{t_{k+1}}-W_\tau)$. They are jointly Gaussian
with mean zero and $\Cov(r^0,Z^0)=\Sigma(\tau,u)\int w(s)\,\d s=0$, hence
independent, so that $\E[r^0(r^0)^\tT Z^0_j]=0$. By the
Burkholder--Davis--Gundy inequality and the Lipschitz continuity of $b$ and
$\sigma$, the remainders $r^1\coloneqq r_k-r^0$ and $Z^1\coloneqq Z-Z^0$ satisfy
$\E\|r^1\|^4\leq Ka_k^2\bar\delta^2$ and $\E\|Z^1\|^2\leq K\bar\delta^2$, while
$\E\|r^0\|^4\leq Ka_k^2$ and $\E\|Z\|^4\leq K\bar\delta^2$. Expanding
$r_kr_k^\tT Z_j$ and bounding every term except $r^0(r^0)^\tT Z^0_j$ by
H\"older's inequality gives the claim; for instance,
$\|\E[r^0(r^1)^\tT Z_j]\|\leq(\E\|r^0\|^4)^{1/4}(\E\|r^1\|^4)^{1/4}(\E Z_j^2)^{1/2}\leq Ka_k\bar\delta$.

\emph{Step 3.} Let $\|\varphi\|_{C^2_b}$ denote the sum of the suprema of
$\varphi$ and its derivatives up to order two. Since $\hat m_k=u+cZ$ with
$c\coloneqq\delta_1/(\delta_1+\delta_2)$, Taylor's theorem gives
$\varphi(\hat m_k)=\varphi(u)+c\nabla\varphi(u)^\tT Z+R$ with
$|R|\leq\frac12\|\varphi\|_{C^2_b}\|Z\|^2$. By Steps~1 and~2 and
$\E[\|r_k\|^2\|Z\|^2]\leq(\E\|r_k\|^4\,\E\|Z\|^4)^{1/2}\leq Ka_k\bar\delta$,
\begin{equation*}
  \big\|\E[r_kr_k^\tT\varphi(\hat m_k)]/a_k-\Sigma(\tau,u)\varphi(u)\big\|
  \leq K\|\varphi\|_{C^2_b}\bar\delta.
\end{equation*}
The same expansion of $\psi\coloneqq\Sigma(t_k,\cdot)\varphi$, whose norm is
at most $K\|\varphi\|_{C^2_b}$, together with $\|\E Z\|\leq\|b\|_\infty\bar\delta$,
$\E\|Z\|^2\leq K\bar\delta$ and the Lipschitz continuity of $\Sigma$ in $t$,
gives $\|\E[\Sigma(t_k,\hat m_k)\varphi(\hat m_k)]-\Sigma(\tau,u)\varphi(u)\|\leq
K\|\varphi\|_{C^2_b}\bar\delta$. Subtracting, averaging over the triples and using
$\E[\Gamma^*(\hat c_k)\varphi(\hat m_k)]=\E[r_kr_k^\tT\varphi(\hat m_k)/a_k]$,
which holds since $\varphi(\hat m_k)$ is a function of $\hat c_k$, gives~(ii).

Under the hypothesis of~(i), and if the drift is also determined by $c_k$,
Assumption~\ref{ass:gauss} holds on every interval with $\Sigma=\Gamma^*(c_k)$,
so that Theorem~\ref{thm:minimizers} and
Corollary~\ref{cor:identifiability} give the consequence stated after the
proposition; in case~(ii), the weak convergence follows from the bound.
\hfill$\square$

\paragraph{Input of the volatility network.}
Evaluating $\Gamma_\phi$ at the first point $x_{k-1}$ of the triple instead of
$\hat m_k$ measures the volatility at $t_k$ from the state at $t_{k-1}$. For
geometric Brownian motion with $b(x)=2x$ and $\sigma(x)=0.3x$, simulated exactly
and observed at 11, 26 or 101 of 101 time points in $[0,1]$ as in
Section~\ref{sec:experiments},
the minimizer over functions of $x_{k-1}$ has a relative bias, averaged over the
triples and computed numerically, of $103\%$, $21\%$ and $4\%$, against $11\%$,
$1\%$ and below $0.1\%$ for $\hat m_k$.

\begin{lemma}[Pooled estimator]\label{lem:pooled}
Let the pairs of paths and observation times be independent and identically
distributed across series, with at least three observations and
$\E[n_i]<\infty$. Let each path be a Brownian motion with drift $\mu_i$ and
volatility $\Sigma_i$, where $\E\|\Sigma_i\|<\infty$ and the observation times
are independent of the path and of $(\mu_i,\Sigma_i)$. Then
$\hat\Gamma\to\E[\Sigma_1]$ almost surely as $N\to\infty$. If $\Sigma_i=\Sigma$
for all $i$, then moreover $\E[\hat\Gamma]=\Sigma$.
\end{lemma}

\paragraph{Proof of Lemma~\ref{lem:pooled}.}
By Lemma~\ref{lem:residuals}, applied given $(\mu_i,\Sigma_i)$, every summand
$r^i_k(r^i_k)^\tT/a^i_k$ has conditional expectation $\Sigma_i$ given the
observation times and $(\mu_i,\Sigma_i)$. For a common $\Sigma$, the
conditional expectation of $\hat\Gamma$ given the times is therefore $\Sigma$,
hence $\E[\hat\Gamma]=\Sigma$. In general, write
$\hat\Gamma=(\frac1N\sum_iQ_i)/(\frac1N\sum_i(n_i-1))$ with
$Q_i\coloneqq\sum_kr^i_k(r^i_k)^\tT/a^i_k$. The pairs $(Q_i,n_i)$ are
independent and identically distributed, and
$\E[Q_1]=\E[n_1-1]\,\E[\Sigma_1]$ is finite, since the times are independent of
the parameters. The strong law of large numbers therefore gives
$\hat\Gamma\to\E[\Sigma_1]$ almost surely. \hfill$\square$

\rev{
\begin{lemma}[Residuals under measurement noise]\label{lem:noise}
Let $X$ be a Brownian motion with drift $\mu$ and volatility $\Sigma$, observed
as $y_j=x_j+\epsilon_j$ with independent $\epsilon_j\sim\NN(0,R)$ that are
independent of $X$, at times that are independent of $X$ and of the noise, and
let $r_k$ be the
residual~\eqref{eq:residual} of the observations $y$. With
$\delta_1\coloneqq t_k-t_{k-1}$ and $\delta_2\coloneqq t_{k+1}-t_k$, conditionally
on the times,
\begin{equation*}
  r_k\sim\NN(0,a_k\Sigma+b_kR),\qquad
  b_k\coloneqq1+\frac{\delta_1^2+\delta_2^2}{(\delta_1+\delta_2)^2}\in\big[\tfrac32,2\big),
\end{equation*}
with $b_k=\frac32$ for $\delta_1=\delta_2$. On a regular grid of spacing $\Delta$,
the triples $(k-s,k,k+s)$ of stride $s$ have
$\E[r_kr_k^\tT]=\frac{s\Delta}{2}\Sigma+\frac32R$, and, for series that are
independent and identically distributed, the pooled estimate of the adjacent
triples converges to $\Sigma+3R/\Delta$.
\end{lemma}

\paragraph{Proof of Lemma~\ref{lem:noise}.}
The residual of the observations is the residual of the path plus
$e_k\coloneqq\epsilon_k-(\delta_2\epsilon_{k-1}+\delta_1\epsilon_{k+1})/(\delta_1+\delta_2)$,
which is independent of it and has covariance
$R\,(1+(\delta_2^2+\delta_1^2)/(\delta_1+\delta_2)^2)=b_kR$. The path's residual
is $\NN(0,a_k\Sigma)$ by Lemma~\ref{lem:residuals}. The bounds follow from
$\frac12(\delta_1+\delta_2)^2\leq\delta_1^2+\delta_2^2<(\delta_1+\delta_2)^2$.
A triple of stride $s$ has $\delta_1=\delta_2=s\Delta$, hence $a_k=s\Delta/2$ and
$b_k=\frac32$, and the pooled estimate converges to
$\E[r_kr_k^\tT]/a_k=\Sigma+3R/\Delta$ for $s=1$ by the law of large numbers, as in
Lemma~\ref{lem:pooled}. \hfill$\square$

The noise therefore enters the residuals with a weight that does not shrink
with the spacing, and the learned noise is too large by $b_kR/a_k$ on average.
Two strides on a regular grid, or the varying spacings of an irregular one,
separate $\Sigma$ from $R$. In the setting of the lemma, every term of the
composite likelihood~\eqref{eq:nll} with the variance $a_k\Gamma+b_kR'$, for a
constant $\Gamma$ and a parameter $R'$, is the Gaussian likelihood of $r_k$ and is
minimized at $a_k\Gamma+b_kR'=a_k\Sigma+b_kR$, so that $(\Sigma,R)$ is the unique
minimizer as soon as $a_k/b_k$ takes two values. The residuals of overlapping
triples are correlated, which, as for the adjacent triples of~\eqref{eq:nll},
does not affect the consistency of a composite likelihood. With the noise,
$\hat m_k$ and $r_k$ are no longer independent; for a state-dependent
$\Gamma_\phi(\hat c_k)$, this adds a bias that is small when $R$ is small
against the variance of the states.
}

\section{Next-Point Parametrization and Training without Inflation}
\label{app:nextpoint}
TFM mostly regresses a network $\hat x_\theta(t,y,c_k)$ onto the next
observation $x_{k+1}$ instead of the drift. By \eqref{eq:cond_drift}, the
conditional drift is affine in $x_{k+1}$,
$u_\alpha(y\mid x_k,x_{k+1})=B_\alpha x_{k+1}+f_\alpha(y,x_k)$ with $B_\alpha$
from \eqref{eq:B} and a function $f_\alpha$ that does not depend on $x_{k+1}$.
The parametrization $v_\theta=B_\alpha\hat x_\theta+f_\alpha$ therefore turns
the drift loss into the weighted next-point loss $\E\|B_\alpha(\hat x_\theta-x_{k+1})\|^2$,
in which the squared error carries the weight $B_\alpha^2$, the scalar
$((1-\alpha)\Delta)^{-2}$ for $\rho=0$
\citep[cf.][Prop.~3.3]{zhang2024trajectory}; see also
Proposition~\ref{prop:loss}(ii).

\begin{lemma}[Next-point minimizer]\label{lem:nextpoint}
Under the assumptions of Theorem~\ref{thm:minimizers}, the minimizer of the
next-point loss $\E\|\hat x_\theta(t,Y,c_k)-x_{k+1}\|^2$ is
$\E[x_{k+1}\mid Y=y,c_k]$, and the minimal loss is $\tr S_\alpha$ with the
posterior covariance $S_\alpha$ from \eqref{eq:posterior} and \eqref{eq:S}.
\end{lemma}

\paragraph{Proof of Lemma~\ref{lem:nextpoint}.}
The next-point loss is minimized by the conditional mean, and its minimal
value is the trace of the conditional covariance
$\Cov(x_{k+1}\mid Y)=\Cov(Z\mid Y)=S_\alpha$, which does not depend on $y$ by
\eqref{eq:posterior}. \hfill$\square$

\paragraph{Uncertainty heads.}
The uncertainty loss of \citet[Sec.~3.4]{zhang2024trajectory} regresses onto
the squared error of the next-point prediction. By
Lemma~\ref{lem:nextpoint}, it learns the posterior covariance $S_\alpha$ of
$x_{k+1}$, which for $\rho=0$ equals
$(1-\alpha)\Delta\,\Sigma(\alpha\Sigma+(1-\alpha)\Gamma)^{-1}\Gamma$. It thus
scales with the remaining time $(1-\alpha)\Delta$ and vanishes at the next
observation, so that it is not an instantaneous volatility. Rescaled as
$B_\alpha^{1/2}S_\alpha B_\alpha^{1/2}$, which equals $S_\alpha/((1-\alpha)\Delta)$
for $\rho=0$, it becomes the learned diffusion $K^*_\alpha$ of
Theorem~\ref{thm:minimizers}(ii).

\rev{\paragraph{Training without inflation.}
For $\rho=0$, the target $u_\alpha=(x_{k+1}-Y)/((1-\alpha)\Delta)$ has the
conditional covariance $B_\alpha S_\alpha B_\alpha$, which grows like
$\Gamma/((1-\alpha)\Delta)$ as $\alpha\to1$ (proof of
Proposition~\ref{prop:loss}). The drift loss~\eqref{eq:drift_loss} is
therefore infinite in expectation over $\alpha\sim\mathcal U(0,1)$, and its
stochastic gradients have infinite variance, although $v^*$ is bounded on the
closed interval. A rollout with Euler step $h$ evaluates the drift only at
$\alpha\leq1-h/\Delta$, so that restricting the training times to
$[t_k,t_{k+1}-h]$ leaves $v^*$ unchanged where it is used and makes the loss
finite.
The next-point loss of TFM weights the squared drift error by
$((1-\alpha)\Delta)^2$ instead, which removes the
divergence but leaves the drift near the end of the intervals nearly
unconstrained. For $\rho>0$, the conditional covariance is bounded.
Appendix~\ref{app:res_misspec} compares these variants with trained networks.}

\section{Noise from Single Triples}
\label{app:persample}
\begin{proposition}[Independent bridge noise]\label{prop:persample}
Let Assumption~\ref{ass:gauss} hold, let $\rho=0$ and $\alpha\in(0,1)$, and let
the bridge state be $Y=x_k+\alpha Z+(\alpha(1-\alpha)\Delta)^{1/2}N$ with
$Z\coloneqq x_{k+1}-x_k$ and a random vector $N$ with $\E\|N\|<\infty$ that is
independent of $Z$ given $c_k$. Then the minimizer of the drift loss satisfies
$v^*\equiv\mu$ if and only if $N\sim\NN(0,\Sigma)$ given $c_k$. In particular, a
random noise level $G$ that is independent of $Z$ given $c_k$, with
$N=G^{1/2}\xi$ and $\xi\sim\NN(0,I)$ independent of $(G,Z)$, yields $v^*\equiv\mu$
only if $G=\Sigma$ almost surely.
\end{proposition}

\paragraph{Proof of Proposition~\ref{prop:persample}.}
We condition on $c_k$ throughout and write $Z'\coloneqq Z-\Delta\mu$,
$g\coloneqq(\alpha(1-\alpha)\Delta)^{1/2}$ and $W\coloneqq Y-x_k=\alpha Z+gN$. For
$\rho=0$, the conditional drift is $u_\alpha=(Z-W)/((1-\alpha)\Delta)$, so that
$v^*\equiv\mu$ is equivalent to $\E[(1-\alpha)Z'-gN\mid\alpha Z'+gN]=0$, that is,
to $\E[((1-\alpha)Z'-gN)\,e^{is^\tT(\alpha Z'+gN)}]=0$ for all $s\in\R^d$. The
characteristic function $\varphi_{Z'}(u)=\exp(-\Delta u^\tT\Sigma u/2)$ of $Z'$
satisfies $\E[Z'e^{iu^\tT Z'}]=i\Delta\Sigma u\,\varphi_{Z'}(u)$, and the
characteristic function $\varphi_N$ of $N$ is differentiable with
$\E[Ne^{iv^\tT N}]=-i\nabla\varphi_N(v)$. By independence, the condition becomes
$\varphi_{Z'}(\alpha s)\big((1-\alpha)\alpha\Delta\Sigma s\,\varphi_N(gs)+g\nabla\varphi_N(gs)\big)=0$,
and with $v=gs$ and $g^2=\alpha(1-\alpha)\Delta$ this reads
$\nabla\varphi_N(v)=-\Sigma v\,\varphi_N(v)$ for all $v\in\R^d$. Along rays,
$t\mapsto\varphi_N(tv)$ solves a linear ordinary differential equation with
$\varphi_N(0)=1$, so that $\varphi_N(v)=\exp(-v^\tT\Sigma v/2)$, i.e.,
$N\sim\NN(0,\Sigma)$. The converse is Theorem~\ref{thm:minimizers}(i) with
$\Gamma=\Sigma$. For $N=G^{1/2}\xi$, we have $\varphi_N(v)=\E[\exp(-v^\tT Gv/2)]$,
and $\varphi_N(tv)=\exp(-t^2v^\tT\Sigma v/2)$ for all $t$ forces
$v^\tT Gv=v^\tT\Sigma v$ almost surely by the uniqueness of the Laplace
transform, hence $G=\Sigma$ almost surely. \hfill$\square$

\paragraph{Quantification.}
Let $d=1$, and let $G=\Sigma q$ be the estimate from the midpoint of a triple
whose outer points are the bridge endpoints, so that $q\sim\chi^2_1$ is
independent of the endpoints by Lemma~\ref{lem:residuals}\rev{, as
Proposition~\ref{prop:persample} requires}. Given $q$, the
minimizer of Theorem~\ref{thm:minimizers}(i) applies with $\Gamma=\Sigma q$, and
averaging over the conditional law of $q$ given the bridge state yields
\begin{equation}\label{eq:vstar_mixture}
  v^*(t,y,c_k)=\mu+\Big(\frac{\alpha\Sigma}{\Delta}\Big)^{1/2}h_\alpha(z),\qquad
  h_\alpha(z)=z\,\E\Big[\frac{1-q}{\alpha+(1-\alpha)q}\,\Big|\,z\Big],
\end{equation}
with $z\coloneqq(y-x_k-\alpha\Delta\mu)/(\alpha\Delta\Sigma)^{1/2}$ and the
conditional density of $q$ given $z$ proportional to
$\chi^2_1(q)\,\NN(z;0,\alpha+(1-\alpha)q)$. The function $h_\alpha$ depends only on
$\alpha$. Near $z=0$, the posterior favors small $q$, and $h_\alpha$ has
positive slope ($0.86$ for $\alpha=1/2$); for $|z|\to\infty$, it favors large $q$,
and $h_\alpha(z)/z\to-1/(1-\alpha)$. Numerical integration gives the
root-mean-square drift error $0.376\,(\Sigma/\Delta)^{1/2}$ under the training
distribution, the same as for a fixed bridge noise $0.52\Sigma$ or $1.58\Sigma$ by
Proposition~\ref{prop:density}. \rev{Although $\E[q]=1$, the per-sample noise is
thus as harmful as these misspecified constant noises, and its error likewise
grows like $\Delta^{-1/2}$ as the observations become denser.} If the noise
comes instead\rev{, as in the experiments,} from \rev{a triple that contains the
bridge endpoints, such as} $(k-1,k,k+1)$ for the interval $[t_k,t_{k+1}]$, it is
correlated with $Z$, and
numerical integration gives the root-mean-square error
$0.51\,(\Sigma/\Delta)^{1/2}$ under the training distribution ($0.43$ under the
law of the data), growing toward $\alpha=1$\rev{, for equal spacings
$t_k-t_{k-1}=t_{k+1}-t_k=\Delta$; the constants depend on the ratio
$(t_k-t_{k-1})/(t_{k+1}-t_k)$}.

\section{Multiplicative Noise}
\label{app:multiplicative}
Let $d=1$ and $\rho=0$, let $X$ solve $\d X_t=b(X_t)\,\d t+\sigma(X_t)\,\d W_t$ with
smooth coefficients, and consider the bridge on $[t_k,t_{k+1}]$ with the exact
local volatility $\Gamma=\Sigma(x_k)$, $\Sigma=\sigma^2$. With $Z\coloneqq x_{k+1}-x_k$,
$W\coloneqq Y-x_k=\alpha Z+(\alpha(1-\alpha)\Delta\Sigma)^{1/2}\xi$ and $U\coloneqq Z-W$,
the learned drift is $v^*=\E[U\mid W]/((1-\alpha)\Delta)$. By the It\^o--Taylor
expansion, $Z$ has mean $b\Delta+O(\Delta^2)$, variance $\Sigma\Delta+O(\Delta^2)$ and
third cumulant $\kappa_3=3\sigma^3\sigma'\Delta^2+O(\Delta^3)$, with coefficients at
$x_k$. A second-order Gram--Charlier expansion of the joint law of $(U,W)$
gives, formally,
\begin{equation*}
  \E[U\mid W=w]-\E U=\frac{\Cov(U,W)}{\Var W}(w-\E W)
  +\frac{\kappa(U,W,W)}{2\Var(W)^2}\big((w-\E W)^2-\Var W\big)+\dots,
\end{equation*}
with $\kappa(U,W,W)=\alpha^2(1-\alpha)\kappa_3$ and
$\Var W=\alpha\Delta\Sigma+O(\Delta^2)$; the omitted terms, among them
$-\Cov(U,W)\,\kappa(W,W,W)\,\big((w-\E W)^2-\Var W\big)/(2\Var(W)^3)=O(\Delta^2)$,
contribute $o(1)$ to $v^*$. Since
$\Cov(U,W)=\alpha(1-\alpha)(\Var Z-\Sigma\Delta)=O(\Delta^2)$ and
$w-\E W=O(\Delta^{1/2})$, the linear term is $O(\Delta^{3/2})$ and contributes
$O(\Delta^{1/2})$ to $v^*$, whereas the quadratic term is of order $\Delta$ and
contributes at order one. With the standardized state
$z\coloneqq(w-\E W)/(\alpha\Delta\Sigma)^{1/2}$, this yields
\begin{equation}\label{eq:mult_bias}
  v^*(t,y,c_k)=b(x_k)+\tfrac32\,\alpha\,\sigma\sigma'(x_k)\,(z^2-1)+o(1)
  \qquad(\Delta\to0).
\end{equation}
The error has mean zero and does not depend on $\Delta$; for additive noise,
$\sigma'=0$, and the third cumulant is of higher order. Exact numerical
integration over $x_{k+1}$ for driftless geometric Brownian motion
($\sigma(x)=0.3x$, $x_k=1$) confirms \eqref{eq:mult_bias}: the root-mean-square error
is $0.048$, $0.095$ and $0.143$ for $\alpha=1/4$, $1/2$ and $3/4$, which equals
$\tfrac32\sqrt2\,\alpha\,\sigma\sigma'(x_k)$, the root mean square of
\eqref{eq:mult_bias} for standard normal $z$, and it is identical for $\Delta$
between $10^{-2}$ and $10^{-5}$. For an Ornstein--Uhlenbeck process with rate
$2$, bridges started at $x_k=1$ and $\Gamma=\Sigma$, the root-mean-square error
of $v^*$ against the true drift at the bridge state at $\alpha=1/4$ is
$10^{-2}$, $10^{-3}$ and $10^{-4}$ for $\Delta=10^{-2}$, $10^{-3}$ and $10^{-4}$.

\section{Evaluation and Model Selection}
\label{app:evaluation}
\paragraph{What we measure.}
Our aim is to learn the stochastic dynamics, that is, the law of the generated
paths, both unconditionally and given an observed prefix. In the ideal limit,
bridge matching reproduces the transition laws between the observation times
for every bridge noise \rev{if $\rho=0$} (Remark~\ref{rem:guarantee})\rev{, and
for $\rho>0$ up to an error that vanishes as $\rho^2/(\Delta\Sigma)\to0$
(Proposition~\ref{prop:pointstart})}, whereas the law between the observations
depends on it \rev{for every $\rho$} (Section~\ref{sec:consequences}).
A criterion
that is to separate noise levels therefore has to probe the law away from the
observation times. On synthetic data, where full paths are available, we use
the energy distance \citep{szekely2013energy} between generated and reference
paths on the full simulation grid. It compares the joint law at all grid times,
including those between the training observations; we use U-statistics for the
within-sample terms and exclude pairs of generated paths that share a
condition, as well as each generated path's pair with the reference path of its
own condition. On the Black--Scholes data, independent samples of the data law
score up to about $1.4\cdot10^{-3}$ in one dimension and $3\cdot10^{-4}$ in two
(mean plus two standard deviations over six draws), which is the resolution of
the estimate; on the crossing modes, exact samples of the true SDE score
$(0.05\pm0.06)\cdot10^{-3}$ (Table~\ref{tab:bm}).
On real data only the observations are available, and we generate
continuations of a prefix of five observations. There we use the conditional
energy score \citep{gneiting2007strictly} at the observation times, divided by
the square root of the number of scored points
(Appendix~\ref{app:experiments}). It is strictly proper for the conditional law
at these times, but, as the next paragraph shows, it discriminates poorly
between laws that differ only between the observations. We therefore also
report the variogram score of order $p=0.5$ \citep{scheuerer2015variogram}
(Table~\ref{tab:real_vs}), which compares the $p$-th powers of the increments between consecutive
observations of a record with their mean over the generated paths, weighted by
$\Delta t^{-p}$. It is proper for this increment structure, which the noise
sets, but not strictly proper for the law.

\begin{table}[h]
\caption{Variogram score (order 0.5) on the test trajectories of the real-world
datasets, for the continuations scored in Table~\ref{tab:real} (mean $\pm$
standard deviation over five seeds; lower is better). The score compares the
increments between consecutive observations. $^\ddagger$Given the observation
times of each record, SPD scores $0.980\pm0.002$.}
\label{tab:real_vs}
\centering
\small
\setlength{\tabcolsep}{3pt}
\begin{tabular}{@{}lcc@{}}
  \toprule
  Model & IBTrACS & PhysioNet \\
  \midrule
  Fixed $\Gamma$, grid search      & \textbf{0.097}{\scriptsize$\,\pm\,$0.004} & 1.097{\scriptsize$\,\pm\,$0.000} \\
  Per-sample ML + $K_\psi$         & \textbf{0.096}{\scriptsize$\,\pm\,$0.006} & 1.052{\scriptsize$\,\pm\,$0.003} \\
  Pooled ML + $K_\psi$             & \textbf{0.094}{\scriptsize$\,\pm\,$0.005} & 1.100{\scriptsize$\,\pm\,$0.025} \\
  State-dep.\ ML                   & 0.101{\scriptsize$\,\pm\,$0.004} & 1.068{\scriptsize$\,\pm\,$0.017} \\
  \midrule
  SDE matching, posterior          & 0.111{\scriptsize$\,\pm\,$0.003} & \textbf{1.024}{\scriptsize$\,\pm\,$0.001} \\
  SDE matching, distilled          & 0.101{\scriptsize$\,\pm\,$0.002} & \textbf{1.023}{\scriptsize$\,\pm\,$0.001} \\
  SPD                              & 0.175{\scriptsize$\,\pm\,$0.014} & 1.253{\scriptsize$\,\pm\,$0.002}$^\ddagger$ \\
  \bottomrule
\end{tabular}
\end{table}

\paragraph{Scores at the observation times do not \rev{reliably} identify the bridge noise.}
If the generated paths bridge the observed intervals \rev{and $\rho=0$}, an
ideally trained model has the correct law at the observation times for every
$\Gamma$, so that no score at these times can identify $\Gamma$; differences
between noise levels then reflect approximation and estimation errors only.
\rev{For $\rho>0$, scores at these times can identify $\Gamma$ only through the
error of Proposition~\ref{prop:pointstart}, which vanishes as
$\rho^2/(\Delta\Sigma)\to0$.} On the Black--Scholes
data with a fixed noise $\Gamma\in\{0.3,1,3,10\}$, choosing both the noise level
and the checkpoint by the validation conditional energy score at the
observation times (128 paths with eight rollouts) instead of the full-grid
energy distance gives a 3 to 27 times larger full-grid energy distance at 10\%
and 25\% observations, with a different noise level in two of these four
settings (means over five seeds); at full observation, where the observation
times are the full grid, the smaller sample of the score alone costs a factor
of about two. The energy score on the full grid, computed from the sample of the
energy distance, chooses the same noise level as the energy distance in all six
settings. As scores, both vary by at most 10\% between these noise levels,
whereas the energy distance varies by a factor of 11 to 99, so the size of this
variation does not by itself measure how well a score identifies the noise. Only
the smallest levels are visibly worse at the observation times (by 9--22\% at
$\Gamma=0.01$). This is
the empirical counterpart of Remark~\ref{rem:guarantee}, and the reason why we
estimate the bridge noise from the residuals of middle observations
(Section~\ref{sec:ml}) instead of selecting it. On real data, the paths between
the observations are not available, and the fixed noise is chosen by the
conditional energy score.

\paragraph{Training objective and path law.}
Training objectives are poor guides to the law of the generated paths, and
their minimizers need not coincide with those of the criteria above: the
objective of bridge matching settles while the law still changes, and those of
SPD and SDE matching can keep decreasing while it deteriorates.
On Black--Scholes, the validation objective of bridge matching with the
state-dependent noise changes by at most 0.2\% between epochs 100 and 500
(medians over five seeds), whereas the full-grid energy distance of the same runs
can still change by an order of magnitude: at 10\% observations in one dimension,
its median is $5.9\cdot10^{-3}$ after 100 epochs, $4.3\cdot10^{-4}$ at the best
checkpoint (after 95 to 440 epochs) and $9.0\cdot10^{-3}$ after 500 epochs. The
denoising loss of SPD on IBTrACS still decreases by about 2.5\% over
the last quarter of 2000 epochs, whereas its validation conditional energy score
is lowest after 80 to 230 epochs and 22\% higher at the end, where its samples
are under-dispersed (spread-skill ratio $0.49$, against $0.88$ at the best
checkpoint). A second configuration of SPD on PhysioNet, a transformer, has its
best score after 80 to 120 epochs and is 20\% worse after 2000. We therefore
train every model for a fixed budget, keep a checkpoint every five epochs, and
select the one with the best criterion over the whole run. We
do not stop early: a stopping rule adds a window and a tolerance as free
parameters, and the validation curves are not monotone. Taking the minimum of a
noisy criterion over many checkpoints biases the validation score downward but
not the test score, which uses independent paths and rollouts.

\paragraph{Weights.}
For every method we use an exponential moving average of the weights over five
epochs (over one epoch, with a checkpoint every epoch, in the 60-epoch second
stage of SDE matching on Black--Scholes). On validation, at the end of training the averaged weights score better
than the raw ones for bridge matching in every Black--Scholes setting and on
IBTrACS (there by 19 to 60\% in conditional energy score), and on PhysioNet by 2
to 3\% where both are finite (the raw weights produce more non-finite rollouts
there); for SDE matching and SPD on the real data, they score within a few
percent of the raw ones. They also fluctuate much less between checkpoints: for
bridge matching on Black--Scholes, the full-grid energy distance of the raw
weights changes between consecutive checkpoints by a median factor of about two
to four, that of the averaged weights by about 10 to 50\% (more where it lies at
the resolution of the estimate). At the selected checkpoints, the raw weights
score up to 5\% lower for most bridge-matching variants on IBTrACS and 6 to 8\%
lower for SDE matching there; we read this mainly as a selection effect, since
the minimum of a noisier curve is lower on the paths it is chosen on.

\paragraph{Hyperparameters.}
Learning rates and batch sizes were tuned per method and dataset on the
validation split, by the full-grid energy distance on Black--Scholes and by the
conditional energy score on the real data, in shorter runs that stopped once
their own validation objective no longer improved. Every setting was trained
with two seeds, and the two best with a third when they lay within the spread
over seeds; the lower mean decided. For bridge matching, the tuning used the
state-dependent noise and, on Black--Scholes, 25\% observations, and the chosen
setting is shared by all noise models and observation rates. On the crossing
modes, learning rate, batch size and budget were fixed in advance. For the
baselines, tuning is not trivial: SPD in addition needs
a network, a noise process with its time scale and a training target, which we
screened (Appendix~\ref{app:experiments}),
and SDE matching the design of its posterior, among them the time kernel that weights the encoder's context and the scale it starts from, as well as a
latent dimension, a decoder with its observation noise, and the source and
length of its distillation (Appendix~\ref{app:experiments}); in preliminary
experiments, its results depended strongly on these choices.
The state-dependent noise adds no hyperparameter: the endpoint
inflation $\rho^2=10^{-3}$ and the fitting schedule of $\Gamma_\phi$ are the
same in all experiments. Tuning on a single criterion has a limitation that SPD
on IBTrACS makes visible (Table~\ref{tab:spd_screen},
Figure~\ref{fig:traj_ibtracs}). The conditional energy
score chose a transformer with Ornstein--Uhlenbeck noise by a wide margin,
$0.533$ against $0.588$ for the runner-up, although its increments vary almost
four times as much as observed and its variogram score is among the worst of
the configurations that do not diverge; the smoother configurations, which the variogram score prefers,
are under-dispersed (spread-skill ratio about 0.5 to 0.75) and score worse in the
conditional energy score. Tuning on a combination of criteria would add a
weighting that could be chosen differently for each method. We therefore tune
on the conditional energy score alone and also report the variogram score
(Table~\ref{tab:real_vs}).
The dispersion ratios are diagnostics and are not optimized.

\begin{table}[h]
\caption{The screen of SPD's configuration on IBTrACS (validation, three seeds,
200 epochs, checkpoint with the lowest conditional energy score; selected rows
of 18): conditional energy score (CES), variogram score (VS, order 0.5),
increment ratio (standard deviation of generated over observed increments) and
spread-skill ratio; one is right for both ratios. TF: transformer; OU:
Ornstein--Uhlenbeck noise (rate); RBF: squared-exponential noise (length
scale); corr./white: training target. Bridge matching with the per-sample noise
(five seeds) for scale.}
\label{tab:spd_screen}
\centering
\small
\begin{tabular}{@{}lcccc@{}}
  \toprule
  Configuration & CES & VS & Increment ratio & Spread-skill \\
  \midrule
  TF, OU 0.5, corr.\ (chosen) & \textbf{0.533} & 0.282 & 3.80 & 1.28 \\
  RNN, OU 0.5, white          & 0.588 & 0.162 & 0.94 & 0.73 \\
  RNN, OU 5, white            & 0.591 & \textbf{0.125} & 1.88 & 0.72 \\
  TF, OU 5, corr.             & 0.592 & 0.209 & 2.48 & 0.72 \\
  TF, RBF 0.1, corr.          & 0.608 & 0.128 & 1.24 & 0.76 \\
  RNN, RBF 0.1, white         & 0.632 & 0.165 & 0.59 & 0.52 \\
  \midrule
  Bridge matching, per-sample noise & 0.401 & 0.093 & 1.09 & 1.08 \\
  \bottomrule
\end{tabular}
\end{table}

\paragraph{Noise process of SPD.}
The noise process of SPD determines how rough its paths are, and the tuning
criterion does not settle it. On IBTrACS the conditional energy score chose
Ornstein--Uhlenbeck noise, whose continuations change direction from one
observation to the next (Figure~\ref{fig:traj_ibtracs}); on the one-dimensional
Black--Scholes data the full-grid energy distance chose squared-exponential noise
(validation at 25\% observations, $1.37\pm0.47$ against $1.92\pm0.13$ for
Ornstein--Uhlenbeck noise with rate 5, both $\times100$), with which the
generated increments have about half the standard deviation of the data's,
although geometric Brownian motion has rough paths (Figure~\ref{fig:traj_bs1d}). As an
additional experiment, we trained the other noise process on both datasets,
with the same learning rate, batch size and budget, five seeds, and the
checkpoint chosen by the same rule; the tables keep the tuned configurations. On
IBTrACS, squared-exponential noise with length scale 0.1 keeps the direction of
the tracks (last panel of Figure~\ref{fig:traj_ibtracs}) and lowers the test
variogram score from $0.175\pm0.014$ to $0.116\pm0.001$, but raises the
conditional energy score from $0.507\pm0.018$ to $0.615\pm0.015$; its
continuations are under-dispersed (spread-skill ratio 0.76 against 0.90). On
Black--Scholes, Ornstein--Uhlenbeck noise with rate 5 makes the generated
increments too large instead of too small (increment ratio 1.16 to 1.30 against
0.51 to 0.53; last panel of Figure~\ref{fig:traj_bs1d}) at a similar test energy
distance: $0.76\pm0.27$, $0.30\pm0.25$ and $0.17\pm0.13$ against $0.88\pm0.27$,
$0.35\pm0.17$ and $0.15\pm0.12$ ($\times100$) at 10\%, 25\% and 100\%
observations. Which noise process suits a dataset is thus a modeling decision that the tuning
criterion does not make; the state-dependent noise of bridge matching involves
no such decision.

\section{Experimental Details}
\label{app:experiments}
Table~\ref{tab:settings} collects the settings that differ between the
datasets.

\paragraph{Data.}
\rev{\emph{Brownian motion with a misspecified noise.} Standard Brownian motion
on $[0,1]$ ($\mu=0$, $\Sigma=1$, $X_0=0$), simulated exactly on $10^5+1$
equidistant points, with 1000 paths each for training, validation and test,
observed at 11, 101, 1001 or 10001 regular points.}
\emph{Crossing modes.} Path $i$ belongs to mode $i \bmod 2$, so that both modes
are equally frequent in every split: $X_0=0.5$ with drift $-1$, or $X_0=-0.5$
with drift $+1$, both with $\sigma=0.1$, simulated exactly on 101 equidistant
points of $[0,1]$ and observed as the Black--Scholes paths below. The test paths
form an independent split, scored once.
\emph{Black--Scholes.} Geometric Brownian motion with the parameters of
\citet{herrera2021neural}: drift $2$ and volatility $0.3$ from $X_0=1$ in one
dimension, and two independent coordinates with drifts $(2,-0.2)$,
volatilities $(0.3,0.1)$ and $X_0=(1,10)$ in two dimensions. As in the code of
\citet{herrera2021neural}, the paths are simulated by the Euler--Maruyama
scheme on 101 equidistant points of $[0,1]$, so that they are Euler chains at
the grid spacing rather than exact geometric Brownian motion. The test paths
follow the same law, and at full observation the transitions satisfy
Assumption~\ref{ass:gauss} exactly, with $\mu=b(x_k)$ and
$\Sigma=\sigma\sigma^\tT(x_k)$. In one dimension and averaged over the triples,
the minimizer of~\eqref{eq:nll} over functions of $\hat m_k$ has a relative
bias of 7\%, $-3\%$ and $-4\%$ on these chains at 10\%, 25\% and 100\%
observations, computed numerically, against 11\%, 1\% and below 0.1\% for exact
geometric Brownian motion (Appendix~\ref{app:proofs}).
\rev{For Appendix~\ref{app:res_bs}, geometric Brownian motion is also simulated
exactly, with log-normal increments and otherwise the same parameters, in splits
of the same sizes with the training and validation seeds of Table~\ref{tab:bs1d}
and a new test seed.}
Each path
keeps both endpoints and a uniformly random subset of the interior points,
drawn separately for each path, so that 11, 26 or 101 points are observed.
\emph{IBTrACS.} Latitude and longitude of the West Pacific storms of the
seasons 1980--2024 in IBTrACS v04r01
\citep{knapp2010international,gahtan2024ibtracs}, taken from the US-agency best
tracks (in the West Pacific those of the Joint Typhoon Warning Center; eight
storms include points of other US agencies) at their original
six-hourly points, from the first to the last point with a maximum sustained
wind of at least 34\,kt. The 1104 storms are split at random into training,
validation and test storms.
\emph{PhysioNet.} Heart rate and invasive mean arterial pressure during the
first 48 hours of the 12{,}000 intensive-care stays of the PhysioNet 2012
challenge
\citep{silva2012predicting,goldberger2000physiobank,pollard2026physionet}, at
every minute
at which both are recorded within the plausibility bounds of
\citet{bennett2023ricu}. Repeated entries within a minute are averaged, and
nothing is binned or imputed. The 8347 stays with at least two such minutes
have gaps between 1 minute and 45 hours (median 60 minutes) and are split at
random into training, validation and test stays.
Both real datasets are standardized with the statistics of their training
split. Time starts when a storm first reaches 34\,kt and at the admission,
respectively. Since continuations follow a prefix of five observations,
records with fewer than six points are removed, which leaves 150 IBTrACS and
1222 PhysioNet test records.

\paragraph{Assets.}
IBTrACS follows the data policy of the World Data Center for Meteorology,
which provides full and open access. The PhysioNet 2012 challenge data are
released under the Open Data Commons Attribution License v1.0. They are drawn
from the MIMIC-II database, whose collection was approved by the institutional
review boards of the Beth Israel Deaconess Medical Center and the
Massachusetts Institute of Technology; individual consent was waived because
clinical care was not affected and all protected health information was
de-identified \citep{scott2013accessing}. We use only heart rate, mean
arterial pressure and the time since admission, and no information that
identifies a patient. The Black--Scholes paths are generated with the code of
\citet{herrera2021neural} (MIT License). The SPD baseline adapts the official
implementation of \citet{bilos2023modeling} (Apache License 2.0), and the SDE
matching baseline is based on the public reference code of
\citet{bartosh2025sde}, which carries no license.

\begin{table}[h]
\caption{Settings per dataset. Paths are counted before records with fewer
than six points are removed. The grids of the fixed noise $\Gamma$ consist of
half decades and are given in variance per unit time of the (standardized)
data; selected values per regime (10\%, 25\%, 100\%). TF: transformer; RBF: squared-exponential noise process
(length scale); OU: Ornstein--Uhlenbeck noise process (rate); corr.:
correlated target. For Black--Scholes, a semicolon separates one and two
dimensions where they differ. $^{a}$A quarter of the step \rev{of the
validation rollouts; training is simulation-free} (Appendix~\ref{app:experiments}, Generation and scoring).
$^{b}$Stage 2 is distilled from the final stage-1 model, after 1500 (Black--Scholes),
4000 (IBTrACS) and 800 (PhysioNet) epochs.
\rev{$^{c}$Each training path is repeated 128 times per epoch, so that an epoch has
500 steps at every density.}
}
\label{tab:settings}
\centering
\scriptsize
\setlength{\tabcolsep}{1.75pt}
\begin{tabular}{@{}lccccc@{}}
  \toprule
  & \rev{Misspecified noise} & Crossing modes & Black--Scholes & IBTrACS & PhysioNet \\
  \midrule
  Dimension & \rev{1} & 1 & 1, 2 & 2 & 2 \\
  Paths (train / val.\ / test) & \rev{1000 / 1000 / 1000} & 2000 / 2000 / 5000 & 128{,}000 / 5000 / 5000 & 773 / 166 / 165 & 5833 / 1264 / 1250 \\
  Points per path & \rev{$10^5+1$; 11--10001} & \multicolumn{2}{c}{101; 11, 26 or 101 observed} & 2--76 (median 20) & 2--178 (median 52) \\
  Unit of time & \multicolumn{3}{c}{1} & 20 days & 48 hours \\
  \midrule
  \multicolumn{6}{@{}l}{\emph{Bridge matching}} \\
  Memory $M$ & \rev{1} & 10 & 1 & 10 & 10 \\
  Learning rate & \rev{$3\cdot10^{-5}$} & $3\cdot10^{-4}$ & $3\cdot10^{-5}$ & $3\cdot10^{-4}$ & $10^{-4}$ \\
  Batch size & \rev{256} & 256 & 256; 1024 & 1024 & 64 \\
  Epochs & \rev{500} & 200 & 500 & 1200 & 400 \\
  Training pairs per epoch & \rev{one time per path$^{c}$} & all intervals & one time per path & all intervals & all intervals \\
  Euler--Maruyama step & \rev{$10^{-5}$, $10^{-6}$} & $10^{-3}$ & $10^{-3}$ & $1.25\cdot10^{-3}$ & $2.6\cdot10^{-4}$$^{a}$ \\
  Grid of fixed $\Gamma$ & \rev{--} & $3\cdot10^{-4},\dots,0.3$ & $10^{-2},\dots,10$ & $10^{-3},\dots,0.3$ & $1,\dots,300$ \\
  Selected fixed $\Gamma$ & \rev{2, no search} & $0.01$, $0.01$, $0.01$ & $1,1,0.3$; $1,3,1$ & $0.03$ & $30$ \\
  \midrule
  \multicolumn{6}{@{}l}{\emph{SDE matching}} \\
  Latent dimension / width & -- & -- & 1; 2 / 100 & 4 / 128 & 4 / 128 \\
  Learning rate & -- & -- & $3\cdot10^{-4}$; $3\cdot10^{-5}$ & $10^{-3}$ & $10^{-3}$ \\
  Batch size & -- & -- & 256; 1024 & 64 & 256 \\
  Epochs, stage 1 + stage 2 & -- & -- & 1500 + 60$^{b}$ & 4000 + 1000$^{b}$ & 800 + 300$^{b}$ \\
  \midrule
  \multicolumn{6}{@{}l}{\emph{SPD}} \\
  Network, noise, target & -- & -- & TF, RBF 0.1; OU 5, corr. & TF, OU 0.5, corr. & RNN, white, white \\
  Learning rate / batch / epochs & -- & -- & $10^{-4}$ / 256 / 200 & $10^{-3}$ / 256 / 2000 & $3\cdot10^{-4}$ / 256 / 2000 \\
  \bottomrule
\end{tabular}
\end{table}

\paragraph{Generation and scoring.}
On synthetic data, every test path is a condition, and all models are
conditioned on its initial point. Bridge matching generates one bridge per
observed interval, with intervals of equal length, by Euler--Maruyama with the
steps of Table~\ref{tab:settings}; SDE matching integrates its latent SDE with
1000 steps per unit time; SPD samples at the grid times. We draw four paths for
each of 5000 conditions \rev{(in Section~\ref{sec:rb4}, 5000 paths against the
1000 test paths)} and compute the energy distance to the test paths on
all grid points, with U-statistics for the within-sample terms, without
the pairs of generated paths that share a condition and without each generated
path's pair with the test path of its own condition. On real data, all models
are conditioned on the first five observations of a record and draw 128
continuations. Bridge matching chooses the generation times itself and does
not use the remaining observation times of the record. On IBTrACS, every
bridge lasts the median training interval of six hours. On PhysioNet, whose
gaps vary strongly, a network \rev{of the context $c_k$ at $t_k$} predicts the length
of each bridge at its start. It is trained, as the time head of TFM
\citep{zhang2024trajectory}, by the squared error of the next interval, and its
prediction is bounded below by a tenth of the median interval and above by the
longest training interval. Since such bridges can be a few minutes long, bridge
matching generates on PhysioNet with a quarter of the Euler--Maruyama step
\rev{of its validation rollouts}; on validation, the coarser step raised the score
of the state-dependent noise by about 2\%, lowered that of the pooled noise by
about 2\% and left those of the fixed and the per-sample noise unchanged,
whereas the scores of SDE matching did not depend on its step. On PhysioNet, the generated states of all models
are clamped to the plausibility bounds of the data (heart rate 0--300\,bpm, mean
arterial pressure 0--250\,mmHg), for bridge matching after every step: a path
that leaves the data region can meet a drift that the network extrapolates
outward and diverge. Checkpoints are
chosen on rollouts at the training step and without the clamp. SPD generates on a grid with the median training
interval as spacing. The generated paths of all models are read off at the
observation times of the record\rev{, by linear interpolation between generated
states}. The energy score of each record is divided by the
square root of its number of scored points, and the scores are averaged over
the records; since the energy score of $n$ comparable points grows like
$\sqrt n$, this puts records of different length on a common scale.

\paragraph{Bridge matching.}
The drift network is a multilayer perceptron with four hidden layers of 256
units and ReLU activations. Its input consists of the state, the relative
position $\alpha$ in the interval, the interval length $\Delta$, the start time
$t_k$, and the last $M$ observations with their ages $t_k-t_j$, which include
$x_k$; entries before the start of a series are padded, and flagged on the real
data. The diffusion network $K_\psi$ and the volatility network $\Gamma_\phi$ have the same
architecture with a diagonal output\rev{, a log-variance that is exponentiated;
$\Gamma_\phi$ takes only the context, $\hat c_k$ in Stage~1 and $c_k$, once per
interval, in Stage~2 and in generation}; the loss~\eqref{eq:nll} and
Proposition~\ref{prop:ml} also hold for full covariance matrices.
$\Gamma_\phi$ is evaluated with $\hat m_k$
in place of $x_k$ (Section~\ref{sec:ml}), fitted before the drift by Adam with
learning rate $10^{-3}$ and batches of 4096 triples for at most 20{,}000 steps,
keeping the parameters with the best validation likelihood, and then frozen.
The network $K_\psi$ is trained jointly with the drift, with weight $0.1$ on the diffusion
loss~\eqref{eq:diff_loss}. All bridge-matching models use triples of
consecutive observations and the endpoint inflation $\rho^2=10^{-3}$. They are
trained by Adam with a constant learning rate, gradients clipped at norm 1, and
an exponential moving average of the weights over five epochs. Training on all
intervals visits every interval once per epoch and weights its loss by its
length. We keep the averaged weights every five epochs and choose, over the
whole training run, the checkpoint with the lowest validation energy distance on
the full grid (5000 paths, 2000 for the crossing modes, with four rollouts each)
on synthetic data, and the
one with the lowest validation conditional energy score of rollouts from the
five-point prefix (all records, 32 rollouts on IBTrACS and eight on PhysioNet)
on real data. For the fixed noise, we select per setting the grid value with the
lowest mean over five seeds of the validation energy distance (synthetic data)
or of the validation conditional energy score (real data, 32 rollouts, with the
generation protocol of the test) at the chosen checkpoints.
\rev{In Section~\ref{sec:rb4}, bridge matching uses the fixed noise $\Gamma=2$
in four variants: the velocity head of Algorithm~\ref{alg:ml} with
$\rho^2=0.01$, ten times our usual value so that the bound of
Proposition~\ref{prop:density} is visible, and, without inflation, the
next-point head of TFM with the next-point loss, the next-point head with the
velocity loss and the velocity head, the last two with the training times
restricted as in Appendix~\ref{app:nextpoint}, with the settings of
Table~\ref{tab:settings}; the final averaged weights are evaluated, without
checkpoint selection.}

\paragraph{Baselines.}
SDE matching \citep{bartosh2025sde} is trained in two stages. The first trains
the latent SDE together with its posterior, a time-reversed GRU encoder whose
local context is weighted by a Gaussian kernel in time. The inverse length
scale of the kernel is learned, starting from the inverse of twice the median
observation interval (the mean interval on synthetic data). The prior has a drift network with one hidden layer and
a diagonal, state-dependent diffusion, and the decoder is linear with fixed
Gaussian observation noise: standard deviation $0.01$ on synthetic data, and on
real data a value set from the empirical variogram of the training data ($0.005$
on IBTrACS, where its intercept is close to zero, and $0.26$ and $0.5$ on
PhysioNet, where the intercepts are upper bounds). The second stage distills a GRU encoder of the prefix from
the final model of the first stage (after 1500 epochs on Black--Scholes,
4000 on IBTrACS and 800 on PhysioNet, Table~\ref{tab:settings}). We also distilled from stage-1 checkpoints selected on validation within a shorter first stage; on validation, this was worse on both real datasets and mixed overall, so we distill from the final model throughout.
The posterior deployment starts from the
posterior given the prefix, the distilled one from the distilled encoder.
The first is the forecasting procedure of \citet{bartosh2025sde}. Since
the posterior is trained on complete trajectories but generation sees only the
prefix, we add the second, which scores better in six of the eight settings,
the posterior only at 25\% and 100\% observations in one dimension
(Tables~\ref{tab:bs1d}, \ref{tab:real} and~\ref{tab:bs2d}); we report both, except
in two dimensions, where the distilled encoder is far ahead. SPD
\citep{bilos2023modeling} is a discrete diffusion with 100 steps and a noise
schedule from $\beta=10^{-4}$ to $0.2$, with networks of width 128, conditioned
on the prefix. Its network, noise process and training target were chosen per dataset
by a screen of 18 configurations on validation data with three seeds, under a rule
fixed before the screen: an RNN or a transformer; white noise, a
squared-exponential process with length scale 0.03 or 0.1, or an
Ornstein--Uhlenbeck process with rate 0.5 or 5; a white or a correlated target,
with white noise only for a white target.
Both baselines are
trained by Adam with weights averaged as for bridge matching (over one epoch,
with a checkpoint every epoch, in the 60-epoch second stage of SDE matching on
Black--Scholes), and
their checkpoints are chosen as for bridge matching, in each stage of SDE
matching separately.

\paragraph{Seeds and computation.}
Every configuration is trained with five seeds. Validation rollouts use the
training seed plus $10^4$, test rollouts the training seed plus $2\cdot10^4$.
Noise levels, checkpoints, weight averaging, solver steps and SPD
configurations are chosen on validation data only.
Single runs used one NVIDIA GPU of a shared cluster (GeForce GTX 1080, GeForce
RTX 2080 Ti, Quadro RTX 6000, RTX A6000 or RTX 6000 Ada) or, for the crossing
modes at 101 points, a local GeForce RTX 5090, several sharing one GPU, and took
between a few minutes and about nine hours. Since rollout scores differ
slightly between GPU models, all test evaluations ran on Quadro RTX 6000 GPUs,
except that of the additional SPD runs with Ornstein--Uhlenbeck noise at 100\%
observations (Appendix~\ref{app:evaluation}), which ran on an RTX 6000 Ada.

\section{Additional Results and Illustrations}
\label{app:results}
\rev{This appendix follows the subsections of Section~\ref{sec:experiments}.}

{
\subsection{Brownian Motion with a Misspecified Noise}
\label{app:res_misspec}
The setup is described in Appendix~\ref{app:experiments};
Table~\ref{tab:rb4} and Figure~\ref{fig:rb4_app} give the results. Drift errors
are measured against the true drift and against the population drift $v^*$ of
Theorem~\ref{thm:minimizers}(i) on the training bridges, the generated paths
and the test paths.

\begin{table}[h]
\caption{Brownian motion with the misspecified bridge noise $\Gamma=2$ (mean
$\pm$ standard deviation over five seeds, test split). Energy distance on the
full grid of $10^5+1$ points, at 10001 points with the median in brackets
(exact samples: $0.38\pm0.25$; population SDE without inflation: $0.25$ to
$0.35$, with $\rho^2=0.01$: $0.66$, $2.55$, $8.44$, $9.71$); root-mean-square
drift error on the training bridges with the population value at the same
points in brackets;
distance of the network to $v^*$ on the test paths; variance of the generated
increments over one observation interval relative to $\Delta\Sigma$, population
value of the Euler scheme in brackets. Last block: 10001 points with Euler
steps of $10^{-6}$ (the truncated variants retrained for this step).
$^*$Without one seed whose paths explode.}
\label{tab:rb4}
\centering
\small
\setlength{\tabcolsep}{3pt}
\begin{tabular}{@{}llcccc@{}}
  \toprule
  Points & Network & Energy distance & Drift error, bridges & Distance to $v^*$ & Transition variance \\
  \midrule
  11 & TFM, next-point loss & 0.61{\scriptsize$\,\pm\,$0.41} & 36.87{\scriptsize$\,\pm\,$24.11} [1.97] & 30.24{\scriptsize$\,\pm\,$2.34} & 0.921 [1.000] \\
   & next point, velocity loss & 0.55{\scriptsize$\,\pm\,$0.47} & 3.16{\scriptsize$\,\pm\,$0.43} [1.97] & 2.92{\scriptsize$\,\pm\,$0.30} & 1.024 [1.000] \\
   & velocity head & 0.47{\scriptsize$\,\pm\,$0.29} & 2.04{\scriptsize$\,\pm\,$0.01} [1.97] & 0.38{\scriptsize$\,\pm\,$0.02} & 1.001 [1.000] \\
   & velocity head, $\rho^2=0.01$ & 0.63{\scriptsize$\,\pm\,$0.26} & 1.96{\scriptsize$\,\pm\,$0.01} [1.85] & 0.46{\scriptsize$\,\pm\,$0.02} & 1.073 [1.069] \\
  \addlinespace
  101 & TFM, next-point loss & 1.61{\scriptsize$\,\pm\,$1.57} & 8.42{\scriptsize$\,\pm\,$0.25} [6.21] & 5.05{\scriptsize$\,\pm\,$0.38} & 0.938 [1.001] \\
   & next point, velocity loss & 0.22{\scriptsize$\,\pm\,$0.59} & 6.29{\scriptsize$\,\pm\,$0.14} [6.21] & 2.30{\scriptsize$\,\pm\,$0.20} & 1.039 [1.001] \\
   & velocity head & 0.44{\scriptsize$\,\pm\,$0.39} & 6.14{\scriptsize$\,\pm\,$0.05} [6.21] & 0.34{\scriptsize$\,\pm\,$0.03} & 1.010 [1.001] \\
   & velocity head, $\rho^2=0.01$ & 2.96{\scriptsize$\,\pm\,$0.33} & 4.18{\scriptsize$\,\pm\,$0.01} [4.20] & 0.20{\scriptsize$\,\pm\,$0.01} & 1.428 [1.426] \\
  \addlinespace
  1001 & TFM, next-point loss & 1.43{\scriptsize$\,\pm\,$0.76} & 20.30{\scriptsize$\,\pm\,$0.23} [19.53] & 3.95{\scriptsize$\,\pm\,$0.55} & 0.992 [1.008] \\
   & next point, velocity loss & 5.56{\scriptsize$\,\pm\,$2.77} & 19.23{\scriptsize$\,\pm\,$0.12} [19.53] & 3.77{\scriptsize$\,\pm\,$0.25} & 1.028 [1.008] \\
   & velocity head & 1.19{\scriptsize$\,\pm\,$1.25} & 19.28{\scriptsize$\,\pm\,$0.05} [19.53] & 1.05{\scriptsize$\,\pm\,$0.06} & 1.018 [1.008] \\
   & velocity head, $\rho^2=0.01$ & 9.27{\scriptsize$\,\pm\,$0.63} & 5.44{\scriptsize$\,\pm\,$0.02} [5.49] & 0.22{\scriptsize$\,\pm\,$0.02} & 1.885 [1.884] \\
  \addlinespace
  10001 & TFM, next-point loss & 14.20{\scriptsize$\,\pm\,$7.49} [14.6] & 54.98{\scriptsize$\,\pm\,$0.41} [58.10] & 6.54{\scriptsize$\,\pm\,$0.47} & 1.120 [1.078] \\
   & next point, velocity loss & 25.34{\scriptsize$\,\pm\,$21.98} [15.1] & 56.86{\scriptsize$\,\pm\,$0.70} [58.10] & 7.12{\scriptsize$\,\pm\,$0.46} & 1.100$^*$ [1.078] \\
   & velocity head & 12.56{\scriptsize$\,\pm\,$16.66} [5.1] & 55.62{\scriptsize$\,\pm\,$0.22} [58.10] & 5.22{\scriptsize$\,\pm\,$0.10} & 1.113 [1.078] \\
   & velocity head, $\rho^2=0.01$ & 13.87{\scriptsize$\,\pm\,$4.10} [12.5] & 5.29{\scriptsize$\,\pm\,$0.11} [5.32] & 0.34{\scriptsize$\,\pm\,$0.05} & 1.989 [1.989] \\
  \addlinespace
  10001, & TFM, next-point loss & 31.44{\scriptsize$\,\pm\,$36.97} [18.6] & 54.98{\scriptsize$\,\pm\,$0.41} [58.10] & 6.54{\scriptsize$\,\pm\,$0.47} & 1.021$^*$ [1.008] \\
  step $10^{-6}$ & next point, velocity loss & 112.38{\scriptsize$\,\pm\,$163.45} [54.5] & 48.79{\scriptsize$\,\pm\,$1.06} [58.10] & 12.34{\scriptsize$\,\pm\,$0.99} & 1.144 [1.008] \\
   & velocity head & 22.67{\scriptsize$\,\pm\,$21.10} [19.9] & 56.09{\scriptsize$\,\pm\,$0.24} [58.10] & 5.49{\scriptsize$\,\pm\,$0.21} & 1.048 [1.008] \\
   & velocity head, $\rho^2=0.01$ & 13.53{\scriptsize$\,\pm\,$4.62} [11.7] & 5.29{\scriptsize$\,\pm\,$0.11} [5.32] & 0.34{\scriptsize$\,\pm\,$0.05} & 1.987 [1.987] \\
  \bottomrule
\end{tabular}
\end{table}

\paragraph{Training.}
With inflation, the distance of the networks to $v^*$ on the validation paths
is flat after the first 200 epochs from 101 points on; at 11 points, with only
$10^4$ training intervals, it rises slowly, as the network overfits. Without
inflation, it
still decreases in the second half of training at 1001 and 10001 points, at
10001 points in every seed (Figure~\ref{fig:rb4_app}d,~e): these networks have
not converged within the budget of 500 epochs that we use for every variant.
Trained eight times longer, they keep improving at 10001 points, whereas at 11
and 101 points longer training overfits for most variants; the common budget of
500 epochs is a compromise between the densities.

\paragraph{Drift.}
Without inflation, the drift error of the velocity head grows by a
factor of about $10^{1/2}$ per decade of density (Figure~\ref{fig:rb4_app}a)
and agrees with the population
value of Theorem~\ref{thm:minimizers}(i) within 5\% at every density, as does
that of the next-point head with the velocity loss from 101 points with Euler
steps of $10^{-5}$ (with steps of $10^{-6}$, it lies 16\% below). The
next-point loss of TFM leaves the drift near the end of the intervals almost
unconstrained: at 11 points, the network overfits there, and at 101 points its drift error is 36\% above the population
value. Among the variants without inflation, the velocity head is closest to
$v^*$ at every density, 15 to 80 times closer than TFM at 11 and 101 points.
With $\rho^2=0.01$, the drift error on the training bridges stays below the
bound $|\Sigma-\Gamma|/(3\rho^2)^{1/2}=5.77$, and along generated and test
paths, which stay within about $\Delta^{1/2}$ of the observed point, where $v^*$
is close to $\mu$, it first rises and then falls with the density.

\paragraph{Generated paths.}
Here, $\rho^2/(\Delta\Sigma)$ ranges from $0.1$ at 11 points to $100$ at 10001
points, since $\rho^2=0.01$ was chosen to make the bound of
Proposition~\ref{prop:density} visible; for $\Gamma=\Sigma$, the generated
transitions would be exact for every $\rho$ (Proposition~\ref{prop:pointstart}(i)).
With inflation, the generated transition variances follow
Proposition~\ref{prop:pointstart} within 0.4\% and approach $\Gamma/\Sigma=2$
times the true value (Figure~\ref{fig:rb4_app}b), and up to 1001 points the
energy distance lies near that of the population SDE. Without inflation, the
population SDE has exact transitions and scores like exact samples at every
density. At 11 points, the energy distance does not separate the variants,
since exact samples already score $0.38\pm0.25$. At 101 and 1001 points, the
trained networks without inflation are clearly closer to the test paths than
the inflated variant, but they do not reach their population SDE: TFM lies
above it from 101 points, all three variants from 1001 points, and at 10001
points far above it, with a much larger spread over seeds than with inflation
(Figure~\ref{fig:rb4_app}c). Ten times smaller Euler steps, which evaluate the
drift closer to the end of the intervals, increase this excess further.

\begin{figure}[h]
  \centering
  \includegraphics[width=\textwidth]{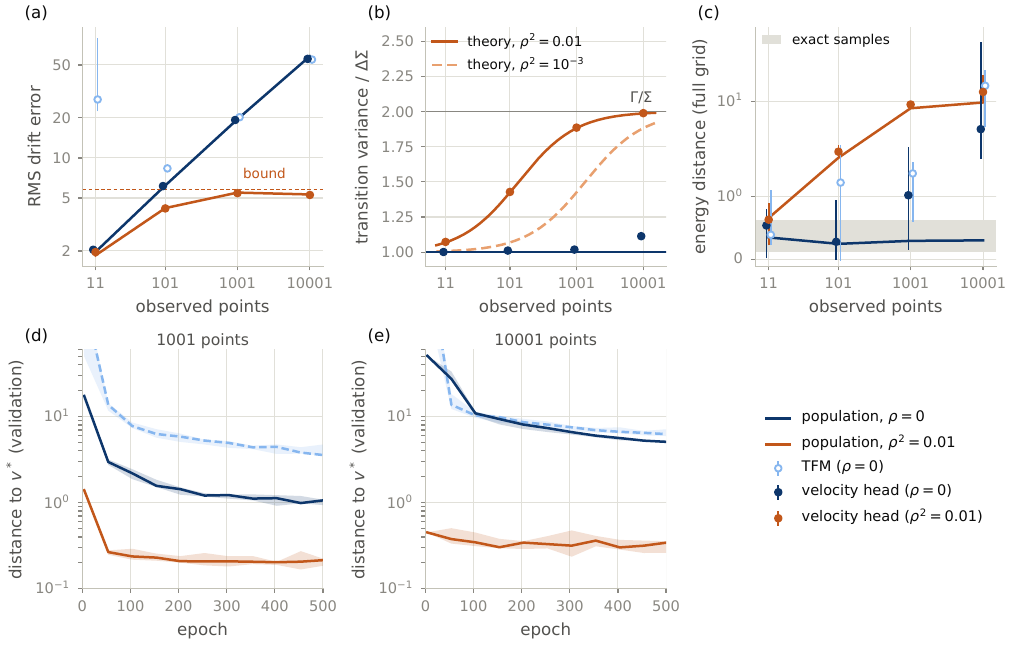}
  \caption{Brownian motion with $\Sigma=1$ learned with the misspecified bridge
  noise $\Gamma=2$ and observed at 11 to 10001 regular points: population values
  (lines) and trained networks (five seeds, median and range). (a)
  Root-mean-square drift error on the training bridges, population values of
  Theorem~\ref{thm:minimizers}(i); dashed: the bound of
  Proposition~\ref{prop:density} for $\rho^2=0.01$. (b) Variance of the generated
  increments over one observation interval, relative to $\Delta\Sigma$; lines:
  Proposition~\ref{prop:pointstart} for rollouts from the observed point. At
  10001 points, the Euler scheme with ten steps per interval alone gives $1.08$
  for $\rho=0$. (c) Energy distance on the full grid of $10^5+1$ points
  (symmetric logarithmic scale); band: exact samples, mean $\pm$ standard
  deviation. (d, e) Distance of the networks to the population drift $v^*$ of
  their $\rho$ on the validation paths during training, at 1001 and 10001
  points (dashed: TFM).}
  \label{fig:rb4_app}
\end{figure}
}

\subsection{Brownian Motion with Crossing Modes}
\label{app:res_cross}
Table~\ref{tab:bm} gives the energy distances on Brownian motion with two
crossing modes, and Table~\ref{tab:bm_coef}
the drift and the sampling diffusion of the networks behind
Table~\ref{tab:bm} and of the other fixed noises of the grid, evaluated at every point of a grid of spacing $10^{-3}$
between the observations of 2000 exact paths of a separate simulation, with the
context of each path's own observations. The population values in brackets are
computed at the same points. \rev{Unlike the error under the training
distribution, which tends to the bound of Proposition~\ref{prop:density}, the
drift error along exact paths falls once $\Delta\max(\Sigma,\Gamma)\ll\rho^2$,
since these paths stay within about $(\Delta\Sigma)^{1/2}$ of the observed
point, where $v^*$ is close to $\mu$. With $\rho^2$ at least of the order of
$\Delta\Sigma$ in all three regimes, it} does not grow with the
density for $\Gamma\le3\Sigma$; for $\Gamma=10\Sigma$ and $30\Sigma$, it grows by
7\% and 12\% from 10\% to 25\% observations and falls at full observation.
\rev{With this inflation, the slope of $v^*$ is nearly linear in the
single-triple estimate, whose mean cancels the leading bias. The per-sample
noise therefore recovers the drift here, although its population minimizer is
not the true drift (Remark~\ref{rem:persample}).}

\begin{table}[h]
\caption{Energy distance between generated and test trajectories on the full
grid of 101 time points for Brownian motion with two crossing modes, observed
at 11, 26 and 101 time points (mean $\pm$ standard deviation over five seeds,
5000 test paths; values multiplied by 1000; lower is better). Exact samples of
the true SDE score $0.05\pm0.06$ (ten draws).
}
\label{tab:bm}
\centering
\small
\setlength{\tabcolsep}{2pt}
\begin{tabular}{@{}lccc@{}}
  \toprule
  Model & 10\% & 25\% & 100\% \\
  \midrule
  Fixed $\Gamma$, grid search      & \textbf{0.40}{\scriptsize$\,\pm\,$0.31} & \textbf{0.12}{\scriptsize$\,\pm\,$0.14} & \textbf{0.33}{\scriptsize$\,\pm\,$0.14} \\
  Per-sample ML + $K_\psi$         & \textbf{0.57}{\scriptsize$\,\pm\,$0.17} & \textbf{0.20}{\scriptsize$\,\pm\,$0.09} & \textbf{0.29}{\scriptsize$\,\pm\,$0.13} \\
  Pooled ML + $K_\psi$             & \textbf{0.47}{\scriptsize$\,\pm\,$0.42} & \textbf{0.10}{\scriptsize$\,\pm\,$0.15} & \textbf{0.35}{\scriptsize$\,\pm\,$0.14} \\
  State-dep.\ ML                   & \textbf{0.39}{\scriptsize$\,\pm\,$0.38} & \textbf{0.12}{\scriptsize$\,\pm\,$0.14} & \textbf{0.35}{\scriptsize$\,\pm\,$0.19} \\
  \bottomrule
\end{tabular}
\end{table}

\begin{table*}[t]
\caption{Drift and diffusion of the trained networks for Brownian motion with two
crossing modes, at the states of exact paths between the observations (mean
$\pm$ standard deviation over five seeds; the networks of Table~\ref{tab:bm},
and for the fixed noises of the whole grid the checkpoints chosen in the same
way). Left: root-mean-square error of the drift ($|\mu|=1$); in brackets the
population value of a fixed noise at the same states
(Theorem~\ref{thm:minimizers}(i)), combined in quadrature with the error of the
networks for $\Gamma=\Sigma$. Right: relative root-mean-square error of the
variance used for sampling, in percent; a fixed noise samples with $\Gamma$
itself.}
\label{tab:bm_coef}
\centering
\small
\setlength{\tabcolsep}{4pt}
\begin{tabular}{@{}lcccccc@{}}
  \toprule
  & \multicolumn{3}{c}{Drift error} & \multicolumn{3}{c}{Sampling variance error (\%)} \\
  \cmidrule(lr){2-4}\cmidrule(l){5-7}
  Bridge noise & 10\% & 25\% & 100\% & 10\% & 25\% & 100\% \\
  \midrule
  $\Gamma=0.03\Sigma$          & 0.090{\scriptsize$\,\pm\,$0.001} [0.097] & 0.081{\scriptsize$\,\pm\,$0.001} [0.083] & 0.052{\scriptsize$\,\pm\,$0.000} [0.055] & -- & -- & -- \\
  $\Gamma=0.1\Sigma$           & 0.083{\scriptsize$\,\pm\,$0.001} [0.089] & 0.078{\scriptsize$\,\pm\,$0.004} [0.077] & 0.050{\scriptsize$\,\pm\,$0.001} [0.052] & -- & -- & -- \\
  $\Gamma=0.3\Sigma$           & 0.063{\scriptsize$\,\pm\,$0.003} [0.069] & 0.060{\scriptsize$\,\pm\,$0.008} [0.060] & 0.044{\scriptsize$\,\pm\,$0.001} [0.047] & -- & -- & -- \\
  $\Gamma=\Sigma$              & 0.022{\scriptsize$\,\pm\,$0.006} & 0.014{\scriptsize$\,\pm\,$0.004} & 0.036{\scriptsize$\,\pm\,$0.002} & 0 & 0 & 0 \\
  $\Gamma=3\Sigma$             & 0.139{\scriptsize$\,\pm\,$0.003} [0.143] & 0.138{\scriptsize$\,\pm\,$0.001} [0.139] & 0.088{\scriptsize$\,\pm\,$0.000} [0.089] & -- & -- & -- \\
  $\Gamma=10\Sigma$            & 0.438{\scriptsize$\,\pm\,$0.002} [0.449] & 0.470{\scriptsize$\,\pm\,$0.004} [0.476] & 0.333{\scriptsize$\,\pm\,$0.002} [0.334] & -- & -- & -- \\
  $\Gamma=30\Sigma$            & 0.897{\scriptsize$\,\pm\,$0.008} [0.927] & 1.009{\scriptsize$\,\pm\,$0.008} [1.034] & 0.862{\scriptsize$\,\pm\,$0.076} [0.862] & -- & -- & -- \\
  \midrule
  Per-sample ML + $K_\psi$     & 0.024{\scriptsize$\,\pm\,$0.003} & 0.013{\scriptsize$\,\pm\,$0.002} & 0.037{\scriptsize$\,\pm\,$0.001} & 12.7{\scriptsize$\,\pm\,$1.7} & 11.2{\scriptsize$\,\pm\,$0.6} & 4.4{\scriptsize$\,\pm\,$0.4} \\
  Pooled ML + $K_\psi$         & 0.023{\scriptsize$\,\pm\,$0.003} & 0.013{\scriptsize$\,\pm\,$0.002} & 0.037{\scriptsize$\,\pm\,$0.002} & 7.1{\scriptsize$\,\pm\,$1.0} & 4.5{\scriptsize$\,\pm\,$0.4} & 0.9{\scriptsize$\,\pm\,$0.2} \\
  State-dep.\ ML               & 0.021{\scriptsize$\,\pm\,$0.004} & 0.014{\scriptsize$\,\pm\,$0.001} & 0.035{\scriptsize$\,\pm\,$0.002} & 1.1{\scriptsize$\,\pm\,$0.5} & 0.5{\scriptsize$\,\pm\,$0.4} & 0.4{\scriptsize$\,\pm\,$0.4} \\
  \bottomrule
\end{tabular}
\end{table*}

\subsection{Black--Scholes Data}
\label{app:res_bs}
Table~\ref{tab:bs2d} gives the results on the two-dimensional Black--Scholes data.

\begin{table}[h]
\caption{Energy distance on the two-dimensional Black--Scholes data; setup as
in Table~\ref{tab:bs1d} (values multiplied by 100). Independent samples of the
data law score up to about 0.03. SDE matching is shown with the distilled
encoder only; started from its posterior, it scores worse in all three
settings.}
\label{tab:bs2d}
\centering
\small
\setlength{\tabcolsep}{2pt}
\begin{tabular}{@{}lccc@{}}
  \toprule
  Model & 10\% & 25\% & 100\% \\
  \midrule
  Fixed $\Gamma$, grid search      & 1.10{\scriptsize$\,\pm\,$0.62} & 1.28{\scriptsize$\,\pm\,$0.85} & 2.21{\scriptsize$\,\pm\,$0.76} \\
  Per-sample ML + $K_\psi$         & \textbf{0.47}{\scriptsize$\,\pm\,$0.30} & 0.47{\scriptsize$\,\pm\,$0.19} & 0.18{\scriptsize$\,\pm\,$0.08} \\
  Pooled ML + $K_\psi$             & 1.13{\scriptsize$\,\pm\,$0.30} & 2.99{\scriptsize$\,\pm\,$1.01} & 5.26{\scriptsize$\,\pm\,$3.10} \\
  State-dep.\ ML                   & \textbf{0.67}{\scriptsize$\,\pm\,$0.27} & \textbf{0.19}{\scriptsize$\,\pm\,$0.09} & \textbf{0.01}{\scriptsize$\,\pm\,$0.07} \\
  \midrule
  SDE matching, distilled          & 68.9{\scriptsize$\,\pm\,$44.7} & 27.6{\scriptsize$\,\pm\,$26.3} & 10.2{\scriptsize$\,\pm\,$6.67} \\
  SPD                              & 3.98{\scriptsize$\,\pm\,$2.64} & 0.53{\scriptsize$\,\pm\,$0.49} & \textbf{0.07}{\scriptsize$\,\pm\,$0.10} \\
  \bottomrule
\end{tabular}
\end{table}

{
\paragraph{Exact geometric Brownian motion.}
Our Black--Scholes data are Euler chains at the grid spacing
(Appendix~\ref{app:experiments}). Their transitions at full observation are
locally Gaussian. We repeated the one-dimensional experiment of Table~\ref{tab:bs1d} on exactly
simulated geometric Brownian motion (Appendix~\ref{app:experiments}), with every
model, hyperparameter and selection rule of Table~\ref{tab:bs1d}. The grid search
chooses $\Gamma=1$ in every setting. Table~\ref{tab:gbm} shows the same ranking
as Table~\ref{tab:bs1d}, except at 10\%, where SPD and distilled SDE matching swap
and the fixed and the per-sample noise tie; most values are higher, but against this test split
already exact samples score $0.20\pm0.18$, so that the levels of the two
tables are not comparable. The state-dependent noise has the lowest mean in all three
settings, and the best constant noise deteriorates at full observation.

\begin{table}[h]
\caption{Energy distance on the full grid for exactly simulated one-dimensional
geometric Brownian motion (mean $\pm$ standard deviation over five seeds,
values multiplied by 100). Exact samples score
$0.20\pm0.18$ against this test split. $^\dagger$Four seeds; the fifth seed of
SDE matching fails (2708), and the mean over all five is 566.}
\label{tab:gbm}
\centering
\small
\setlength{\tabcolsep}{3pt}
\begin{tabular}{@{}lccc@{}}
  \toprule
  Model & 10\% & 25\% & 100\% \\
  \midrule
  Fixed $\Gamma$, grid search      & \textbf{0.70}{\scriptsize$\,\pm\,$0.40} & 1.11{\scriptsize$\,\pm\,$0.46} & 6.89{\scriptsize$\,\pm\,$1.7} \\
  Per-sample ML + $K_\psi$         & \textbf{0.70}{\scriptsize$\,\pm\,$0.37} & 1.19{\scriptsize$\,\pm\,$0.25} & 0.89{\scriptsize$\,\pm\,$0.79} \\
  Pooled ML + $K_\psi$             & 3.66{\scriptsize$\,\pm\,$1.2} & 4.03{\scriptsize$\,\pm\,$1.5} & 2.89{\scriptsize$\,\pm\,$1.1} \\
  State-dep.\ ML                   & \textbf{0.54}{\scriptsize$\,\pm\,$0.51} & \textbf{0.32}{\scriptsize$\,\pm\,$0.36} & \textbf{0.23}{\scriptsize$\,\pm\,$0.30} \\
  \midrule
  SDE matching, posterior          & 30.6{\scriptsize$\,\pm\,$49.4}$^\dagger$ & 2.05{\scriptsize$\,\pm\,$1.5} & 20.5{\scriptsize$\,\pm\,$1.4} \\
  SDE matching, distilled          & 1.95{\scriptsize$\,\pm\,$0.56} & 5.36{\scriptsize$\,\pm\,$1.1} & 24.3{\scriptsize$\,\pm\,$3.3} \\
  SPD                              & \textbf{0.90}{\scriptsize$\,\pm\,$0.62} & \textbf{0.34}{\scriptsize$\,\pm\,$0.30} & \textbf{0.40}{\scriptsize$\,\pm\,$0.18} \\
  \bottomrule
\end{tabular}
\end{table}

\paragraph{Drift and diffusion.}
Table~\ref{tab:gbm_coef} gives the errors of the drift and of the sampling
variance between the observations, evaluated as for Table~\ref{tab:bm_coef}
(for the networks of Tables~\ref{tab:bs1d} and~\ref{tab:bs2d} on Euler chains
with ten steps per data step), and Table~\ref{tab:gbm_grid} the drift error of
every constant noise of the grid. The per-sample noise, among the best rows of
Table~\ref{tab:bs1d} at full observation, whose population drift is biased
(Remark~\ref{rem:persample}), has a drift error between 17\% and 45\% across
seeds there. At full observation, the energy distance sees
only the observation times and cannot detect it. The population drift with the
exact local volatility carries the error of order one of
Remark~\ref{rem:ito} (row ``Population'' of Table~\ref{tab:gbm_coef}, by quadrature),
but the state-dependent networks do not: at full observation, their error is
1.8\%, against 4.8\% for the population drift and 1.9\% on the Euler chains,
where this error is absent.

\begin{table}[h]
\caption{Black--Scholes: drift error relative to the root mean square of the
true drift, and relative root-mean-square error of the sampling variance, in
percent (mean $\pm$ standard deviation over five seeds), between the
observations. Euler chains: the networks of Tables~\ref{tab:bs1d}
and~\ref{tab:bs2d}; exact: those of Table~\ref{tab:gbm}. Row ``Population'': population
drift of Algorithm~\ref{alg:ml} with the exact local volatility on exact paths,
$\rho^2=10^{-3}$. The fixed noise is the one chosen on validation (1D Euler
chains $1,1,0.3$; 2D $1,3,1$; exact $1,1,1$) and samples with $\Gamma$ itself.}
\label{tab:gbm_coef}
\centering
\small
\setlength{\tabcolsep}{2.5pt}
\begin{tabular}{@{}lccccccccc@{}}
  \toprule
  & \multicolumn{3}{c}{1D, Euler chains} & \multicolumn{3}{c}{2D, Euler chains} & \multicolumn{3}{c}{1D, exact} \\
  \cmidrule(lr){2-4}\cmidrule(lr){5-7}\cmidrule(l){8-10}
  Bridge noise & 10\% & 25\% & 100\% & 10\% & 25\% & 100\% & 10\% & 25\% & 100\% \\
  \midrule
  \multicolumn{10}{@{}l}{\emph{Drift error (\%)}} \\
  Fixed $\Gamma$, grid search & 35.3{\scriptsize$\,\pm\,$0.6} & 50.7{\scriptsize$\,\pm\,$0.4} & 121.8{\scriptsize$\,\pm\,$3.3} & 32.9{\scriptsize$\,\pm\,$0.3} & 85.7{\scriptsize$\,\pm\,$0.4} & 78.7{\scriptsize$\,\pm\,$2.9} & 35.9{\scriptsize$\,\pm\,$0.2} & 51.7{\scriptsize$\,\pm\,$0.3} & 89.3{\scriptsize$\,\pm\,$0.6} \\
  Per-sample ML + $K_\psi$ & 12.7{\scriptsize$\,\pm\,$0.6} & 11.1{\scriptsize$\,\pm\,$6.9} & 33.4{\scriptsize$\,\pm\,$15.0} & 12.5{\scriptsize$\,\pm\,$0.3} & 6.9{\scriptsize$\,\pm\,$3.5} & 1.4{\scriptsize$\,\pm\,$0.4} & 12.6{\scriptsize$\,\pm\,$0.5} & 13.2{\scriptsize$\,\pm\,$5.6} & 30.5{\scriptsize$\,\pm\,$18.2} \\
  Pooled ML + $K_\psi$ & 26.0{\scriptsize$\,\pm\,$8.0} & 38.1{\scriptsize$\,\pm\,$1.4} & 88.0{\scriptsize$\,\pm\,$0.9} & 19.5{\scriptsize$\,\pm\,$0.6} & 33.7{\scriptsize$\,\pm\,$1.2} & 77.2{\scriptsize$\,\pm\,$10.5} & 29.9{\scriptsize$\,\pm\,$7.2} & 38.0{\scriptsize$\,\pm\,$10.6} & 86.4{\scriptsize$\,\pm\,$1.4} \\
  State-dep.\ ML & 11.2{\scriptsize$\,\pm\,$0.4} & 4.5{\scriptsize$\,\pm\,$0.7} & 1.9{\scriptsize$\,\pm\,$0.3} & 10.0{\scriptsize$\,\pm\,$0.4} & 3.8{\scriptsize$\,\pm\,$0.6} & 1.2{\scriptsize$\,\pm\,$0.2} & 11.4{\scriptsize$\,\pm\,$0.3} & 5.8{\scriptsize$\,\pm\,$0.4} & 1.8{\scriptsize$\,\pm\,$1.1} \\
  Population, $\Gamma=\sigma\sigma^\tT(x_k)$ & & & & & & & 13.2 & 8.1 & 4.8 \\
  \addlinespace
  \multicolumn{10}{@{}l}{\emph{Sampling variance error (\%)}} \\
  Fixed $\Gamma$, grid search & 356 & 356 & 91 & 251 & 856 & 251 & 357 & 357 & 357 \\
  Per-sample ML + $K_\psi$ & 94{\scriptsize$\,\pm\,$4} & 31{\scriptsize$\,\pm\,$5} & 17{\scriptsize$\,\pm\,$3} & 71{\scriptsize$\,\pm\,$2} & 34{\scriptsize$\,\pm\,$3} & 11{\scriptsize$\,\pm\,$1} & 103{\scriptsize$\,\pm\,$8} & 35{\scriptsize$\,\pm\,$3} & 17{\scriptsize$\,\pm\,$4} \\
  Pooled ML + $K_\psi$ & 170{\scriptsize$\,\pm\,$34} & 141{\scriptsize$\,\pm\,$8} & 70{\scriptsize$\,\pm\,$1} & 146{\scriptsize$\,\pm\,$3} & 116{\scriptsize$\,\pm\,$5} & 68{\scriptsize$\,\pm\,$23} & 167{\scriptsize$\,\pm\,$25} & 157{\scriptsize$\,\pm\,$39} & 78{\scriptsize$\,\pm\,$5} \\
  State-dep.\ ML & 30.0{\scriptsize$\,\pm\,$0.6} & 18.6{\scriptsize$\,\pm\,$0.6} & 6.7{\scriptsize$\,\pm\,$0.5} & 22.0{\scriptsize$\,\pm\,$0.5} & 13.2{\scriptsize$\,\pm\,$1.0} & 5.7{\scriptsize$\,\pm\,$0.3} & 29.1{\scriptsize$\,\pm\,$0.5} & 16.3{\scriptsize$\,\pm\,$0.4} & 5.2{\scriptsize$\,\pm\,$0.2} \\
  \bottomrule
\end{tabular}
\end{table}

\begin{table}[h]
\caption{One-dimensional Black--Scholes: drift error of every constant bridge
noise of the grid, relative to the root mean square of the true drift, in
percent (mean over five seeds, standard deviations at most 6.4), between the
observations; $^*$chosen on validation.}
\label{tab:gbm_grid}
\centering
\small
\begin{tabular}{@{}lcccccc@{}}
  \toprule
  & \multicolumn{3}{c}{Euler chains} & \multicolumn{3}{c}{Exact} \\
  \cmidrule(lr){2-4}\cmidrule(l){5-7}
  $\Gamma$ & 10\% & 25\% & 100\% & 10\% & 25\% & 100\% \\
  \midrule
  0.01 & 56.4 & 80.2 & 147.4 & 57.9 & 83.5 & 147.7 \\
  0.03 & 54.8 & 78.5 & 145.6 & 56.1 & 81.0 & 146.1 \\
  0.1  & 50.9 & 73.5 & 136.0 & 52.2 & 75.7 & 138.8 \\
  0.3  & 44.5 & 63.5 & 121.8$^*$ & 45.6 & 65.0 & 115.5 \\
  1    & 35.3$^*$ & 50.7$^*$ & 89.3 & 35.9$^*$ & 51.7$^*$ & 89.3$^*$ \\
  3    & 44.9 & 63.5 & 99.3 & 44.2 & 63.4 & 101.9 \\
  10   & 92.4 & 133.7 & 204.3 & 91.6 & 132.9 & 206.0 \\
  \bottomrule
\end{tabular}
\end{table}
}

\begin{figure}[!ht]
  \centering
  \includegraphics[width=\textwidth]{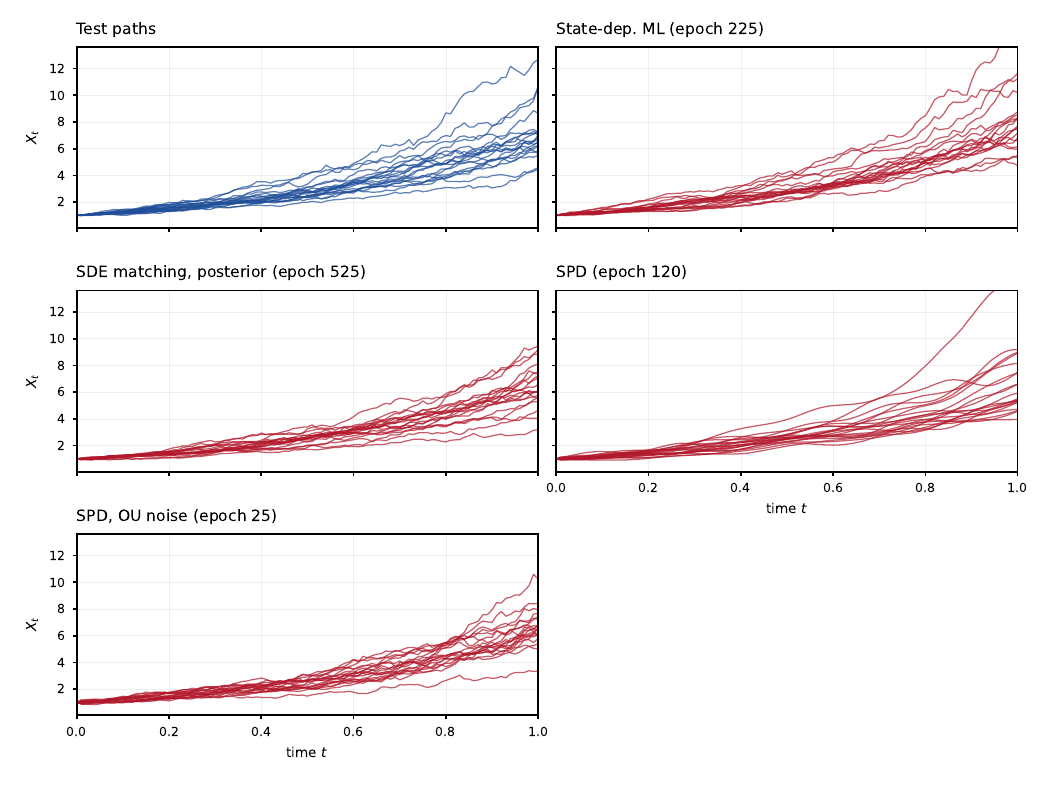}
  \caption{Twenty test trajectories (blue, top left) of the
  one-dimensional Black--Scholes data observed at 25\% of the time points, and one
  trajectory generated from the initial point of each (red) by the seed-0 model of
  three rows of Table~\ref{tab:bs1d} at the checkpoint with the lowest validation
  energy distance (epoch in parentheses), on the full grid of 101 time points. The
  last panel shows SPD with Ornstein--Uhlenbeck (OU) instead of
  squared-exponential (RBF) noise, an additional experiment
  (Appendix~\ref{app:evaluation}). The axes cover
  the test trajectories; one generated trajectory of the state-dependent noise and
  one of SPD with squared-exponential noise leave them.}
  \label{fig:traj_bs1d}

\end{figure}

Figure~\ref{fig:traj_bs1d} shows generated and test trajectories on the
one-dimensional Black--Scholes data observed at 25\% of the time points.

\subsection{Real-World Data}
\label{app:res_real}
\begin{figure}[!p]
  \centering
  \includegraphics[width=\textwidth]{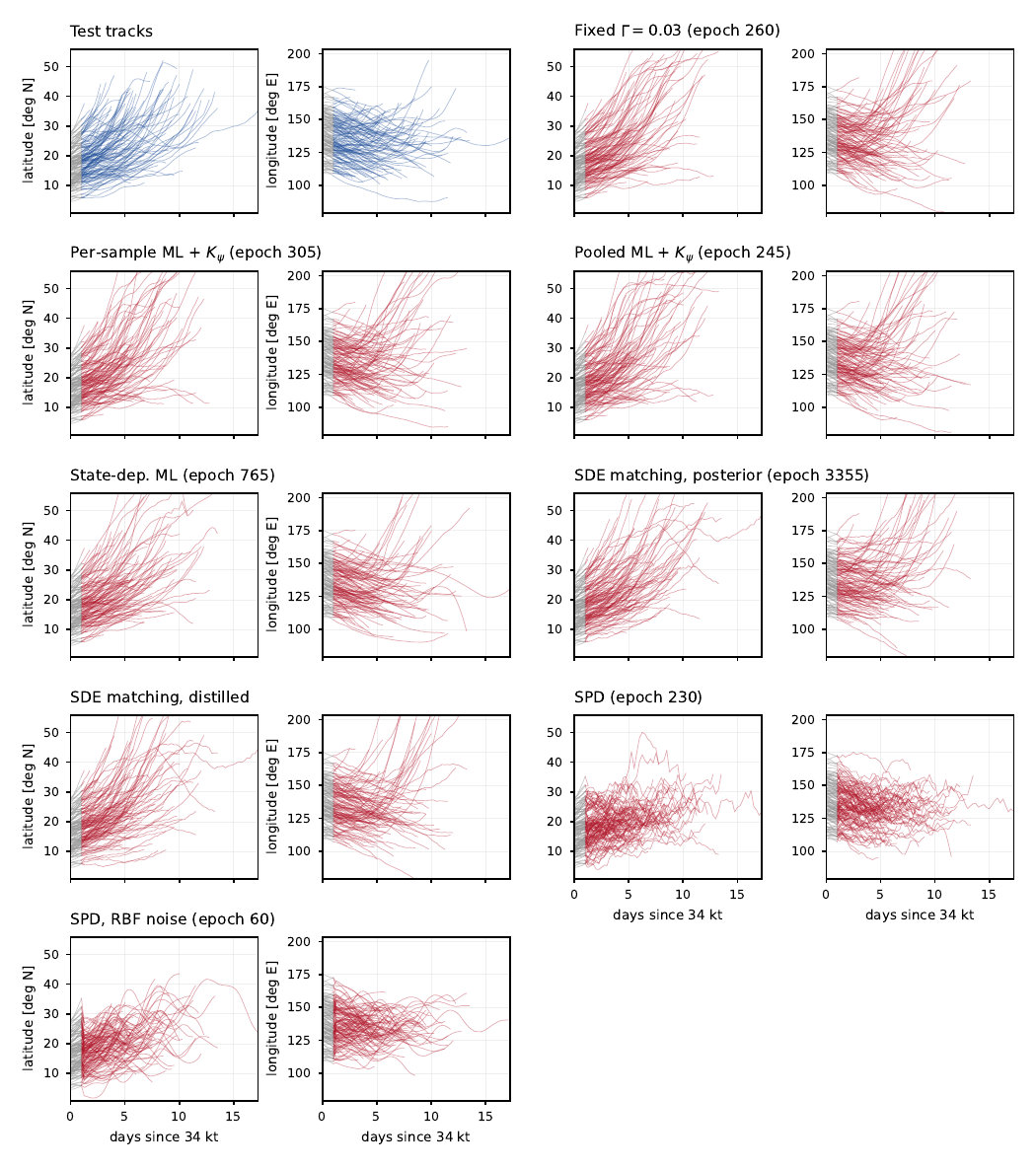}
  \caption{IBTrACS test tracks (blue, top left) and one continuation
  of each, generated after its first five observations (gray) by the seed-0 model
  of every row of Table~\ref{tab:real} at the checkpoint with the lowest validation
  conditional energy score (epoch in parentheses, except for distilled SDE
  matching), as latitude and longitude over
  the time since the storm first reached 34\,kt, read off at the observation times
  of the track. The last panel shows SPD with squared-exponential (RBF) instead
  of Ornstein--Uhlenbeck (OU) noise, an additional experiment
  (Appendix~\ref{app:evaluation}).
  The axes cover the test tracks; of the 150 continuations, 12 (fixed
  noise), 12 (per-sample), 11 (pooled), 7 (state-dependent), 13 (SDE matching,
  posterior and distilled) and none (SPD, either noise) leave them.}
  \label{fig:traj_ibtracs}
\end{figure}

\begin{figure}[!p]
  \centering
  \includegraphics[width=\textwidth]{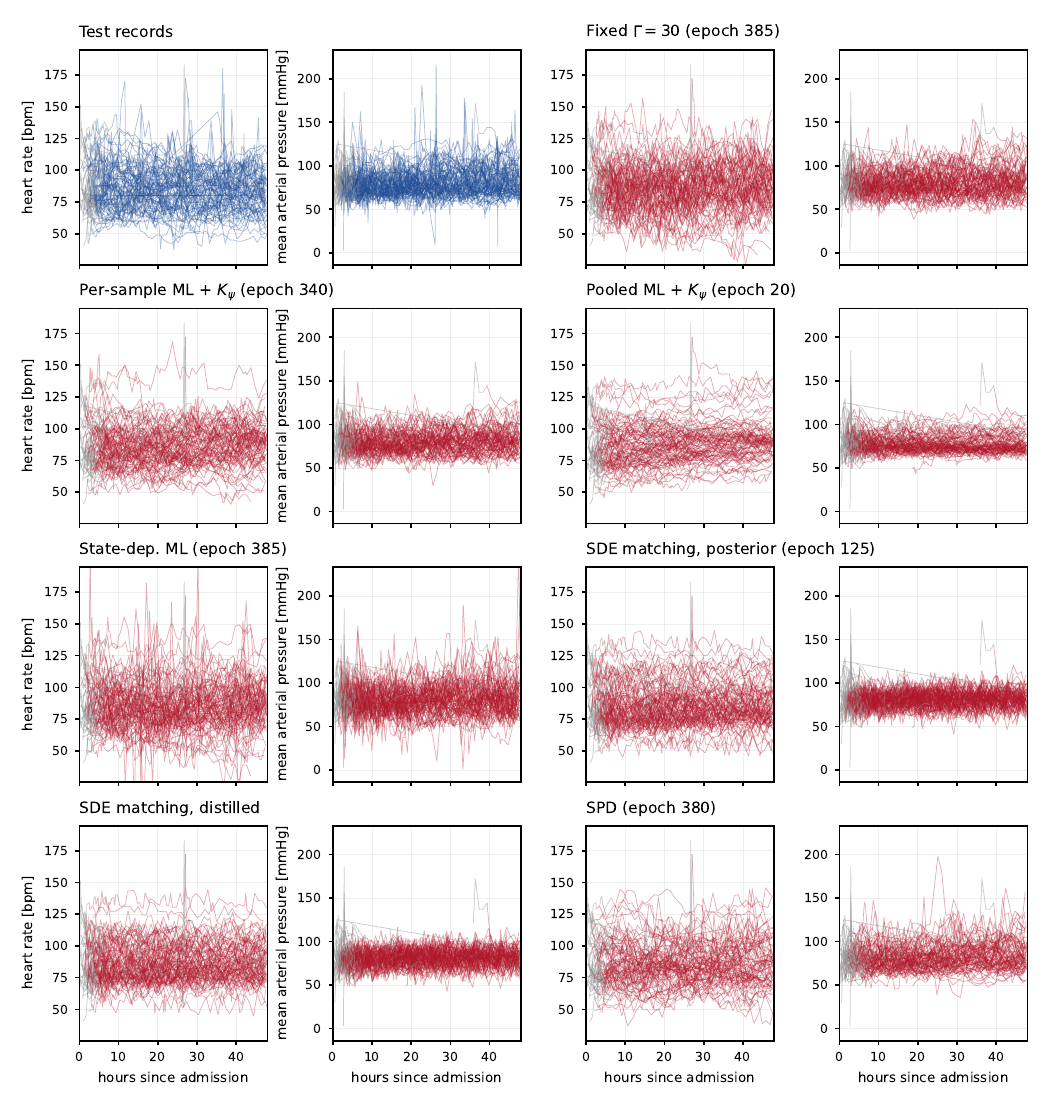}
  \caption{One hundred randomly drawn PhysioNet test records (blue,
  top left) and one continuation of each, generated after its first five
  observations (gray) by the seed-0 model of every row of Table~\ref{tab:real} at
  the checkpoint with the lowest validation conditional energy score (epoch in
  parentheses, except for distilled SDE matching), as heart rate and mean arterial pressure over the hours since
  admission, read off at the observation times of the record and clamped to the
  plausibility bounds of the data. The axes cover the drawn records; one
  continuation of the fixed noise and seven of the state-dependent noise leave
  them.}
  \label{fig:traj_physionet}
\end{figure}

Figures~\ref{fig:traj_ibtracs} and~\ref{fig:traj_physionet} show the
families of test records and generated continuations on IBTrACS and PhysioNet.

\rev{\paragraph{Residual diagnostic.}
Without measurement noise, the mean of $r_k^2/a_k$ in each coordinate does not
depend on the spacing (Remark~\ref{rem:noise}). On the PhysioNet training
split, it falls steeply with $a_k$. Within each record with at least five
triples in both ranges, we divide its mean at $a_k$ of 2.5--5 minutes by that
at 30--60 minutes; the median of this ratio is 7.3 for heart rate and 11.8 for
mean arterial pressure, roughly the factor by which $a_k$ itself differs
between the two ranges. The residuals at short spacings are thus about as large
as at long ones, as for measurement noise or for fluctuations faster than the
spacing; informative observation times (Section~\ref{sec:real}) may contribute
as well. The learned noise nevertheless scores within 1\% of the grid-searched
noise (Table~\ref{tab:real}).}

{
\section{Increment-Based Noise Estimators}
\label{app:increments}
\paragraph{Estimators.}
Increments measure the volatility only after the drift is removed: for
Brownian motion with drift and a drift estimate $f$,
\begin{equation*}
  \E\big[(x_{k+1}-x_k-\Delta f)(x_{k+1}-x_k-\Delta f)^\tT\big]/\Delta
  =\Sigma+\Delta(\mu-f)(\mu-f)^\tT,
\end{equation*}
so that increment-based estimators need a drift model of their own, unlike the
triple residuals. We replace the triple estimator in Stage~1 of
Algorithm~\ref{alg:ml} with increment-based alternatives and leave everything
else unchanged: every estimator serves as bridge noise and as the
diffusion for sampling, without a network $K_\psi$. EM is the Euler--Maruyama
pseudo-likelihood of the increments with drift and diffusion learned jointly
\citep{dietrich2023learning}, $\sum\log\det(\Delta\Gamma)+(\Delta x-f\Delta)^\tT
(\Delta\Gamma)^{-1}(\Delta x-f\Delta)$, with two heads on the inputs of the
volatility network and its optimizer, budget and selection; since the raw
increments contain the drift, its variance head starts at the pooled variance
of the increments after subtracting a drift fitted first. In Table~\ref{tab:inc_acc}, EM is also fitted with the
true drift (Stage~1 only). KM-x and KM-xt are kernel estimates of the first two
conditional moments of the increments \citep{siegert1998analysis}, given the
state or the state and the time, with each increment centered by the estimated drift times its own length
and the bandwidths chosen by the Gaussian likelihood of the validation
increments. The rows ``Triple'' use the triple estimator of
Algorithm~\ref{alg:ml}, state-dependent ($\Gamma_\phi$) or pooled ($\hat\Gamma$). On the
crossing modes, only the networks see the memory that identifies the mode.
Stage~2 follows Tables~\ref{tab:bm} and~\ref{tab:bs1d}, with five seeds and
the checkpoint chosen as there; the row of the state-dependent triple estimator
is that of Tables~\ref{tab:bm} and~\ref{tab:bs1d}. The accuracy is evaluated on the observed test paths at the interior
observations, the triple estimator at $\hat m_k$.

\paragraph{Results.}
Table~\ref{tab:inc_acc} gives the accuracy of the estimates, and
Table~\ref{tab:inc_down} the energy distances of the generated paths and the
costs. On the crossing modes, the kernel estimator given the state mixes the
two drifts where the modes overlap, and its relative bias equals the predicted
$\Delta\mu^2/\Sigma=10$, $4$ and $1$ within 6\%; given also the time, it
separates the modes except near the crossing. The pseudo-likelihood, whose
drift network sees the memory, is unbiased and about as accurate as the
triple estimator, with mean errors of at most 1.2\% with the learned as with
the true drift. On
Black--Scholes,
every increment estimator is biased upward by 14\% to 80\% at 10\% and 25\%
observations, since an increment over a long interval carries the growth of the
state; at full observation, where the increments of the Euler chains are
exactly Gaussian, they are more accurate than the triple estimator. Downstream,
EM matches the triple estimator on the crossing modes, whereas the kernel
estimators are 6 to 260 times worse; on Black--Scholes, all estimators lie
within the spread over seeds. EM's own model, simulated with its drift and
diffusion frozen on each interval, is 2 to 19 times worse than bridge matching
with its noise on the crossing modes, and also worse on Black--Scholes at 10\%
and 100\% observations.
Stage~1 takes at most about two minutes, against 1 to 21 minutes of Stage~2,
whose time per epoch does not depend on the estimator, whereas a grid search
over a constant noise multiplies the whole training cost by the number of grid
values, seven on our synthetic data.

\begin{table}[h]
\caption{Relative bias / relative root-mean-square error of the estimated
volatility, in percent, on the observed test paths (mean over five seeds; the
kernel estimates are deterministic).}
\label{tab:inc_acc}
\centering
\small
\setlength{\tabcolsep}{4pt}
\begin{tabular}{@{}lcccccc@{}}
  \toprule
  & \multicolumn{3}{c}{Crossing modes} & \multicolumn{3}{c}{Black--Scholes (Euler chains)} \\
  \cmidrule(lr){2-4}\cmidrule(l){5-7}
  Estimator & 10\% & 25\% & 100\% & 10\% & 25\% & 100\% \\
  \midrule
  Triple, state-dependent & $+0.8$ / 1.1 & $+0.3$ / 0.5 & $-0.4$ / 0.4 & $+6.9$ / 20.1 & $-3.3$ / 4.1 & $-3.2$ / 4.0 \\
  Triple, pooled & $+0.9$ / 1.6 & $+0.3$ / 0.5 & $-0.2$ / 0.2 & -- & -- & -- \\
  EM & $-0.5$ / 0.5 & $-0.2$ / 1.2 & $+0.2$ / 0.2 & $+53.0$ / 89.6 & $+14.9$ / 22.9 & $-0.3$ / 2.1 \\
  EM, true drift & $+0.1$ / 0.5 & $+0.2$ / 0.7 & $-0.3$ / 0.3 & $+79.5$ / 179 & $+13.8$ / 24.9 & $-0.7$ / 2.2 \\
  KM-x & $+939$ / 968 & $+384$ / 392 & $+97$ / 98 & $+62.0$ / 63.9 & $+14.3$ / 14.4 & $-0.0$ / 0.8 \\
  KM-xt & $+167$ / 371 & $+62$ / 140 & $+15$ / 34 & $+62.1$ / 64.9 & $+14.3$ / 14.4 & $-0.0$ / 0.9 \\
  \bottomrule
\end{tabular}
\end{table}

\begin{table}[h]
\caption{Algorithm~\ref{alg:ml} with each Stage-1 estimator: energy distance on
the full grid (mean $\pm$ standard deviation over five seeds; crossing modes
$\times1000$ as in Table~\ref{tab:bm}, Black--Scholes $\times100$ as in
Table~\ref{tab:bs1d}), and the time of Stage~1 (Quadro RTX 6000, one process
per GPU).}
\label{tab:inc_down}
\centering
\small
\setlength{\tabcolsep}{3pt}
\begin{tabular}{@{}lccccccc@{}}
  \toprule
  & \multicolumn{3}{c}{Crossing modes} & \multicolumn{3}{c}{Black--Scholes} & Time \\
  \cmidrule(lr){2-4}\cmidrule(lr){5-7}
  Estimator & 10\% & 25\% & 100\% & 10\% & 25\% & 100\% & Stage 1 \\
  \midrule
  Triple, state-dep. & 0.39{\scriptsize$\,\pm\,$0.38} & 0.12{\scriptsize$\,\pm\,$0.14} & 0.35{\scriptsize$\,\pm\,$0.19} & 0.11{\scriptsize$\,\pm\,$0.22} & 0.16{\scriptsize$\,\pm\,$0.18} & 0.14{\scriptsize$\,\pm\,$0.31} & 10--23\,s \\
  Triple, pooled & 0.27{\scriptsize$\,\pm\,$0.19} & 0.27{\scriptsize$\,\pm\,$0.16} & 0.34{\scriptsize$\,\pm\,$0.13} & -- & -- & -- & $<0.1$\,s \\
  EM & 0.37{\scriptsize$\,\pm\,$0.50} & 0.18{\scriptsize$\,\pm\,$0.15} & 0.33{\scriptsize$\,\pm\,$0.12} & 0.08{\scriptsize$\,\pm\,$0.15} & 0.29{\scriptsize$\,\pm\,$0.70} & 0.10{\scriptsize$\,\pm\,$0.25} & 29--127\,s \\
  KM-x & 23.9{\scriptsize$\,\pm\,$0.5} & 31.0{\scriptsize$\,\pm\,$0.4} & 30.9{\scriptsize$\,\pm\,$0.7} & 0.35{\scriptsize$\,\pm\,$0.36} & 0.10{\scriptsize$\,\pm\,$0.23} & 0.24{\scriptsize$\,\pm\,$0.41} & $<0.5$\,s \\
  KM-xt & 2.51{\scriptsize$\,\pm\,$0.19} & 2.28{\scriptsize$\,\pm\,$0.19} & 5.88{\scriptsize$\,\pm\,$0.60} & 0.34{\scriptsize$\,\pm\,$0.41} & 0.23{\scriptsize$\,\pm\,$0.38} & 0.15{\scriptsize$\,\pm\,$0.36} & $<4$\,s \\
  \midrule
  EM's own model & 0.91{\scriptsize$\,\pm\,$0.63} & 3.39{\scriptsize$\,\pm\,$1.84} & 1.73{\scriptsize$\,\pm\,$1.07} & 1.37{\scriptsize$\,\pm\,$1.60} & 0.57{\scriptsize$\,\pm\,$0.99} & 3.67{\scriptsize$\,\pm\,$5.66} & as EM \\
  \bottomrule
\end{tabular}
\end{table}
}

\end{document}